\documentclass[11pt]{article}

  \usepackage[left=0.95in,right=0.95in,top=1in,bottom=1in]{geometry}

  \usepackage[T1]{fontenc}
  \usepackage[utf8]{inputenc}
  \usepackage{lmodern}
  \usepackage{microtype}

  \usepackage{amsmath,amssymb,mathtools}
  \usepackage{booktabs}
  \usepackage{tabularx}
  \usepackage{longtable}
  \usepackage{array}
  \newlength{\NotationTableWidth}
  \usepackage{caption}
  \usepackage{enumitem}
  \usepackage[numbers,sort&compress]{natbib}

  \usepackage{titlesec}
  \renewcommand{\thesection}{\arabic{section}}
  \renewcommand{\thesubsection}{\thesection.\arabic{subsection}}
  \renewcommand{\thesubsubsection}{\thesubsection.\arabic{subsubsection}}
  \titleformat{\section}{\large\bfseries}{\thesection.}{0.5em}{\MakeUppercase}
  \titleformat{\subsection}{\bfseries}{\thesubsection}{0.5em}{}
  \titleformat{\subsubsection}{\itshape}{\thesubsubsection}{0.5em}{}
  \titlespacing*{\section}{0pt}{1.2ex}{0.8ex}
  \titlespacing*{\subsection}{0pt}{1.0ex}{0.5ex}
  \titlespacing*{\subsubsection}{0pt}{0.8ex}{0.3ex}
  \titlespacing*{\paragraph}{0pt}{0.5ex}{0.6em}

  \usepackage{algorithm}
  \usepackage{algpseudocode}

  

  \usepackage{graphicx}
  \usepackage{caption}
  \usepackage{subcaption}
  \usepackage{paracol}
  \usepackage{float}
  \usepackage[section]{placeins}
  \usepackage{adjustbox}
  \usepackage{etoolbox}
  \usepackage{needspace}

  \usepackage{tikz}
  \usetikzlibrary{arrows.meta,positioning,calc,decorations.markings,shapes.geometric,fit}
  \usepackage{pgfplots}
  \pgfplotsset{compat=1.18}

  \usepackage[most]{tcolorbox}
  \usepackage{xcolor}
  \usepackage{hyperref}
  \usepackage{refcount}

  \setlist[itemize]{leftmargin=1.3em}
  \setlist[enumerate]{leftmargin=1.6em}
  \hypersetup{
    pdftitle={Redescription of Spatial Representations for Reinforcement Learning},
    pdfauthor={Oriane Demandolx; Augustin Chartouny; Beno\^it Girard},
    pdfsubject={Adaptive spatial discretization for model-based reinforcement learning},
    pdfkeywords={reinforcement learning, model-based planning, adaptive discretization, multiscale navigation},
    colorlinks=true,
    linkcolor=blue!60!black,
    citecolor=blue!70!black,
    urlcolor=blue!60!black
  }
  \definecolor{qkblue}{HTML}{2B6CB0}
  \definecolor{qkgreen}{HTML}{2F855A}
  \definecolor{qkorange}{HTML}{C05621}
  \definecolor{qkgray}{HTML}{4A5568}
  \definecolor{qkred}{RGB}{200,0,0}

  \colorlet{cGray}{qkgray}
  \colorlet{cBlue}{qkblue}
  \colorlet{cGreen}{qkgreen}
  \colorlet{cOrange}{qkorange}
  \colorlet{cRed}{qkred}

  \colorlet{cParentFill}{qkblue!10}
  \colorlet{cChildFill}{qkgreen!10}
  \colorlet{cExtFill}{qkorange!10}
  \colorlet{cFrame}{black!65}

  \tcbset{
    qkbox/.style={
      enhanced,
      colback=white,
      colframe=black!55,
      boxrule=0.55pt,
      arc=0.8mm,
      left=2mm,right=2mm,top=1.5mm,bottom=1.5mm
    }
  }

  \newtcolorbox{FigBox}[1][]{qkbox,width=\textwidth,#1}
  \newtcolorbox{AlgoNote}[1][]{qkbox,breakable,width=\linewidth,
    colback=black!1,
    colframe=black!35,
    boxrule=0.45pt,
    left=2.2mm,right=2.2mm,top=1.4mm,bottom=1.4mm,
    before skip=0.85em,
    after skip=0.55em,
    #1
  }

  \newenvironment{NotationGrid}
    {\setlength{\NotationTableWidth}{\dimexpr\linewidth-4\tabcolsep\relax}%
     \begin{tabular}[t]{@{}>{\raggedright\arraybackslash}p{0.22\NotationTableWidth}>{\raggedright\arraybackslash}p{0.53\NotationTableWidth}>{\raggedright\arraybackslash}p{0.25\NotationTableWidth}@{}}}
    {\end{tabular}}
  \newcommand{\NotationHeader}{%
    \begingroup\normalfont\small
    \begin{NotationGrid}
      \toprule Symbol & Meaning & Status or value \\ \midrule
    \end{NotationGrid}%
    \endgroup}
  \newcommand{\NotationRow}[4][]{%
    \par\penalty0\nointerlineskip\noindent
    \begin{NotationGrid}\leavevmode#2 & #3 & #4 \\ #1\end{NotationGrid}\par}
  \newcommand{\NotationInitialTitle}[2]{%
    \ifnum\getpagerefnumber{tab:notation-#2-start}>\getpagerefnumber{tab:notation-planning-start}\relax
      Table~\NotationTableNumber\space(continued) ---\space
    \fi #1}
  \newcommand{\NotationPanelTitle}[1]{%
    \begingroup\setlength{\fboxsep}{0pt}%
    \noindent\makebox[\linewidth][l]{\hspace*{-2mm}%
      \colorbox{\NotationHeadColor}{%
        \parbox{\dimexpr\linewidth+4mm\relax}{%
          \vspace{1mm}\hspace*{2mm}\strut #1\par\vspace{1mm}}}}%
    \par\nointerlineskip\vspace{1.5mm}\noindent\NotationHeader
    \endgroup}
  \newcommand{\NotationContinuationFooter}{%
    \node[anchor=south east,inner sep=0pt,font=\scriptsize\itshape]
      at ([xshift=-2mm,yshift=1mm]frame.south east) {Continued on next page};}
  \newcommand{\NotationBoundaryFooter}[2]{%
    \ifstrempty{#2}{}{
      \ifnum\getpagerefnumber{tab:notation-#2-start}>\getpagerefnumber{tab:notation-#1-end}\relax
        \NotationContinuationFooter
      \fi}}
  \newenvironment{NotationPanel}[4]
    {\par\Needspace{8\baselineskip}%
     \def\NotationBodyColor{black!1}%
     \def\NotationHeadColor{black!8}%
     \def\NotationFrameColor{black!45}%
     \ifstrequal{#4}{blue}{%
       \def\NotationBodyColor{qkblue!3}%
       \def\NotationHeadColor{qkblue!12}%
       \def\NotationFrameColor{qkblue!55}}{}%
     \begin{tcolorbox}[
       qkbox,breakable,width=\linewidth,
       skin first=enhanced,skin middle=enhanced,skin last=enhanced,
       colback=\NotationBodyColor,colframe=\NotationFrameColor,
       colbacktitle=\NotationBodyColor,coltitle=black,
       left=2mm,right=2mm,lefttitle=2mm,righttitle=2mm,
       top=0pt,bottom=5mm,toptitle=0pt,bottomtitle=0pt,titlerule=0pt,
       before skip=0.6em,after skip=0.6em,
       lines before break=4,pad before break=5mm,pad after break=1.5mm,
       bottomrule at break=0.55pt,toprule at break=0.55pt,
       fonttitle=\normalfont\small\bfseries,
       title={\NotationPanelTitle{\NotationInitialTitle{#1}{#2}}},
       title after break={\NotationPanelTitle{Table~\NotationTableNumber\space(continued) --- #1}},
       before upper={\setlength{\parskip}{0pt}\setlength{\parindent}{0pt}},
       overlay first and middle={\NotationContinuationFooter},
       overlay unbroken={\NotationBoundaryFooter{#2}{#3}},
       overlay last={\NotationBoundaryFooter{#2}{#3}}
     ]}
    {\end{tcolorbox}}

  \newenvironment{ArticleAlgorithm}[1]
    {\par\Needspace{7\baselineskip}%
     \refstepcounter{algorithm}%
     \edef\ArticleAlgorithmNumber{\thealgorithm}%
     \addcontentsline{loa}{algorithm}{\protect\numberline{\ArticleAlgorithmNumber}#1}%
     \begin{tcolorbox}[
       enhanced jigsaw,breakable,sharp corners,width=\linewidth,
       colback=white,colframe=black,colbacktitle=white,coltitle=black,
       boxrule=0pt,toprule=0.6pt,bottomrule=0.4pt,titlerule=0.3pt,
       boxsep=0pt,left=0pt,right=0pt,top=1mm,bottom=5mm,
       toptitle=1mm,bottomtitle=1mm,
       before skip=0.6em,after skip=0.6em,
       lines before break=4,pad before break=5mm,pad after break=2mm,
       fonttitle=\normalfont\normalsize,
       title={\textbf{Algorithm~\ArticleAlgorithmNumber}\quad #1},
       title after break={\textbf{Algorithm~\ArticleAlgorithmNumber}\quad #1\ \textit{(continued)}},
       before upper={\interlinepenalty=10000\relax},
       overlay first and middle={
         \draw[line width=0.4pt] (frame.south west)--(frame.south east);
         \node[anchor=south east,inner sep=0pt,font=\scriptsize\itshape]
           at ([xshift=-1mm,yshift=1mm]frame.south east) {Continued on next page};
       }
     ]}
    {\end{tcolorbox}}

  \tikzset{
    >=Latex,
    every node/.style={font=\small},
    edgeLabel/.style={font=\scriptsize, fill=white, inner sep=1.2pt, text=black},
    state/.style={
      draw, rounded corners=2pt,
      minimum width=20mm, minimum height=10mm,
      align=center
    },
    parent/.style={state, fill=cParentFill},
    child/.style={state, fill=cChildFill},
    ext/.style={state, fill=cExtFill},
    oldEdge/.style={cGray, thick, dashed, -{Latex[length=2.2mm]}},
    movedEdge/.style={cBlue, very thick, -{Latex[length=2.4mm]}},
    keepEdge/.style={cGreen, very thick, -{Latex[length=2.4mm]}},
    internalEdge/.style={cOrange!90!black, very thick, -{Latex[length=2.4mm]}},
    dropEdge/.style={cRed, very thick, -{Latex[length=2.4mm]}},
    note/.style={font=\small, align=left},
    tinyNote/.style={font=\scriptsize, align=left}
  }

  \providecommand{\Aset}{\mathcal A}
  \providecommand{\Bbuf}{B}
  \providecommand{\Nchildren}{n_{\mathrm{children}}}
  \providecommand{\Lmax}{L_{\max}}
  \providecommand{\HitCount}{n_{\mathrm{hit}}}
  \providecommand{\RewardBuf}{\operatorname{RewardBuf}}
  \providecommand{\RR}{\operatorname{RR}}
  \providecommand{\Trans}{N}
  \providecommand{\Prob}{\hat P}
  \providecommand{\Qval}{Q}
  \providecommand{\Leaves}{\mathcal L}
  \providecommand{\Children}{\mathcal C(p)}

  \newcommand{\IncludeIntroFigure}[2]{\begingroup
  \edef\IntroFile{\detokenize{#1}}\IfFileExists{\IntroFile.pdf}{\includegraphics[width=#2]{\IntroFile}}{\IfFileExists{figures/\IntroFile.pdf}{\includegraphics[width=#2]{figures/\IntroFile}}{\fbox{\parbox[c][4.8cm][c]{0.92\textwidth}{\centering Missing intro figure:\\\expandafter\nolinkurl\expandafter{\IntroFile.pdf}}}}}\endgroup
  }

  \newcommand{\IncludePlot}[2]{\begingroup
  \edef\PlotFile{\detokenize{#1}}\IfFileExists{\PlotFile}{\includegraphics[width=#2]{\PlotFile}}{\IfFileExists{../\PlotFile}{\includegraphics[width=#2]{../\PlotFile}}{\IfFileExists{../../\PlotFile}{\includegraphics[width=#2]{../../\PlotFile}}{\IfFileExists{plots/\PlotFile}{\includegraphics[width=#2]{plots/\PlotFile}}{\IfFileExists{../plots/\PlotFile}{\includegraphics[width=#2]{../plots/\PlotFile}}{\IfFileExists{../../plots/\PlotFile}{\includegraphics[width=#2]{../../plots/\PlotFile}}{\fbox{\parbox[c][4.8cm][c]{0.92\textwidth}{\centering Missing figure file:\\\expandafter\nolinkurl\expandafter{\PlotFile}}}}}}}}}\endgroup
  }

  \newcommand{\FramedPlot}[2]{\begin{figure}[htbp]
  \centering
  \begin{FigBox}
  \centering
  \IncludePlot{#1}{\linewidth}
  \end{FigBox}
  \caption{#2}
  \end{figure}
  }

  \newcommand{\FramedPlotTall}[3]{\begin{figure}[htbp]
  \centering
  \begin{FigBox}
  \centering
  \begingroup
  \edef\PlotFile{\detokenize{#1}}\IfFileExists{\PlotFile}{\includegraphics[width=\linewidth,height=#2,keepaspectratio]{\PlotFile}}{\fbox{\parbox[c][4.8cm][c]{0.92\textwidth}{\centering Missing figure file:\\\expandafter\nolinkurl\expandafter{\PlotFile}}}}\endgroup
  \end{FigBox}
  \caption{#3}
  \end{figure}
  }

  \title{Redescription of Spatial Representations for Reinforcement Learning}
  \author{
  Oriane Demandolx\textsuperscript{1,*}
  \quad Augustin Chartouny\textsuperscript{1}
  \quad Beno\^it Girard\textsuperscript{1}\\[0.5em]
  \small\textsuperscript{1}Institut des Syst\`emes Intelligents et de Robotique, UMR 7222\\
  \small Sorbonne Universit\'e--CNRS, Paris, France\\
  \small\textsuperscript{*}Corresponding author: oriane.demandolx [at] isir [dot] upmc [dot] fr
  }
  \date{}

\begin{document}

  \maketitle
  \begin{abstract}
  In discrete reinforcement learning with continuous state spaces, coarse representations can hide important local differences, while fine representations increase learning and planning costs. This article studies \emph{adaptive state-space redescription} for discrete model-based reinforcement learning in continuous, spatially structured tasks.
  The agent maintains a multiscale quadtree and uses reward-rate evidence to split cells where more detail is useful and merge them where it is not.
  When the partition changes, uniform transfer redistributes learned nonterminal transition counts over the new states.
  We compare the adaptive agent with fixed grids from coarse to fine under fixed and relocated rewards, using the same total traveled distance.
  In the main experiments, the adaptive agent collects more reward than each fixed grid in all 20 matched runs per reward condition. Separate controlled measurements show a lower median episode compute time per meter than the two finest fixed grids. The agent uses fewer active states than the finest grid, and refinement shifts toward the new goal after reward relocation. A supplementary inverse-temperature sweep examines the balance between reward, computation and partition stability. These findings support local adaptation of spatial resolution in the tested navigation task.
  \end{abstract}

  \vspace{1.0em}

\section{Introduction}
\label{sec:introduction}
\subsection{Reinforcement learning and state representation}

Reinforcement learning (RL) studies how an agent improves its behavior through repeated interaction with an environment. At step \(t\), the agent is in state \(s_t\), selects action \(a_t\), receives reward \(r_t\), and moves to state \(s_{t+1}\). A standard formalization is the Markov decision process, which defines the possible states and actions, how actions change the state, and the rewards associated with those changes \cite{SuttonBarto2018ReinforcementLearning}. RL methods differ in what they estimate and how they use experience. Temporal-difference methods update value estimates from prediction errors over one or more steps \cite{Sutton1988TemporalDifferences}. \(Q\)-learning is a model-free method that estimates state--action values directly from sampled experience without learning an explicit model of the transition dynamics \cite{WatkinsDayan1992QLearning}. By contrast, model-based methods learn transition and reward models and use them to plan through repeated Bellman updates \cite{SuttonBarto2018ReinforcementLearning}.

Finer discretizations in model-based RL create more state--action pairs and transition estimates, which increases the cost of learning and planning. We study this problem in a continuous spatial navigation task. A continuous situation \(x\in\mathcal{X}\) must be mapped to a discrete state \(s=\phi(x)\). This mapping determines which positions share transition and reward statistics. Positions mapped to the same state use the same action values, even if an action reaches the goal from one position but misses it from another. Positions mapped to different states can have separate estimates of these outcomes, allowing planning to choose different actions at those positions \cite{VanHasselt2012ContinuousStateAction,LesortEtAl2018StateRepresentation,Niv2019TaskStateRepresentations}.

A fixed discretization creates a fundamental trade-off. If it is too coarse, a single state may combine positions with different transition patterns or reward outcomes. If it is too fine, the number of state--action pairs grows, observations become sparse, and planning becomes expensive. State-space design is therefore part of the learning problem in spatial RL \cite{kober2013reinforcement,DoncieuxEtAl2018OpenEnded}.

A single resolution is rarely suitable everywhere. In spatial navigation, fine resolution can be useful near goals, obstacles, and bottlenecks, where small changes in position can alter the best action or its outcome. Coarser resolution is often sufficient in open regions. The representation should therefore refine only where local distinctions affect behavior.

\subsection{Related work}

Existing approaches to spatial resolution in reinforcement-learning navigation can be divided into two broad groups: methods that combine representations at several chosen scales, and methods that modify a single representation during learning.

\paragraph{Predefined multiscale representations.}
One line of work represents the environment simultaneously at several spatial resolutions. Llofriu et al.\ compare single-scale and multiscale place-field representations in goal-directed navigation, showing that larger fields allow learned value to spread quickly across the environment, while combining scales preserves some of the local precision of smaller fields \cite{LlofriuEtAl2015MultiscaleNavigation}. Dukenbaev et al.\ maintain several fixed-resolution layers in parallel and dynamically combine their predictions at each decision point using replay-based reward propagation and scale-dependent weighting \cite{DukenbaevEtAl2026MultiscalePlaceFields}.

Related work also distributes different field sizes non-uniformly across space. Scleidorovich et al.\ evaluate uniform multiscale layers, locally uniform layers, and non-uniform place-field distributions in cluttered environments \cite{ScleidorovichFellousWeitzenfeld2022PlaceFields}. Their non-uniform distributions use smaller fields near goals and obstacle corners and larger fields in open regions; they are manually constructed for each environment rather than adapted online during navigation. These approaches use spatial scales defined in advance, although their contributions to action selection can change.

\paragraph{Online adaptation of the state space.}
A second line of work changes the state representation during learning. Parti-Game adapts the resolution of a continuous state space during model-based, goal-directed control \cite{MooreAtkeson1995PartiGame}. Lee and Lau combine temporal-difference learning with adaptive vector quantization to update a discrete state representation online \cite{LeeLau2004AdaptivePartitioning}. Sinclair, Banerjee, and Yu analyze both model-free and model-based methods that refine hierarchical partitions of the state--action space \cite{SinclairBanerjeeYu2023AdaptiveDiscretization}. Their refinement criterion balances statistical uncertainty against region size. Child regions inherit estimates from their parent, and the model-based version also transfers transition estimates to the finer partition.

Our method combines local refinement and coarsening with an explicit transition model. It reuses part of the learned transition information after a partition change and uses local reward outcomes to decide when more or less spatial detail is needed. The experiments compare this representation with fixed grids within the same learning framework; they do not directly benchmark the methods reviewed above.

\subsection{Aim and contributions}

We study whether a model-based RL agent can adapt a hierarchical spatial partition online while reusing learned transition information. The experiments use a quadtree in two dimensions. Extending the method to other hierarchical partitions would require corresponding split, merge, and transfer rules.

\paragraph{First contribution: reward-based split--merge.}
Our goal is to select, in each region of the environment, the spatial scale that maximizes the local reward signal. We quantify this signal as the reward rate: the fraction of recent executions of an action that obtain a reward. Our guiding hypothesis is that inconsistent reward outcomes may result from a representation that is too coarse: a single cell can group together positions from which the same action succeeds and positions from which it fails. Finer resolution can separate these positions and reveal where reward can be obtained more reliably.

\begin{figure}[H]
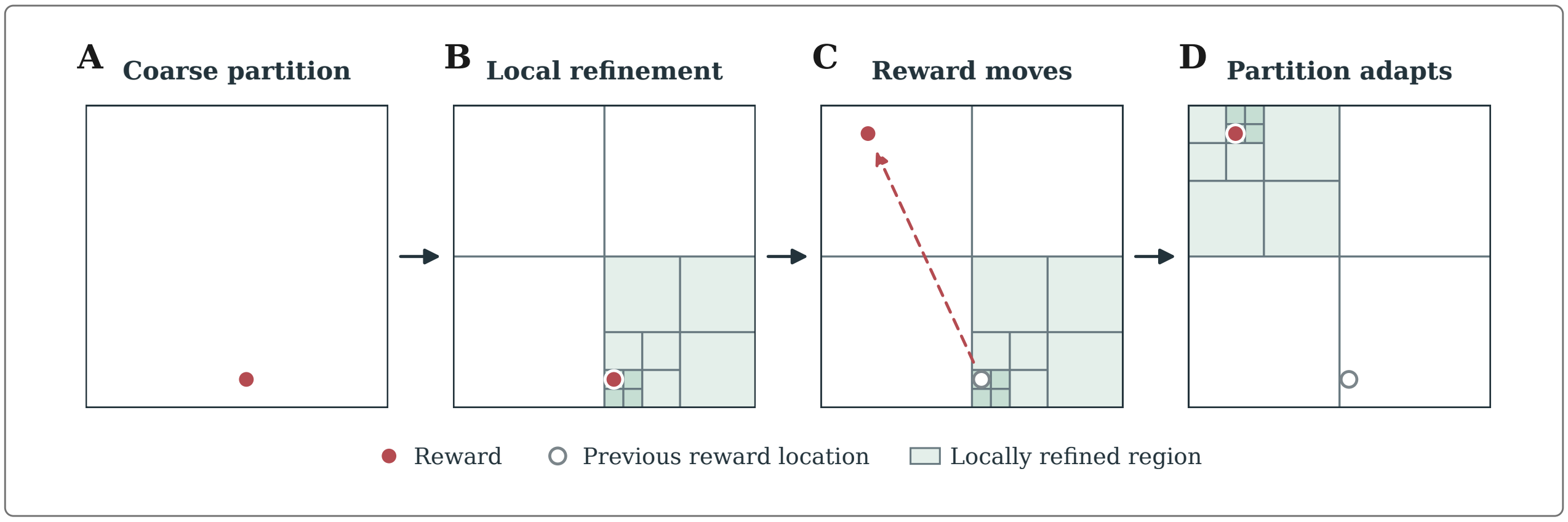

\centering
\begin{FigBox}
\centering
\IncludeIntroFigure{reward_relocation_publication}{0.96\linewidth}
\end{FigBox}
\caption{Conceptual illustration of online adaptive quadtree discretization. (A) The initial partition is coarse. (B) Cells are refined near the reward. (C) The reward moves before the partition adapts. (D) The old reward region coarsens and refinement develops near the new reward. The sequence is schematic and does not show measured data.}
\label{fig:intro_quadtree_discretization}
\end{figure}

The agent therefore tests finer resolution where reward outcomes are mixed and compares the resulting reward rates with those observed at the coarser scale. It retains refinement when a higher local reward rate is observed; when this improvement is absent, or the reward disappears, the representation can return to a coarser scale. This lets the agent concentrate spatial detail where it improves the reward signal and reassign that detail when the reward moves (Figure~\ref{fig:intro_quadtree_discretization}). Recent reward rates are estimated from buffers of \(B\) outcomes; the buffer size is given in Table~\ref{tab:algorithm-variables}. The full split and merge criteria are described in Section~\ref{sec:methods}, and buffer-length choices in Section~\ref{sec:reward-buffer}.

\paragraph{Second contribution: transition-model transfer.}
Transition-model transfer reuses learned counts when the topology changes. The uniform rule redistributes counts over the parent or children, and value iteration uses the resulting model. We also developed a geometric transfer method that routes counts using the relative positions of cells. It did not improve median cumulative reward over simple uniform transfer in our comparisons, so we use uniform transfer in the main experiments. The geometric method and the comparisons with uniform and reset transfer are presented in Supplementary Sections~\ref{sec:supp-transfer} and~\ref{sec:supp-transfer-results}.

The current rule reacts only to reward-rate evidence, not to obstacles, narrow passages, or other geometric constraints considered in related multiscale navigation work \cite{LlofriuEtAl2015MultiscaleNavigation,ScleidorovichFellousWeitzenfeld2022PlaceFields}.

\begin{figure}[H]
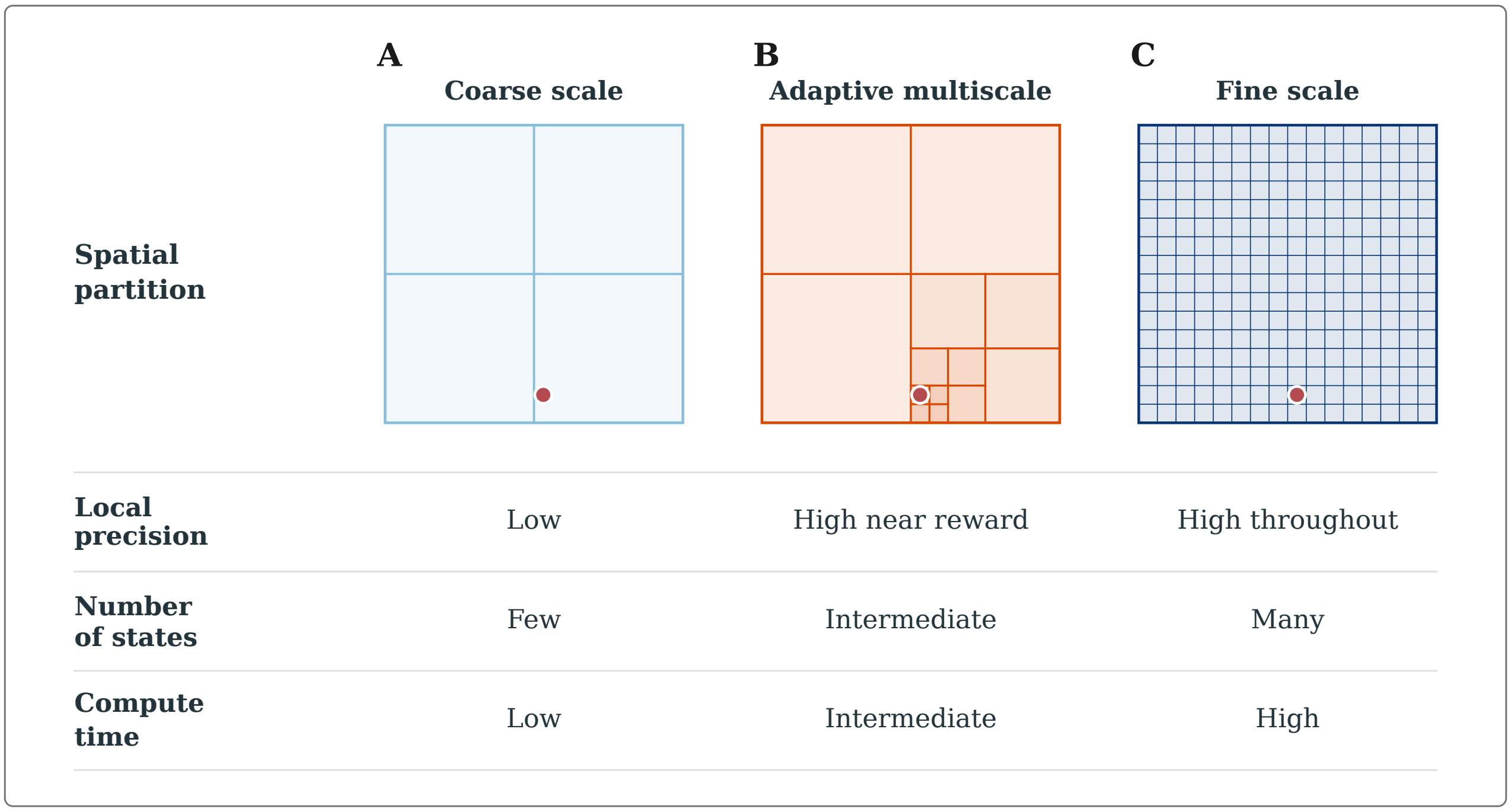

\centering
\begin{FigBox}
\centering
\IncludeIntroFigure{algo_expectations_publication}{0.96\linewidth}
\end{FigBox}
\caption{Expected trade-off among spatial discretizations. Coarse grids use few states but provide little local detail. Adaptive discretization concentrates fine cells near the reward, while a fine grid maintains detail throughout the arena. Dots mark the reward location. The lower rows are qualitative expectations, not measured results.}

\label{fig:intro_scale_expectation}
\end{figure}

The main empirical question is whether local adaptation can provide precise behavior with fewer active states and less planning than a uniformly fine grid. Figure~\ref{fig:intro_scale_expectation} summarizes this expected trade-off. Coarse cells can combine positions from which an action has different reward consequences. Fine grids can distinguish these positions, but create more state--action pairs to sample and more entries to update during planning.
The adaptive method is expected to occupy an intermediate regime, retaining much of the navigational benefit of fine resolution while activating fewer states.

We evaluate this expectation against fixed-scale baselines under fixed and relocated rewards. The fixed-reward condition tests whether resolution concentrates where it is repeatedly useful. Relocation tests whether that detail can be withdrawn and reassigned. We first present the results and discussion, followed by the detailed learning and transfer procedures in Section~\ref{sec:methods}.

  \section{Results}
  \label{sec:results}

  \subsection{Overview of the method and evaluation}
  The task is continuous two-dimensional navigation toward a rewarded region. Fixed-scale agents use a uniform grid at one of five resolutions, while the adaptive agent uses a quadtree whose leaves define its current discrete states. Scale~1 is the coarsest resolution and Scale~5 the finest. The adaptive agent uses recent binary reward outcomes to decide when to split or merge cells. Uniform transfer redistributes transition counts when the partition changes, and value iteration updates action values on the current representation. Geometric transfer and reset are comparison variants. The full learning and transfer procedures are described in Section~\ref{sec:methods}.

  We compare fixed scales 1--5 with the adaptive multiscale agent over 6000~m of cumulative distance, with \(N=20\) runs per condition and the same environment geometry. The fixed-reward condition keeps the reward at its first position throughout. In the relocation condition, the reward moves at 1500, 3000, and 4500~m through the four positions shown in Figure~\ref{fig:supp-reward-configurations}A. Unless noted otherwise, all fixed-scale and adaptive results use a softmax inverse temperature of \(\beta=5\). Both conditions use a 1.5~m square arena and a reward radius of 0.09375~m. This radius is determined by the quadtree geometry: a Scale~4 cell has width \(1.5/2^{4-1}=0.1875\)~m, so the reward disk has half this width as its radius. At the cell-centered reward positions of the main experiments, the disk is inscribed in one Scale~4 cell. All agents use the same center-lock movement rule and scale-dependent discounting; these are detailed in Supplementary Section~\ref{sec:supp-displacement} and Section~\ref{sec:discounting-across-scales}, respectively, with discount parameters in Supplementary Section~\ref{sec:supp-discount}.

  The softmax inverse temperature controls how strongly action selection favors larger \(Q\)-values. We use \(\beta=5\), which permits broader action selection than 10 or 20 for the same values. In this task, 5 also produces fewer rapid changes that undo an earlier split or merge, although 10 and 20 yield more reward. Supplementary Section~\ref{sec:supp-beta} reports the full sweep over \(\beta\in\{1,3,5,10,20\}\) for all six agents.

  Reaching the goal gives a reward of 1 and ends the current episode in all experiments. After each reward collection, the agent starts a new episode from a random position, retaining its learned model. Reward relocation occurs at fixed cumulative distances, making the task nonstationary. The main experiments use a fixed sequence of positions; supplementary tests use randomly generated location sequences at the same relocation distances, either varying the sequence across runs or holding one sequence fixed for every run (Section~\ref{sec:supp-transfer-results}). Movement and reward detection are deterministic; action selection and episode starts are randomized. The supplementary inverse-temperature sweep uses the same task, planning rule, and uniform transfer as the main adaptive experiments.

  We assess behavior using cumulative reward and episode distance, and describe the represented state space using known leaf states and visited state--action pairs. Path inefficiency is episode distance divided by the straight-line distance from its starting position to the reward region. The compute time comparisons use 20 additional runs per agent and reward condition under the same computing conditions. They include value iteration, action selection, split--merge checks and the work needed to apply accepted changes. Measurement details are given in Supplementary Section~\ref{sec:compute-breakdown}.

  \noindent\textbf{Plot conventions.}
  Lines show medians and shaded bands extend from the first to the third quartile (the interquartile range, IQR) across runs. In the compute time breakdown, colored areas show median component costs and the gray band shows the IQR of total cost. In episode comparisons, dots show individual episodes pooled across runs; white markers and black bars show their median and IQR. Dashed vertical lines mark reward relocations. Scale~\(k\) denotes a fixed grid, and Multiscale denotes the adaptive agent. Episode filtering is described in Section~\ref{sec:episode-plot-filtering}.

  \subsection{Experiment 1: Fixed reward}
  \paragraph{Learning curves and state usage.}
  \FramedPlot{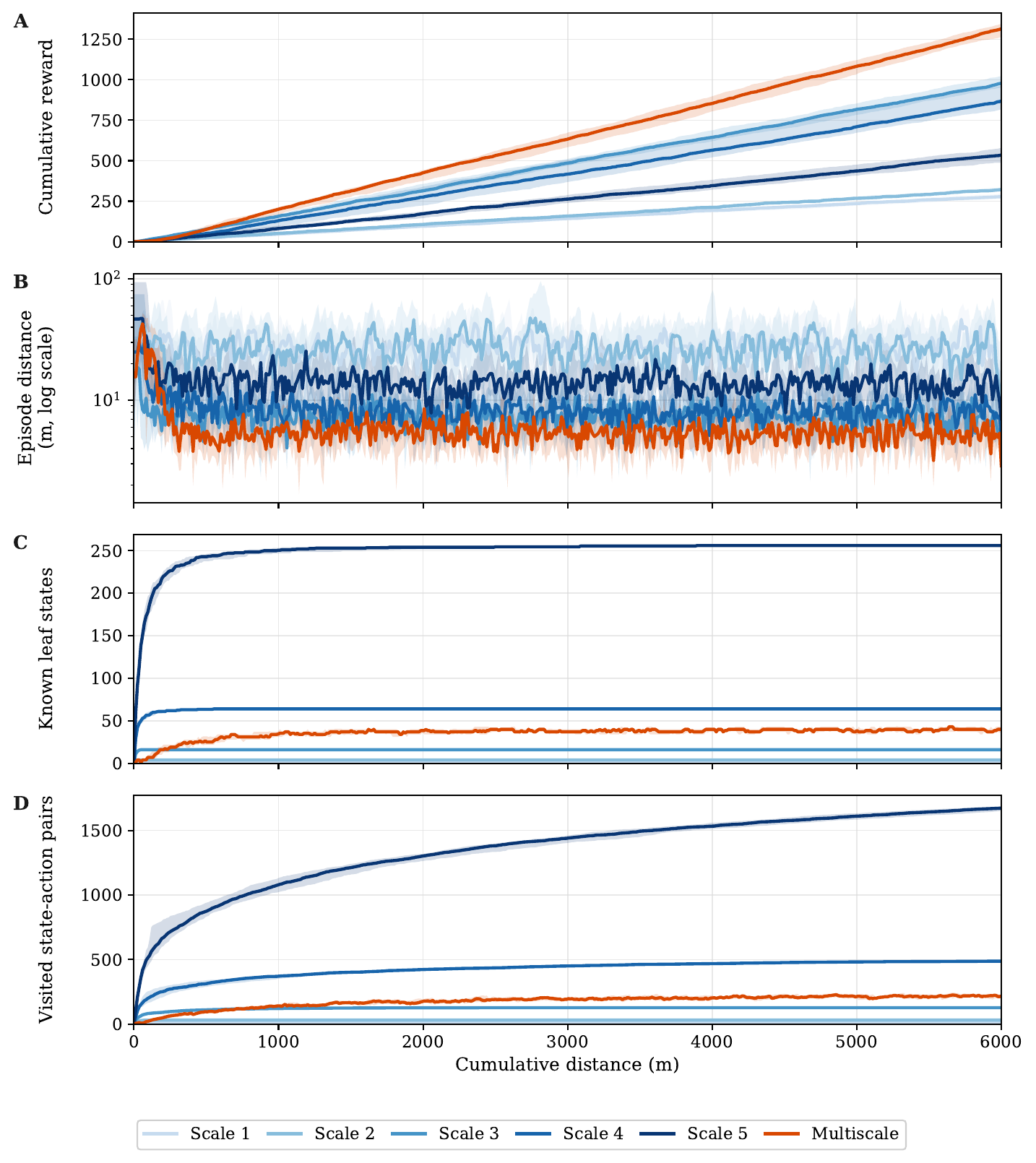}{Fixed-reward experiment (\(\beta=5\), uniform multiscale transfer): fixed scales 1--5 and the adaptive multiscale agent. Panel (A) plots cumulative reward against cumulative distance. Panel (B) plots episode distance against cumulative distance on a log-scaled y-axis. Panel (C) plots the number of known leaf states against cumulative distance. Panel (D) plots the number of visited state--action pairs against cumulative distance. At each x-position, solid lines show the median across \(N=20\) runs and shaded bands show the IQR across runs.\label{fig:results-static-learning}}
  \noindent
  In the fixed-reward setting, median cumulative reward at 6000~m is 1314 for uniform multiscale and 978.5 for fixed Scale~3, the best fixed grid by this measure (Figure~\ref{fig:results-static-learning}). Multiscale earns more reward than each fixed grid in all 20 paired runs. Against Scale~3, the mean paired difference is 310.65 rewards, with a nominal 95\% bootstrap interval of [266.45, 354.95] and a Holm-adjusted sign-test \(p<0.001\) (Section~\ref{sec:beta-statistics}).

  Splits and merges continue beyond the initial period during the 6000~m fixed-reward runs. Supplementary Figure~\ref{fig:supp-fixed-reward-topology-timecourse} shows their separate cumulative counts and their frequency over distance.

  \paragraph{Path inefficiency and compute time by agent.}
  \FramedPlotTall{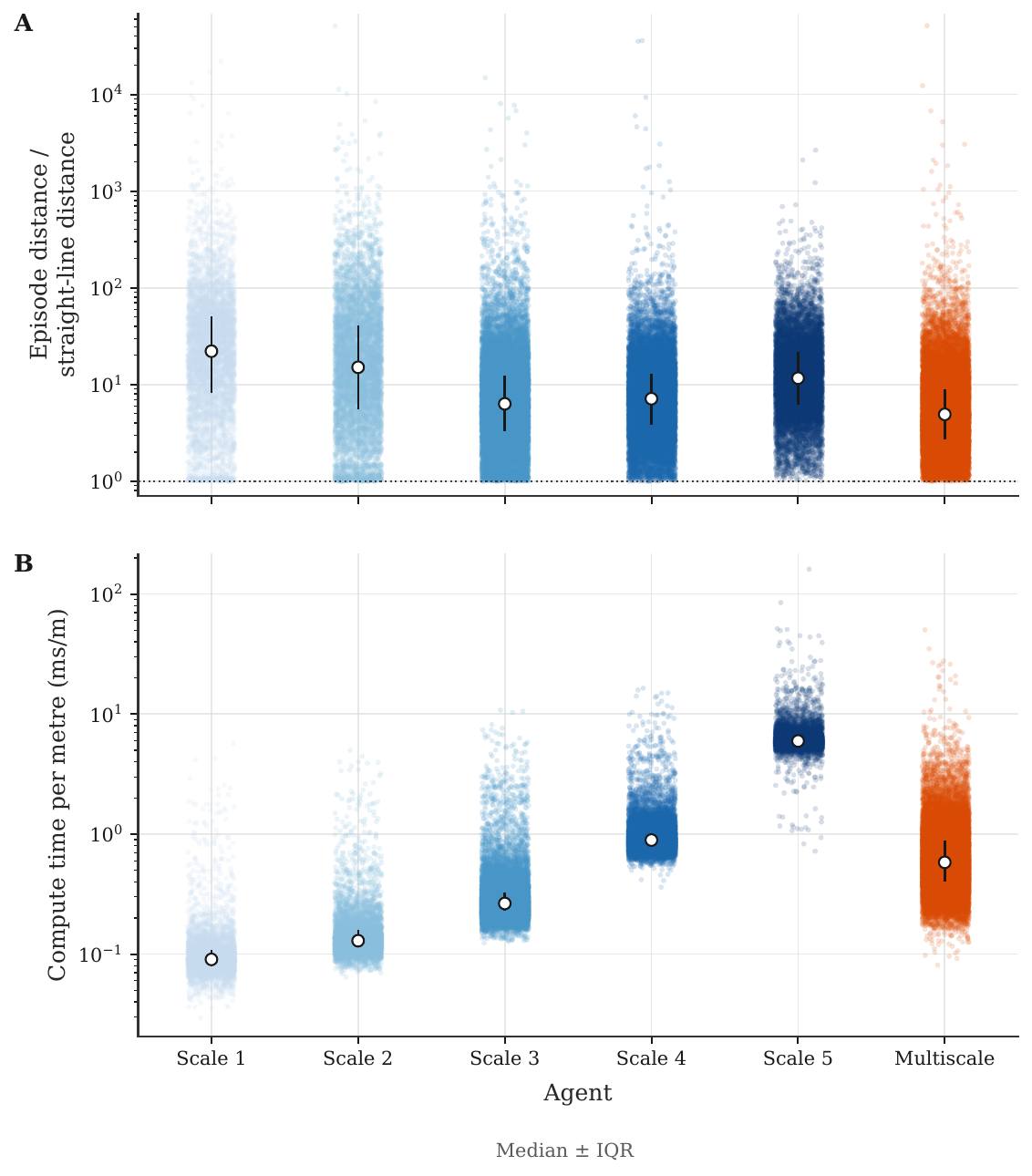}{0.80\textheight}{Episode performance and compute time with a fixed reward (\(\beta=5\), 20 runs per agent). (A) Episode distance divided by the straight-line distance from its starting position to the reward region. (B) Total measured compute time per meter, including value iteration, action selection, split--merge checks and accepted updates. Dots show completed episodes within 6000~m; white markers and black bars show pooled medians and IQRs. Both axes are logarithmic. All agents were measured under the same computing conditions.\label{fig:results-static-cost}}
  \noindent
  In these controlled comparisons, pooled median path inefficiency is 4.91 for multiscale and 6.31 for fixed Scale~3 (Figure~\ref{fig:results-static-cost}). Multiscale has a higher median compute time than Scales~1--3 and a lower median cost than Scales~4 and~5.

  \FloatBarrier
  \subsection{Experiment 2: Reward relocation}
  \paragraph{Learning curves and state usage.}
  \FramedPlot{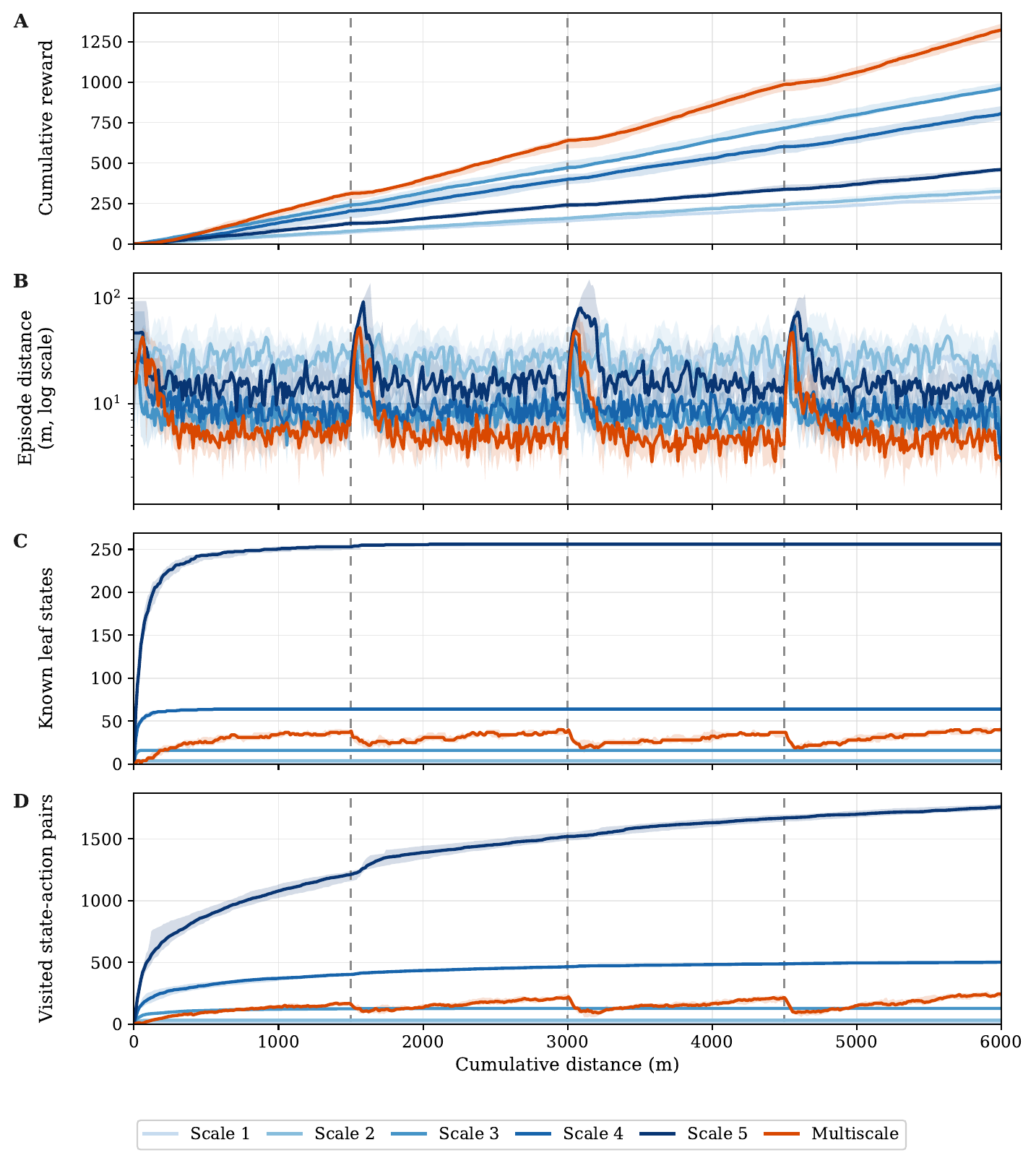}{Reward-relocation experiment (\(\beta=5\), uniform multiscale transfer) using the positions shown in Fig.~\ref{fig:supp-reward-configurations}A. Panel (A) plots cumulative reward against cumulative distance. Panel (B) plots episode distance against cumulative distance on a log-scaled y-axis. Panel (C) plots the number of known leaf states against cumulative distance. Panel (D) plots the number of visited state--action pairs against cumulative distance. Vertical dashed lines mark reward relocations. Solid lines and shaded bands show the median and IQR across \(N=20\) runs.\label{fig:results-relocation-learning}}
  \noindent
  For the adaptive agent, each reward move is followed by a temporary increase in median episode distance (Figure~\ref{fig:results-relocation-learning}). At 6000~m, median cumulative reward is 1322 for uniform multiscale and 962 for fixed Scale~3. Multiscale earns more reward than every fixed grid in all 20 paired runs. Against Scale~3, the mean paired difference is 342.85 rewards, with a nominal 95\% bootstrap interval of [311.75, 373.80] and Holm-adjusted sign-test \(p<0.001\) (Section~\ref{sec:beta-statistics}). Fixed-grid state--action counts can level off once the available pairs have been visited. Adaptive counts can also decrease after a merge, so a rise is not expected at every reward move.

  \paragraph{Path inefficiency and compute time by agent.}
  \FramedPlotTall{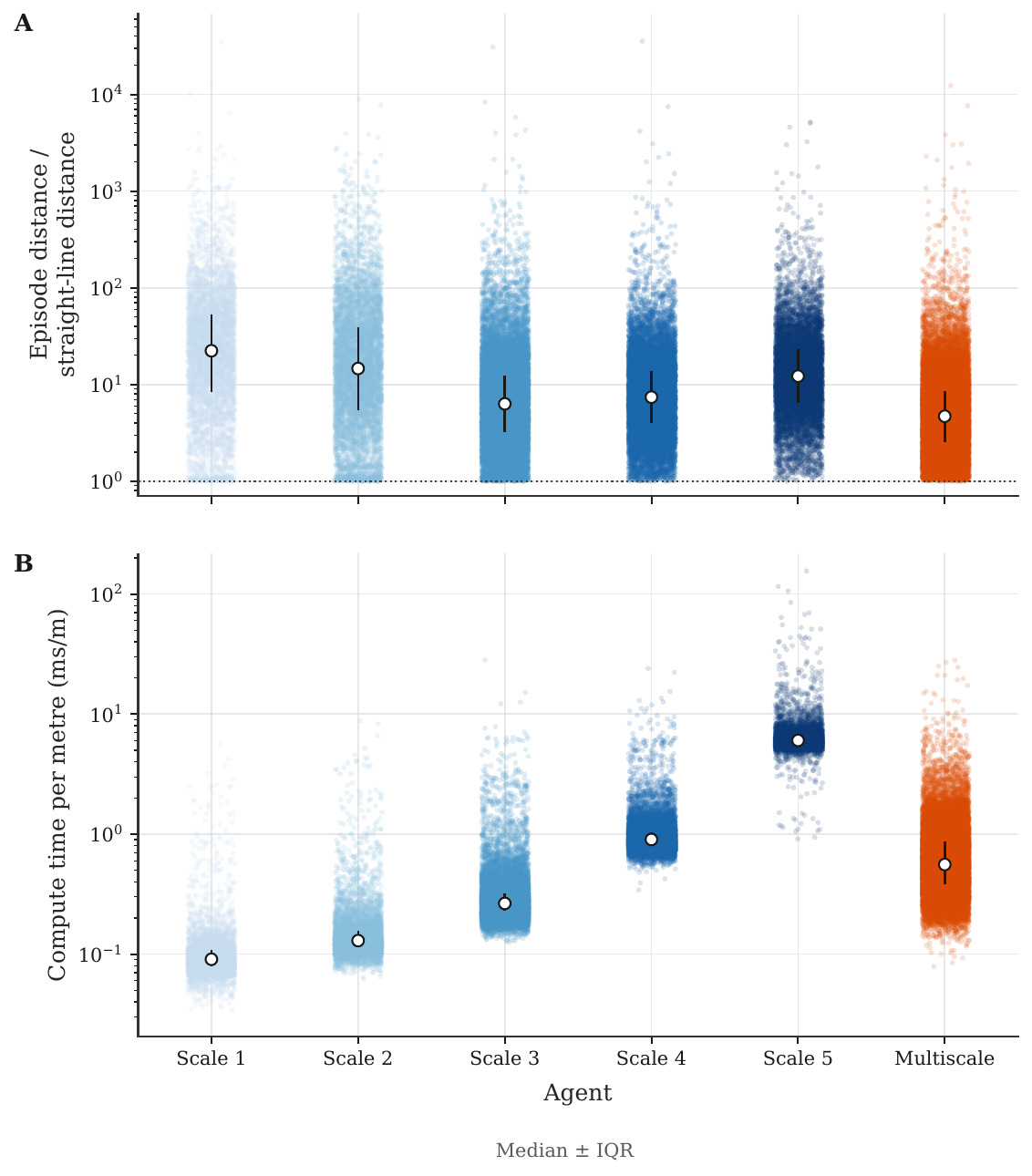}{0.80\textheight}{Episode performance and compute time with reward relocation every 1500~m (\(\beta=5\), 20 runs per agent). (A) Path inefficiency. (B) Total measured compute time per meter, including planning, action selection and split--merge work. Dots show completed episodes within 6000~m; markers and bars show pooled medians and IQRs. Nine path ratios above \(10^5\) are omitted from A; all compute time measurements are retained. The measurement setup and axis limits match Figure~\ref{fig:results-static-cost}.\label{fig:results-relocation-cost}}
  \noindent
  With reward relocation, pooled median path inefficiency is 4.70 for multiscale and 6.31 for fixed Scale~3 (Figure~\ref{fig:results-relocation-cost}). Its median compute time again falls between those of Scales~3 and~4.

  \FloatBarrier
  \subsection{Breakdown of compute time}
  \label{sec:results-cpu-cost}
  Figure~\ref{fig:results-compute-breakdown} breaks down cumulative compute time for multiscale, complementing the episode comparisons in Figures~\ref{fig:results-static-cost} and~\ref{fig:results-relocation-cost}. Value iteration accounts for about 60\% of the measured time. Split--merge checks account for about 10\%. Applying accepted changes, including transferring the learned model, clearing reward buffers and changing the partition, accounts for about 7\% with a fixed reward and 10\% with relocation. The remaining time is spent selecting actions.

  \FramedPlot{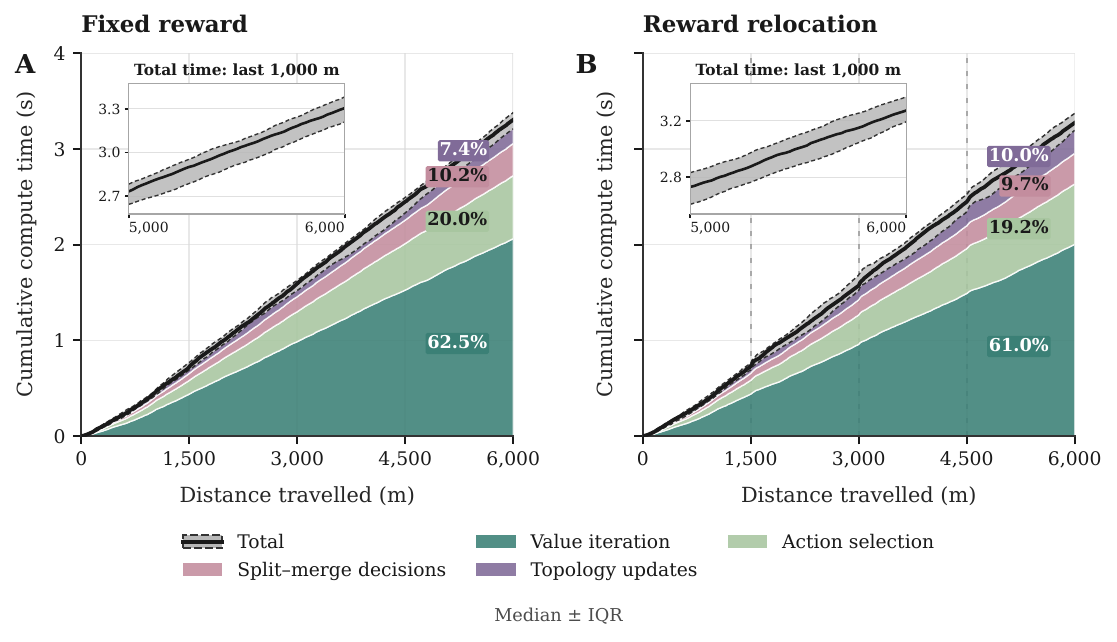}{Cumulative compute time for the multiscale agent with a fixed reward (A) and reward relocation every 1500~m (B), using 20 runs per condition at \(\beta=5\). Colored areas show median costs for value iteration, action selection, split--merge checks and accepted updates. The black line and gray band show the median and IQR of total cumulative compute time. Percentages are calculated from median component costs at 6000~m. Insets enlarge the final 1000~m; dashed lines mark reward moves.\label{fig:results-compute-breakdown}}

  Compute time breakdowns for each fixed-scale agent are given in Supplementary Figures~\ref{fig:supp-cpu-fixed-scale-1}--\ref{fig:supp-cpu-fixed-scale-5}. Cumulative compute time is compared across agents in Supplementary Figure~\ref{fig:supp-compute-all-agents-log}.
  \FloatBarrier

  \subsection{How the multiscale representation changes}
  \FramedPlot{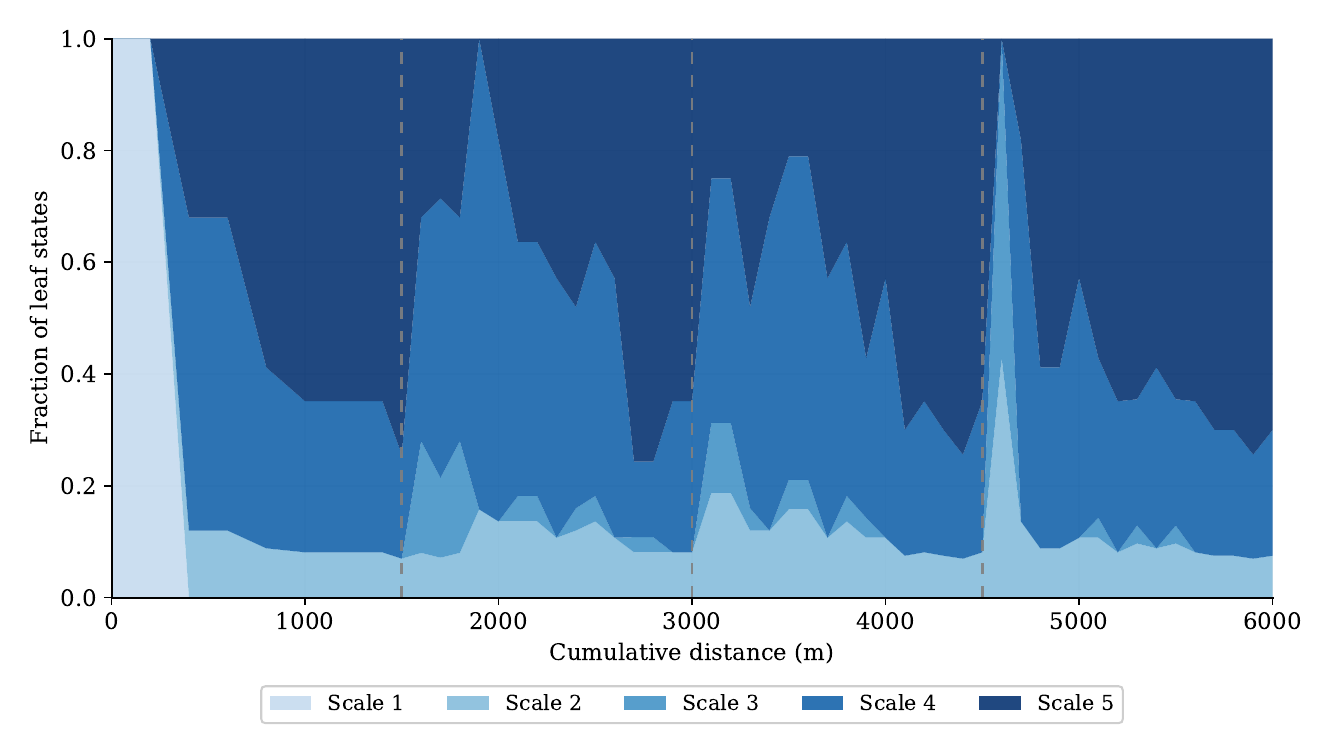}{Fraction of active leaf states at each scale during a representative reward-relocation run (\(\beta=5\), uniform transfer), also shown in Figure~\ref{fig:results-value-maps}. Fractions sum to 1, and straight lines connect saved snapshots. Vertical dashed lines mark reward moves at 1500, 3000, and 4500~m.\label{fig:results-scale-composition}}
  \noindent
  The share of leaves at each scale changes as the agent adapts to reward relocation (Figure~\ref{fig:results-scale-composition}). This plot and the value maps in Figure~\ref{fig:results-value-maps} describe the same episodic run.

  Supplementary Figures~\ref{fig:supp-fixed-reward-topology-timecourse} and~\ref{fig:supp-relocation-topology-timecourse} show when splits and merges occur with fixed and relocated rewards. Median counts of both operations rise in the first 100~m after each reward move.

  \paragraph{Value-map evolution (multiscale).}
  \FramedPlotTall{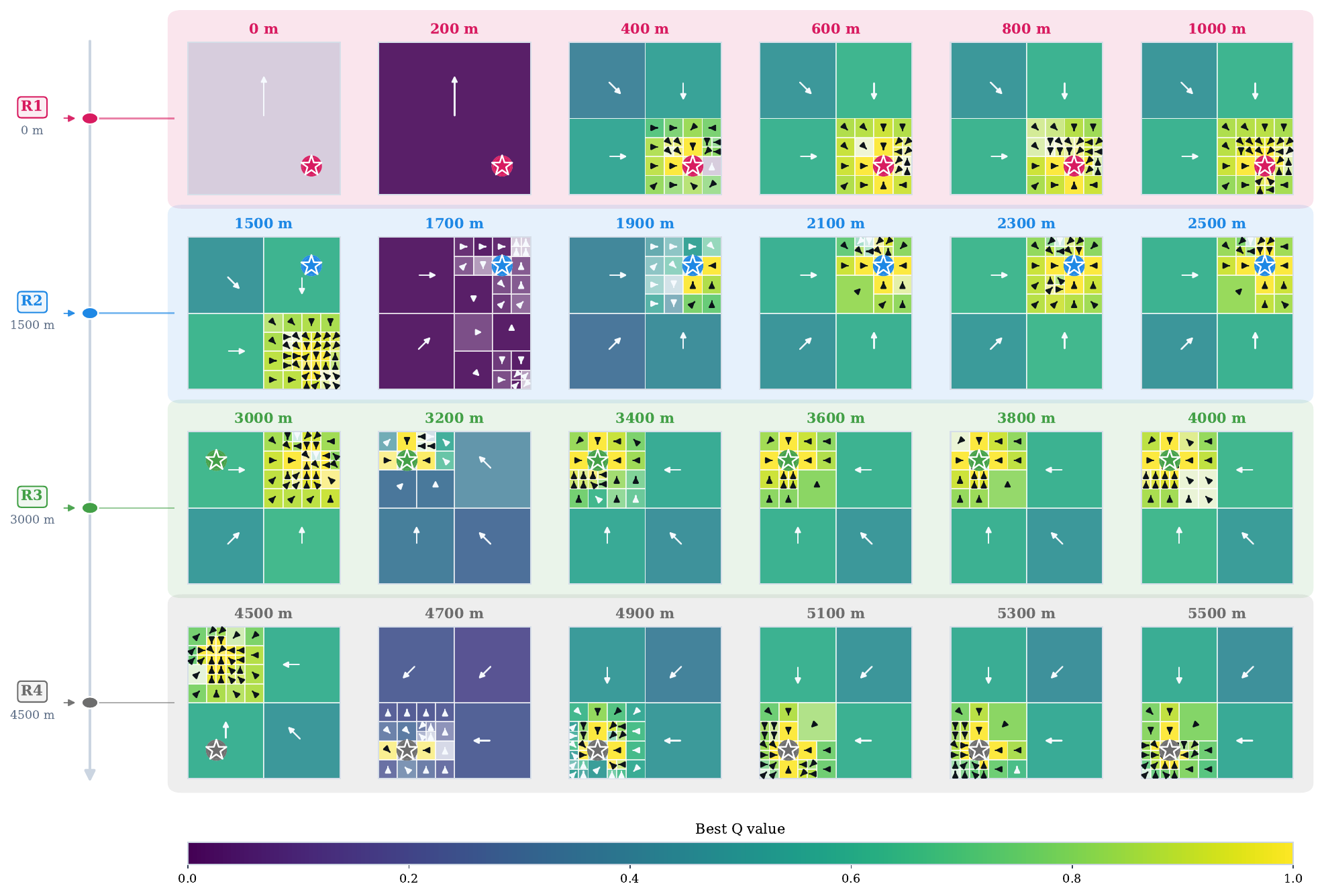}{0.90\textheight}{Value maps for the same representative uniform-transfer run as Figure~\ref{fig:results-scale-composition} (\(\beta=5\)). Each row starts a reward phase at 0, 1500, 3000, or 4500~m and shows snapshots every 200~m for the next 1000~m. The first image after a reward move shows the new goal and the values learned before adapting to it. Cell size shows spatial resolution, arrows show the greedy action, color shows the best \(Q\)-value on a shared 0--1 scale, opacity shows visit count, and the star marks the goal.\label{fig:results-value-maps}}
  \noindent
  After each reward move, fine cells develop near the new reward, while regions near the old reward become coarser (Figure~\ref{fig:results-value-maps}). Fixed-scale snapshots are shown in Supplementary Section~\ref{sec:supp-fixed-scale-maps}.

  \paragraph{Comparison of transfer methods.}
  Uniform transfer has the highest median reward in all six tested reward-location conditions at \(\beta=5\), including the two random-location conditions (Supplementary Figure~\ref{fig:supp-rewiring-learning-curves}). It also has the highest median at \(\beta=1\) and 10 in the main reward layout (Supplementary Figure~\ref{fig:supp-transfer-beta-learning}). These comparisons evaluate reward collection, not transition-model accuracy.

  \FloatBarrier
  \subsection{Sensitivity to action selection}
  Median multiscale reward at 6000~m increases from 370.5 at \(\beta=1\) to 4554 at \(\beta=20\) with a fixed reward, and from 396.5 to 4524 with reward relocation. All 1200 runs in the sweep reached 6000~m. Supplementary Figure~\ref{fig:supp-beta-agent-endpoints} summarizes reward across inverse temperatures, and Figure~\ref{fig:supp-beta-paired-wins} compares multiscale with each fixed grid at the same value.

  Larger inverse temperatures also produce more changes that are soon undone: a split followed by a merge of the same region, or a merge followed by a split. During the later periods after reward relocation, the median percentage undone within 10~m is 0.40\% at \(\beta=5\), 3.51\% at 10, and 12.88\% at 20 (Supplementary Figure~\ref{fig:supp-beta-topology-tradeoff}). These changes measure how often the partition switches back and forth; some may be useful as new evidence arrives. The sweep therefore shows a trade-off between reward collection and the frequency of these changes, rather than a single best inverse temperature for every objective.

  \FloatBarrier

  \section{Discussion and conclusions}
  \label{sec:discussion}
  This study examined whether reward-based split and merge decisions allow a discrete model-based RL agent to adapt its spatial resolution during learning in a continuous, nonstationary navigation task. The agent uses recent reward outcomes to refine or coarsen quadtree cells. Uniform transition transfer reuses count information when the partition changes. The supplementary comparisons evaluate geometric routing and reset as alternatives.
  
  Across the fixed-reward and reward-relocation experiments at \(\beta=5\), multiscale collects more reward than all five fixed grids in the paired comparisons. It has lower pooled median path-inefficiency ratios than the best performing fixed grid by median reward (Scale~3) and uses fewer active states than the finest grid. Refinement shifts toward the new goal after relocation. These findings apply to the tested conditions and 20 runs; further independent runs and other tasks are needed to assess their generality. The inverse-temperature sweep shows that higher values increase reward in this deterministic benchmark, while 5 permits broader action selection and fewer rapid split--merge changes. Robustness under stronger nonstationarity remains to be evaluated.

  We developed the geometric transfer method to test whether using cell positions improves the reuse of transition counts. It did not achieve higher median cumulative reward than simple uniform transfer in our comparisons: uniform led in all six reward-location conditions at \(\beta=5\) and at all three tested inverse temperatures in the main layout. Geometric transfer performed better than reset in the vertical and mixed layouts, but this advantage did not hold across layouts. These results support uniform transfer for the tested task; they do not establish that spatial routing is unhelpful in other tasks. The geometric method and its results are detailed in Supplementary Sections~\ref{sec:supp-transfer} and~\ref{sec:supp-transfer-results}.

  Uniform transfer does not enforce spatial reachability when assigning counts after a split. It can therefore introduce model connections that cannot be traversed in one action under the movement rule. Its higher collected reward in these experiments does not establish that it gives a more accurate transition model. Measuring this model error and evaluating transfer rules that enforce reachability remain future work.

  These results are consistent with the trade-off between broad spatial coverage and local precision described in multiscale navigation models. Place-cell and grid-cell theories suggest that spatial behavior can draw on representations at several scales \cite{OKeefeNadel1978Hippocampus,MoserKropffMoser2008PlaceGrid}. Computational models show that broad fields help value information spread through space, while smaller fields provide precision near goals and obstacles \cite{LlofriuEtAl2015MultiscaleNavigation,ScleidorovichFellousWeitzenfeld2022PlaceFields,DukenbaevEtAl2026MultiscalePlaceFields}. The adaptive quadtree addresses this trade-off by changing resolution locally within a single partition.
  
  We used fixed-scale agents as baselines to compare spatial representations within the same model-based RL framework \cite{SuttonBarto2018ReinforcementLearning}. Comparisons with model-free deep RL \cite{MnihEtAl2015HumanLevelControl,LillicrapEtAl2016ContinuousControl} and model-based deep RL \cite{HafnerEtAl2020DreamToControl} would provide additional benchmarks against other learning methods. These comparisons remain future work and should use the same observations, actions, and interaction budget, while reporting computational cost and model size.

  The current decision rules depend on the reward-buffer length $B=3$ and the minimum number of agreeing children $n_{\min}=2$. Each buffer stores recent reward outcomes for one state--action pair. Short buffers allow recent outcomes to affect the reward estimate quickly. With noisy rewards or stochastic transitions, longer buffers may stabilize estimates and reduce decisions driven by random fluctuations. Larger buffers average over more outcomes, but require more visits and retain older outcomes longer after a reward change. For agreement-based merging, two children, including the current leaf, must agree on the action with the highest recent reward rate and have full buffers for that action. Increasing $n_{\min}$ requires more children to agree, making this merge condition more conservative. Further experiments should measure how these choices affect reward collection, adaptation speed, and the number of active cells.

  Extending the method beyond two-dimensional navigation would require a suitable hierarchical partition and transfer rules. Joint-angle control, for example, would require handling angular coordinates. An octree in three dimensions would create eight children per split, increasing the number of reward buffers to sample. Such extensions need an evaluation of both performance and observation requirements. Possible ways to gather or reduce the required evidence include curiosity-driven exploration \cite{chartouny2025curiosity} and splitting along one coordinate at a time.
  
  The approach may also be useful where precise control is needed only in particular regions, such as navigating through a narrow passage, moving a gripper around an object, or approaching a person \cite{kober2013reinforcement,DoncieuxEtAl2018OpenEnded}. These applications would require criteria that respond to obstacles and movement constraints, beyond the reward-rate evidence used here. Performance under stochastic transitions, noisy rewards, and partial observability also remains to be evaluated. Within the navigation tasks studied here, the results show that local reward evidence can guide changes in spatial resolution, allowing the agent to maintain detail near its goal without maintaining a fine grid across the whole arena.
  
  \section{Materials and Methods}
  \label{sec:methods}
  \subsection{Adaptive state representation}
  The experiments use a quadtree: a square region is recursively divided into four equal quadrants, and the current leaves define the discrete \emph{states} used for planning. Local refinement replaces one leaf with its children; coarsening restores their parent. Other state spaces would require an appropriate hierarchy and corresponding transfer rules.

  Scale levels run from 1 to 5, corresponding to tree depths 0 to 4. At each finer scale, the number of cells in a complete partition increases by a factor of 4.
  A split replaces one active leaf with four child leaves, while a merge replaces four sibling leaves with their parent. The scale hierarchy, child-index convention, and definitions of the quadtree hierarchy terms used in the algorithms are provided in Supplementary Section~\ref{sec:supp-quadtree-hierarchy}.

  \subsection{Model and planning variables}
  Each current quadtree leaf is treated as a discrete state \(s\). Actions \(a\) select one of eight compass directions, ordered clockwise from north. For each pair \((s,a)\), the model stores:
  \begin{enumerate}
  \item the state--action value \(Q(s,a)\);
  \item transition counts \(N(s,a,s')\) over next states \(s'\) for actions that do not reach the goal;
  \item conditional next-state probabilities \(\hat{P}(s'\mid s,a)\) derived from those nonterminal counts;
  \item the total nonterminal model count \(N_{\mathrm{nt}}(s,a)=\sum_{s'} N(s,a,s')\), including transferred counts, and a separate visit count that records all executed actions;
  \item a reward buffer of maximum length \(B\) that stores recent binary reward outcomes and is used to compute the reward rate \(\RR(s,a)\).
  \end{enumerate}

  \subsubsection{Transition model update}
  After observing an action \(s \xrightarrow{a} s'\) that does not reach the goal:
  \[
  N(s,a,s') \leftarrow N(s,a,s')+1,\qquad
  N_{\mathrm{nt}}(s,a)\leftarrow N_{\mathrm{nt}}(s,a)+1,\qquad
  \hat{P}(s'\mid s,a) = \frac{N(s,a,s')}{N_{\mathrm{nt}}(s,a)}.
  \]
  These probabilities describe the next state conditional on the episode continuing. A rewarded action updates the visit count and reward buffer but adds no transition to this continuation model. Its terminal endpoint can still be marked as a known leaf. Moving the agent to the next random starting position is not a learned transition. A row with no observed or transferred counts has zero next-state probabilities.

  \subsubsection{Reward buffer and reward rate}
  \label{sec:reward-buffer}
  For each state--action pair \((s,a)\), the agent maintains a reward buffer \(\RewardBuf(s,a)\). After action \(a\) is executed in state \(s\), the observed reward \(r_t\) is converted to a binary reward outcome
  \[
  z_t=\mathbf{1}[r_t>0],
  \]
  where \(z_t=1\) is a reward hit and \(z_t=0\) is a reward miss. This outcome is appended to \(\RewardBuf(s,a)\). The reward buffer keeps the \(B\) most recent outcomes, removing the oldest when a new outcome is added to a full reward buffer.

  The reward rate \(\RR(s,a)\) is the fraction of reward hits in the reward buffer and is defined as zero when the buffer is empty:
  \begin{equation}
  \label{eq:reward-rate}
  \RR(s,a)=
  \begin{cases}
  \dfrac{1}{|\RewardBuf(s,a)|}\displaystyle\sum_{z\in\RewardBuf(s,a)}z,
  & |\RewardBuf(s,a)|>0,\\[0.7em]
  0, & |\RewardBuf(s,a)|=0.
  \end{cases}
  \end{equation}
  Both the reward buffer and the reward rate in Equation~\eqref{eq:reward-rate} are specific to \((s,a)\); neither depends on the next state \(s'\) reached. Because rewards are binary in these experiments (\(r_t\in\{0,1\}\)), \(z_t=r_t\), so the reward rate is also the immediate reward estimate used for planning:
  \[
  \hat r(s,a)=\RR(s,a).
  \]
  Value iteration uses \(\hat r(s,a)\) as its immediate reward term. The split decision uses the same reward buffer to check whether recent executions include both reward hits and reward misses. With non-binary rewards, the hit fraction would differ from the mean reward value, so the immediate reward estimate would need to be computed separately.

  \subsubsection{Value iteration on leaf states}
  Planning uses value iteration on the known leaf states \cite{SuttonBarto2018ReinforcementLearning}. It stops when \(\max_{s,a}|Q_{k+1}(s,a)-Q_k(s,a)|<\varepsilon_{\mathrm{VI}}\), where \(\varepsilon_{\mathrm{VI}}\) is the convergence tolerance.
  Each sweep applies the Bellman update:
  \begin{equation}
  \label{eq:bellman}
  Q_{k+1}(s,a)
  =
  \hat r(s,a)
  +
  \gamma(s)\bigl[1-\RR(s,a)\bigr]\sum_{s'} \hat{P}(s'\mid s,a)\max_{a'} Q_k(s',a').
  \end{equation}
  The recent reward rate in Equation~\eqref{eq:bellman} estimates the probability of reaching the goal. Such an outcome ends the episode and has no future-value term, so continuation is weighted by \(1-\RR(s,a)\). With initial values of zero, binary unit rewards, and the discount factors used here, the update keeps action values between 0 and 1.

  Actions are sampled using the softmax policy
  \begin{equation}
  \label{eq:softmax}
  \pi(a\mid s)=\frac{\exp(\beta Q(s,a))}{\sum_{b\in\Aset}\exp(\beta Q(s,b))},\qquad \beta=5,
  \end{equation}
  except in the supplementary inverse-temperature sweep. For the same unequal action values, increasing \(\beta\) in Equation~\eqref{eq:softmax} concentrates probability on higher-valued actions.

  \subsection{Online learning and representation update}
  Table~\ref{tab:algorithm-variables} summarizes the notation and parameter values used in the learning and representation-update algorithms.

  \begingroup
  \small
  \setlength{\tabcolsep}{4pt}
  \renewcommand{\arraystretch}{1.08}
  \Needspace{20\baselineskip}
  \captionsetup{hypcap=false}
  \captionof{table}{Notation and parameter values used in the algorithms.}
  \label{tab:algorithm-variables}
  \edef\NotationTableNumber{\thetable}
  \begin{NotationPanel}{Planning and learned model}{planning}{topology}{gray}
  \NotationRow{\label{tab:notation-planning-start}\(s_t,s_{t+1}\)}{current and next leaf state}{dynamic}
  \NotationRow{\(a_t,a,\Aset\)}{selected action, generic action, and ordered action set}{\(\Aset=\{a_0,\ldots,a_7\}\); \(\arg\max\) ties use the lowest index}
  \NotationRow{\(\Trans(s,a,s')\)}{nonterminal model count from \(s\) to \(s'\) under \(a\), including transferred counts}{learned and transferred}
  \NotationRow{\(\Prob(s'\mid s,a)\)}{next-state probability conditional on continuation, computed from \(\Trans\)}{learned online}
  \NotationRow{\(\Qval(s,a)\)}{state--action value}{updated by value iteration}
  \NotationRow{\(\hat r(s,a)=\RR(s,a)\)}{immediate reward estimate}{dynamic}
  \NotationRow{\(\varepsilon_{\mathrm{VI}}\)}{value-iteration tolerance}{\(10^{-3}\)}
  \NotationRow{\(\beta\)}{softmax inverse temperature}{\(5\); varied in the supplementary sweep}
  \NotationRow[\bottomrule]{\label{tab:notation-planning-end}\(\gamma(\ell)\)}{discount at scale \(\ell\)}{\shortstack[l]{\(0.500,0.707,0.841\)\\\(0.917,0.958\)}}
  \end{NotationPanel}
  \begin{NotationPanel}{Topology}{topology}{reward}{gray}
  \NotationRow{\label{tab:notation-topology-start}\(p\)}{parent considered for merge, or leaf replaced during split}{dynamic}
  \NotationRow{\(\Leaves\)}{active leaf states}{dynamic set}
  \NotationRow{\(\Leaves_{\mathrm{known}}\)}{active leaves represented in the learned model}{subset of \(\Leaves\)}
  \NotationRow{\(\Children=\{c_0,c_1,c_2,c_3\}\)}{children of \(p\)}{\(\Nchildren=4\)}
  \NotationRow[\bottomrule]{\label{tab:notation-topology-end}\(w_i\)}{integer share assigned to child \(c_i\) by \textsc{UniformShares}}{four shares summing to the original count}
  \end{NotationPanel}
  \begin{NotationPanel}{Reward buffer and topology decisions}{reward}{}{blue}
  \NotationRow{\label{tab:notation-reward-start}\(\Bbuf\)}{capacity of each reward buffer}{\(3\)}
  \NotationRow{\(\RewardBuf(s,a)\)}{\(\Bbuf\) most recent binary reward outcomes for \((s,a)\)}{at most \(\Bbuf\) entries}
  \NotationRow{\(\RR(s,a)\)}{reward rate; fraction of reward hits in \(\RewardBuf(s,a)\), or zero when empty}{\([0,1]\)}
  \NotationRow{\(\Aset_{\mathrm{tried}}(x)\)}{actions executed in \(x\) since initialization at its current scale}{subset of \(\Aset\)}
  \NotationRow{\(a^\star,a_i^\star\)}{highest-reward-rate sampled actions in the current state and child \(c_i\)}{\(\varnothing\) if no action has been tried}
  \NotationRow{\(\HitCount\)}{reward hits in the selected reward buffer}{\(0,\ldots,\Bbuf\)}
  \NotationRow{\(\Lmax\)}{finest allowed scale}{\(5\)}
  \NotationRow{\(n_{\mathrm{full}}\)}{children with at least one full reward buffer}{\(0,\ldots,\Nchildren\)}
  \NotationRow{\(n_{\mathrm{agree}}\)}{children selecting \(a^\star\) with a full reward buffer for it}{\(0,\ldots,\Nchildren\)}
  \NotationRow{\(n_{\min}\)}{agreeing children required}{\(2\)}
  \NotationRow{\(\RR_{\max}\)}{highest child reward rate}{\([0,1]\)}
  \NotationRow[\bottomrule]{\label{tab:notation-reward-end}\(\RR_{\mathrm{parent}}(p)\)}{highest reward rate in \(p\), saved immediately before splitting}{unset or \([0,1]\)}
  \end{NotationPanel}
  \endgroup

  \FloatBarrier
  \subsubsection{Algorithm overview}
  Algorithm~\ref{alg:main-rl-loop} defines one control step for the adaptive agent. Fixed-scale agents omit the split and merge tests. Algorithms~\ref{alg:merge-decision} and~\ref{alg:split-decision} give these tests, while Algorithms~\ref{alg:merge-transition-update} and~\ref{alg:split-transition-update} transfer counts after an accepted change. The following five steps explain the procedure.

  Topology decisions use immediate reward rates; action selection uses \(Q\), which also includes future rewards. Let \(\Aset_{\mathrm{tried}}(x)\) contain the actions executed in \(x\) since its initialization at the current scale. For a nonempty set, Equation~\eqref{eq:topology-action} selects the action with the highest reward rate:
  \begin{equation}
  \label{eq:topology-action}
  a^\star(x)=\arg\max_{a\in\Aset_{\mathrm{tried}}(x)}\RR(x,a),
  \end{equation}
  Ties follow the fixed action order. If no action has been tried, set \(a^\star(x)=\varnothing\). This can occur for an unvisited sibling after a split, even though transferred transition counts may already exist. In the main loop, \(s_t\) has just supplied an action outcome before either decision test, so its selected action is always defined. A sampled action with zero reward rate is still defined.

  \vspace{0.7em}
  \Needspace{5\baselineskip}
  \noindent\textbf{Step 1. Act, update topology, and replan.}
  \begin{AlgoNote}
  At each control step, the agent selects an action from the softmax policy based on \(Q(s_t,\cdot)\), executes it, and records the transition and binary reward outcome. It then updates the transition probabilities and reward rate, tests a merge, and tests a split only if the merge is rejected. A reactivated parent and newly created children start with zero action values, zero reward rates, and empty reward buffers. Whether or not the topology changes, value iteration runs to convergence on the known active leaves.
  \end{AlgoNote}

  \vspace{0.5em}
  \Needspace{26\baselineskip}
  \begin{ArticleAlgorithm}{Main learning loop}
  \label{alg:control_step}
  \label{alg:main-rl-loop}
  \footnotesize
  \begin{algorithmic}[1]
  \Require current leaf \(s_t\), learned model, reward buffers, and current partition
  \State sample \(a_t\sim\pi(\cdot\mid s_t)\) with inverse temperature \(\beta\)
  \State execute \(a_t\), observe \(s_{t+1}\) and \(r_t\)
  \If{\(r_t=0\)}
      \State \(\Trans(s_t,a_t,s_{t+1})\gets\Trans(s_t,a_t,s_{t+1})+1\)
      \State update \(\Prob(\cdot\mid s_t,a_t)\) from \(\Trans(s_t,a_t,\cdot)\)
  \EndIf
  \State increment the visit count for \((s_t,a_t)\); mark \(s_t,s_{t+1}\) as known
  \State append \(\mathbf{1}[r_t>0]\) to \(\RewardBuf(s_t,a_t)\)
  \State update \(\RR(s_t,a_t)\)
  \State \(p\gets\operatorname{parent}(s_t)\)
  \If{\textsc{MergeDecision}(\(p,s_t\))}
      \State \textsc{MergeTransitionUpdate}(\(p\))
  \ElsIf{\textsc{SplitDecision}(\(s_t\))}
      \State \textsc{SplitTransitionUpdate}(\(s_t\))
  \EndIf
  \State \(\Qval\gets\textsc{ValueIteration}(\Leaves_{\mathrm{known}},\Prob,\RR,\Qval)\)
  \If{\(r_t=1\)}
      \State start a new episode from a random position, retaining the learned model
  \EndIf
  \State \(s_{t+1}\gets\) active leaf containing the agent's current position
  \end{algorithmic}
  \end{ArticleAlgorithm}

  \vspace{0.9em}
  \Needspace{5\baselineskip}
  \noindent\textbf{Step 2. Decide whether to merge.}
  \begin{AlgoNote}
  A merge is tested only if \(p\) exists and all four children are active leaves. The current leaf's highest-reward-rate sampled action, \(a^\star\), is the reference. A child agrees when it selects the same action and its buffer for that action is full; an unvisited child does not agree. A merge requires either agreement from at least \(n_{\min}\) children with a full reference buffer in the current leaf, or a full buffer and zero reward rate in every child. In both cases, the saved parent reward rate must be at least the highest current child reward rate.
  \end{AlgoNote}

  \begin{ArticleAlgorithm}{Merge decision}
  \label{alg:merge-decision}
  \label{alg:merge_logic}
  \small
  \begin{algorithmic}[1]
  \Require parent \(p\), current leaf \(s_t\) after its reward-buffer update, and saved parent reward rate
  \Ensure \textbf{True} if the merge is accepted; \textbf{False} otherwise
  \State \textbf{if} \(p\) does not exist or \(\Children\nsubseteq\Leaves\) \textbf{then return} \textbf{False}
  \State \(a^\star\gets\arg\max_{a\in\Aset_{\mathrm{tried}}(s_t)}\RR(s_t,a)\)
  \State for each child \(c_i\), set \(a_i^\star\gets\arg\max_{a\in\Aset_{\mathrm{tried}}(c_i)}\RR(c_i,a)\), or \(\varnothing\) if unvisited
  \State \(n_{\mathrm{full}}\gets\) number of children with at least one full reward buffer
  \State \(n_{\mathrm{agree}}\gets\) number selecting \(a^\star\) with a full buffer for it
  \State \(\RR_{\max}\gets\max_{c_i\in\Children,\,a\in\Aset}\RR(c_i,a)\)
  \If{\(\RR_{\mathrm{parent}}(p)<\RR_{\max}\)}
      \State \Return \textbf{False}
  \EndIf
  \If{\(|\RewardBuf(s_t,a^\star)|=\Bbuf\) and \(n_{\mathrm{agree}}\ge n_{\min}\)}
      \State \Return \textbf{True}
  \EndIf
  \If{\(n_{\mathrm{full}}=\Nchildren\) and \(\RR_{\max}=0\)}
      \State \Return \textbf{True}
  \EndIf
  \State \Return \textbf{False}
  \end{algorithmic}
  \end{ArticleAlgorithm}

\begin{figure}[H]
  \centering
  \begin{FigBox}[left=0pt,right=0pt,top=0pt,bottom=0pt,boxsep=0pt]
  \centering
  \includegraphics[width=\linewidth,height=0.78\textheight,keepaspectratio]{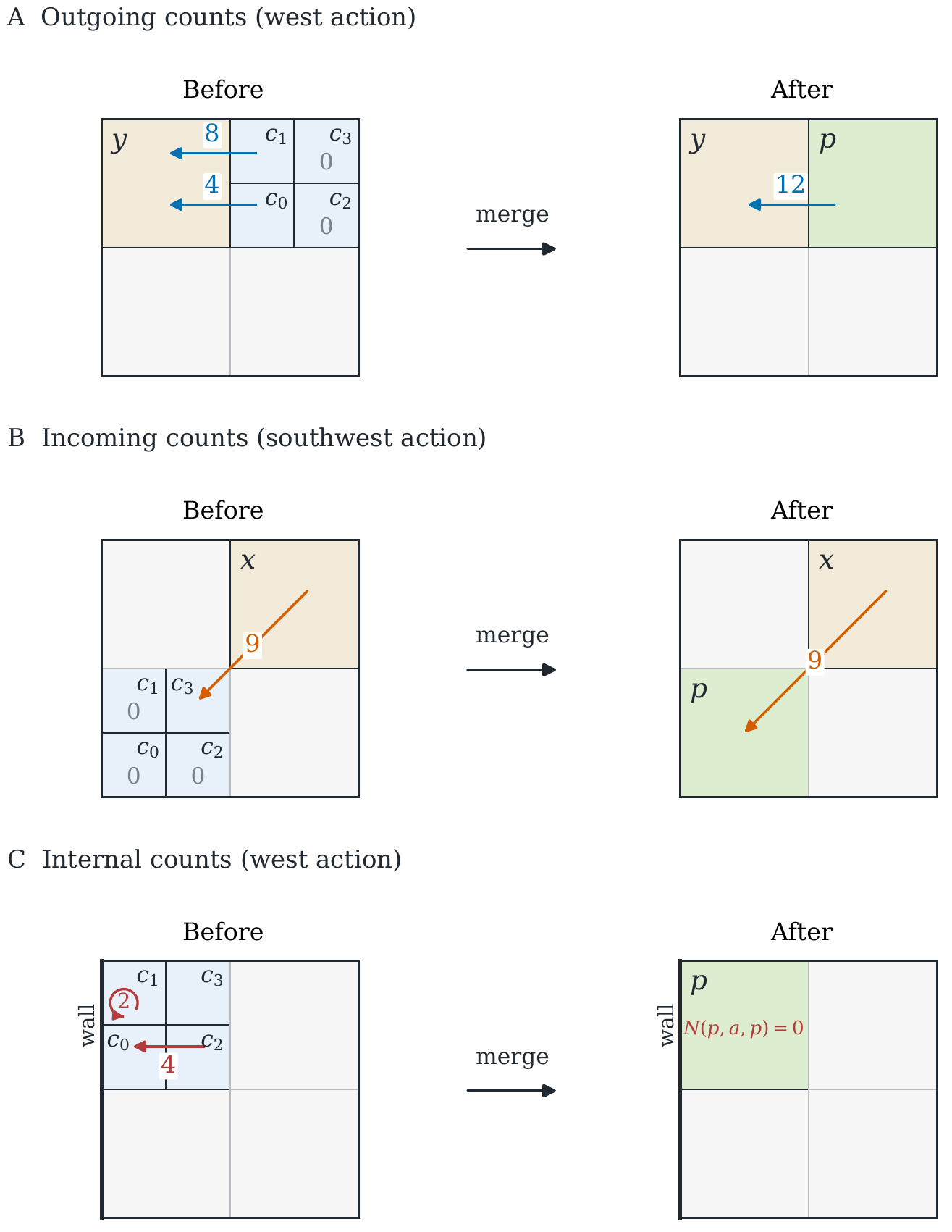}
  \end{FigBox}
  \caption{Uniform transition transfer during a merge. Each panel shows an independent quadtree configuration and one fixed action. Arrows illustrate feasible one-action transitions; numbers are illustrative stored counts. Gray cells provide arena context. (A) Westward counts of 4 and 8 to the same coarser neighbor \(y\) sum to 12. (B) A southwest corner-entry count of 9 into \(c_3\) is redirected to \(p\). (C) The between-child count of 4 and the wall self-count of 2 are both discarded by the merge rule, so the inherited count is \(N(p,a,p)=0\). Parent self-transitions are learned anew.}
  \label{fig:merge-transition-update}
  \end{figure}

  \vspace{0.9em}
  \Needspace{5\baselineskip}
  \noindent\textbf{Step 3. Transfer counts after merge.}
  \begin{AlgoNote}
  After a merge is accepted, the four child leaves are replaced by their parent \(p\). For each action, outgoing counts to the same external state are summed, and external incoming counts are redirected to \(p\). An external state lies outside the parent block. Counts within the block, including child self-transitions, are discarded (Figure~\ref{fig:merge-transition-update}). The parent starts with zero action values, reward rates, and visit counts, and empty reward buffers. The changed probabilities are recomputed, and the main loop replans on the known active leaves.

  This rule reuses only part of the learned model. Action stopping depends on the current partition (Supplementary Section~\ref{sec:supp-displacement}), so a movement that stopped in another child before the merge may continue farther afterward. The rule also discards wall-blocked self-transitions that may remain relevant at the parent scale; parent self-transitions must be learned again.
  \end{AlgoNote}

  \begin{ArticleAlgorithm}{Merge transition update; see Fig.~\ref{fig:merge-transition-update}}
  \label{alg:merge-transition-update}
  \small
  \begin{algorithmic}[1]
  \Require parent \(p\), its four child leaves \(\Children\), and current model
  \State initialize \(p\) with zero values, reward rates, and visit counts, and empty reward buffers
  \State clear the outgoing transition counts of \(p\)
  \For{each action \(a\)}
      \State for each external destination \(y\), set \(\Trans(p,a,y)\gets\sum_{c_i\in\Children}\Trans(c_i,a,y)\)
      \State for each external source \(x\), set \(\Trans(x,a,p)\gets\sum_{c_i\in\Children}\Trans(x,a,c_i)\)
      \State \(\Trans(p,a,p)\gets0\)
  \EndFor
  \State clear all child data, including their transition rows and columns
  \State replace \(\Children\) by the known parent \(p\) in \(\Leaves\)
  \State recompute changed \(\Prob(\cdot\mid s,a)\) from \(\Trans(s,a,\cdot)\)
  \State clear \(\RR_{\mathrm{parent}}(p)\)
  \end{algorithmic}
  \end{ArticleAlgorithm}

  \FloatBarrier
  \FloatBarrier

  \vspace{0.9em}
  \Needspace{5\baselineskip}
  \noindent\textbf{Step 4. Decide whether to split.}
  \begin{AlgoNote}
  The split test uses the sampled action \(a^\star\) with the highest reward rate in the current leaf. A leaf below the finest allowed scale is split only when the full reward buffer for \(a^\star\) contains both a reward hit and a reward miss, so \(0<\HitCount<\Bbuf\).
  \end{AlgoNote}

  \begin{ArticleAlgorithm}{Split decision}
  \label{alg:split-decision}
  \label{alg:split_logic}
  \small
  \begin{algorithmic}[1]
  \Require current leaf \(s_t\) after its reward-buffer update, and finest allowed scale \(\Lmax\)
  \Ensure \textbf{True} if the split is accepted; \textbf{False} otherwise
  \State \(a^\star\gets\arg\max_{a\in\Aset_{\mathrm{tried}}(s_t)}\RR(s_t,a)\)
  \State \(\HitCount\gets\sum_{z\in\RewardBuf(s_t,a^\star)}z\)
  \If{\(\operatorname{scale}(s_t)<\Lmax \land \lvert\RewardBuf(s_t,a^\star)\rvert=\Bbuf \land 0<\HitCount<\Bbuf\)}
      \State \Return \textbf{True}
  \EndIf
  \State \Return \textbf{False}
  \end{algorithmic}
  \end{ArticleAlgorithm}

\begin{figure}[H]
  \centering
  \begin{FigBox}
  \centering
  \includegraphics[width=\linewidth,height=0.78\textheight,keepaspectratio]{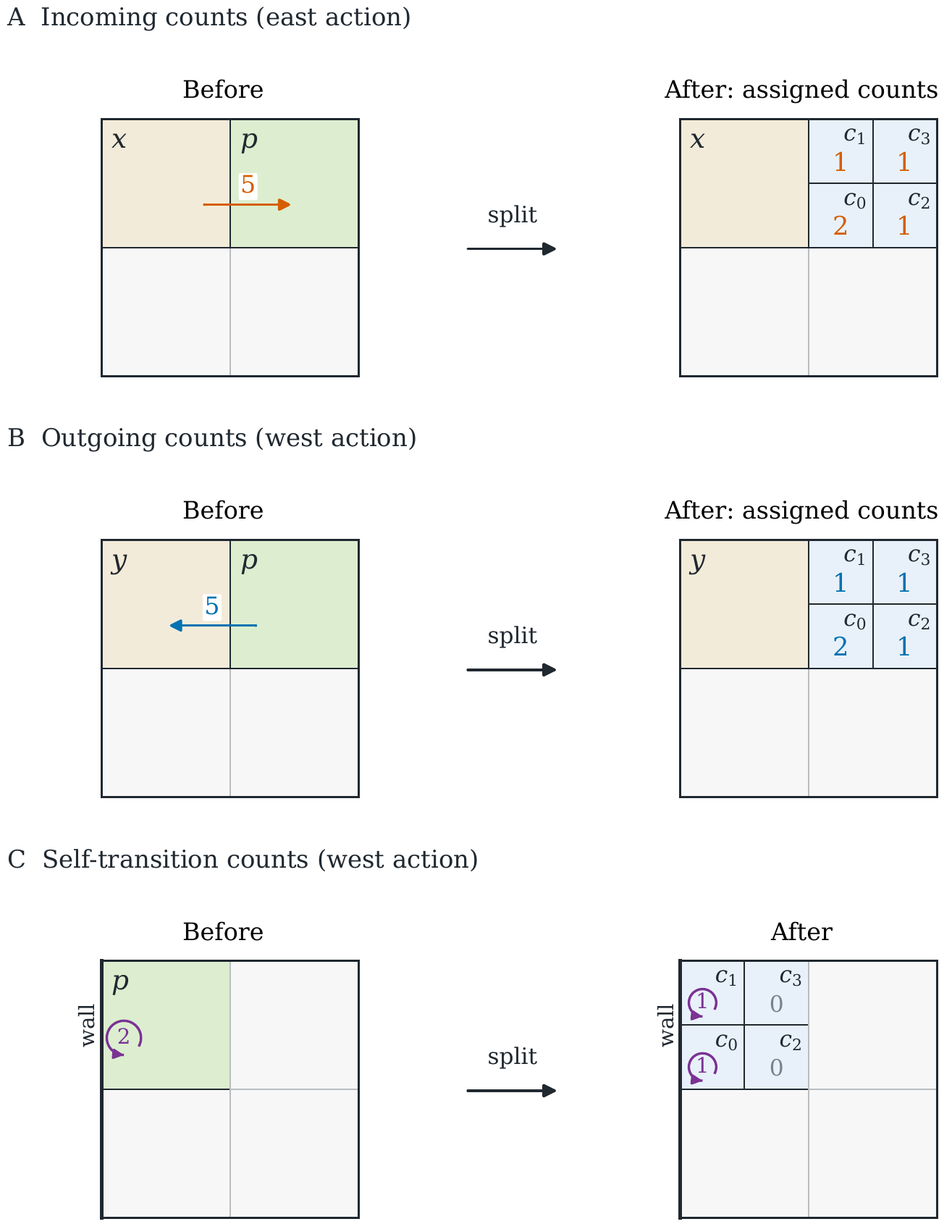}
  \end{FigBox}
  \caption{Uniform transition transfer during a split. Each panel shows an independent quadtree configuration and one fixed action. (A) Five incoming counts from \(x\) to \(p\) are allocated among the four child destinations as \((2,1,1,1)\). (B) Five outgoing counts from \(p\) to \(y\) are allocated among the four child source rows in the same way. In (A) and (B), numbers inside the children are assigned model counts, without movement arrows. (C) A westward parent self-count of 2 becomes two child self-counts of 1 at the left arena wall. Integer remainders follow child-index order \((c_0,c_1,c_2,c_3)\).}
  \label{fig:split-transition-update}
  \end{figure}

  \vspace{0.9em}
  \Needspace{5\baselineskip}
  \noindent\textbf{Step 5. Transfer counts after split.}
  \begin{AlgoNote}
  After a split is accepted, the highest reward rate in \(p\) is saved as \(\RR_{\mathrm{parent}}(p)\). Each incoming count is divided among the four child destinations, retaining its external source. Each outgoing count is divided among the four child source rows, retaining its external destination. A parent self-transition becomes child self-transitions. Figure~\ref{fig:split-transition-update} shows these three cases. We write \((w_0,w_1,w_2,w_3)=\textsc{UniformShares}(n)\), where \(w_i=\lfloor n/4\rfloor+\mathbf{1}\{i<n\bmod4\}\). Thus, the four integer shares sum to \(n\), with remainder counts assigned in child-index order. New children start with zero values, reward rates, and visit counts, and empty reward buffers. The main loop replans after the transfer.
  \end{AlgoNote}

  \begin{ArticleAlgorithm}{Uniform split transition update}
\label{alg:split-transition-update}
\small
\begin{algorithmic}[1]
\Require current leaf \(p\), transition counts, and current partition
\State \(\RR_{\mathrm{parent}}(p)\gets\max_{a\in\Aset}\RR(p,a)\)
\State \((c_0,c_1,c_2,c_3)\gets\) ordered children of \(p\)
\State initialize the four children as known states with zero values, reward rates, and visit counts, and empty reward buffers
\State clear child transition rows
\For{each \((x,a)\) with \(x\) outside \(p\) and \(\Trans(x,a,p)>0\)}
    \State \((w_0,w_1,w_2,w_3)\gets\textsc{UniformShares}(\Trans(x,a,p))\)
    \State for each \(c_i\), add \(w_i\) to \(\Trans(x,a,c_i)\)
\EndFor
\For{each \((a,y)\) with \(\Trans(p,a,y)>0\)}
    \State \((w_0,w_1,w_2,w_3)\gets\textsc{UniformShares}(\Trans(p,a,y))\)
    \State for each \(c_i\), add \(w_i\) to \(\Trans(c_i,a,c_i)\) if \(y=p\), otherwise to \(\Trans(c_i,a,y)\)
\EndFor
\State clear the old parent transition row and column
\State replace \(p\) by \(\{c_0,c_1,c_2,c_3\}\) in \(\Leaves\)
\State recompute changed \(\Prob(\cdot\mid s,a)\) from \(\Trans(s,a,\cdot)\)
\end{algorithmic}
\end{ArticleAlgorithm}

  \FloatBarrier
  \FloatBarrier

\subsection{Information transfer across topology changes}
The main experiments use uniform transition transfer. An accepted split distributes counts over all four children (Algorithm~\ref{alg:split-transition-update}); an accepted merge combines external incoming and outgoing counts and removes transitions internal to the merged block (Algorithm~\ref{alg:merge-transition-update}). Action labels are retained throughout. Uniform transfer uses the same rule for side and diagonal actions, regardless of an external state's position. Newly active states start with zero action values, reward rates, and visit counts, and empty reward buffers. Value iteration then uses the transferred model. We also developed a geometric transfer rule to test whether using state positions improves count transfer. Its construction and comparison with uniform and reset transfer are given in Supplementary Sections~\ref{sec:supp-transfer}--\ref{sec:supp-transfer-results}. The split and merge decisions and planning schedule are shared across methods.

Colored arrows in Figures~\ref{fig:merge-transition-update} and~\ref{fig:split-transition-update} illustrate feasible one-action links; their numbers are illustrative stored counts. Different arrows are separate entries. In Figure~\ref{fig:split-transition-update}A and B, the numbers inside the children show the assigned counts \(N(x,a,c_i)\) and \(N(c_i,a,y)\), respectively. A parent count of 5 gives one count to each child, then the remaining count goes to \(c_0\), yielding \((2,1,1,1)\).

The transferred counts are an initialization assumption, not observations resolved at the child level. Uniform transfer does not check which children can be reached in one action. The five-count allocations include connections involving the two far-side children that cannot be executed in one action under the center-lock rule. The after-split panels therefore show these allocations as numbers in the cells. Such assignments affect the planning model; they do not change the agent's physical movement or generate rewards.

  \subsection{Discounting across scales}
  \label{sec:discounting-across-scales}
  Planning uses a scale-dependent discount because one transition does not correspond to the same physical distance at every scale. Finer transitions are discounted less per step than coarser transitions.
  In the present implementation, \(\ell\in\{1,\dots,5\}\) denotes the scale level, with larger \(\ell\) corresponding to finer cells. The schedule satisfies
  \[
  \gamma(\ell+1)^2=\gamma(\ell).
  \]
  Discounting can account for action duration \cite{SuttonPrecupSingh1999Options}. Here, cell width serves as a proxy for transition distance: finer cells generally require more steps to cover the same distance and are discounted less per step. Actual distances vary between actions, so this is an approximation.
  The formula and numerical values are given in Supplementary Section~\ref{sec:supp-discount}.

  \subsection{Across-run reward comparisons}
  \label{sec:beta-statistics}
  Reward comparisons use the final logged observation at or before 6000~m, with one observation per run. Each adaptive run is paired with a fixed-grid run using the same random initialization. Different policies can lead to different trajectories and later starting positions. Plots show medians and IQRs across runs. Paired differences are multiscale reward minus fixed-grid reward. We report mean paired differences for the main comparisons and the number of multiscale wins across the sweep; ties are not counted as wins.

  Nominal 95\% intervals for the mean paired difference use a percentile bootstrap with 50,000 resamples of the 20 run pairs. These intervals are not adjusted for multiple comparisons or selection. Exact two-sided sign tests compare positive and negative differences, excluding ties. Holm adjustment covers all 50 comparisons: two reward conditions, five inverse temperatures, and five fixed scales. These tests concern the balance of positive and negative differences rather than their mean. The best fixed grid is selected by its sample median for descriptive summaries. Runs, rather than individual episodes, are the independent observations.

  \subsection{Partition changes and computational cost}
  \label{sec:topology-diagnostics}
  The 100 uniform-transfer multiscale reward-relocation runs were replayed while recording every split and merge. A change is counted as undone when a split is followed by a merge of the same four children, or a merge is followed by a split of the same region. Changes separated by a reward move or replacement of an ancestor are not paired. To compare later stability, we exclude initial learning and the first 200~m after each relocation. We report the percentage of changes undone within 10~m. A change enters this comparison when its opposite change is observed or the run provides the full 10~m of follow-up; changes with shorter follow-up are recorded separately. This measure describes back-and-forth changes without assuming that each is unnecessary.

  For the fixed-reward and reward-relocation time courses at \(\beta=5\), each increment of the logged split or merge counter counts as one topology operation. We assign it to the distance reached at the end of that action. Cumulative counts use the last observed value, and local activity is counted in consecutive 100~m intervals. All reward moves fall on interval edges. Rows beyond 6000~m are excluded. Medians and IQRs are calculated across the 20 runs.

  The main compute time comparisons include value iteration, action selection, split--merge checks and the work needed to apply accepted changes. These comparisons use 20 additional runs per agent and reward condition, run one at a time on the same processor core with a single thread. Episode cost is compute time divided by actual traveled distance. Learning from ordinary observations, simulating movement, rendering and logging are excluded. The setup and additional comparisons are described in Supplementary Section~\ref{sec:compute-breakdown}.

  The supplementary inverse-temperature comparison reports planning and action-selection elapsed time only. Each of the 100 multiscale runs was replayed twice under a common computing setup. The two measurements were averaged within each run before calculating medians and IQRs across runs.

  \subsection{Episode-plot filtering}
  \label{sec:episode-plot-filtering}
  Episode comparisons are descriptive; the run-level reward tests are defined in Section~\ref{sec:beta-statistics}. Only completed episodes ending within 6000~m are included. The distance baseline is the straight-line distance from the episode's starting position to the reward disk collected at its end, computed as the distance to its center minus its radius, bounded below by zero. It is a geometric lower bound, rather than a path optimized under the action-stopping rule. For a zero baseline, the ratio uses a numerical denominator of \(10^{-9}\)~m. This occurs in nine relocation episodes when the new reward covers the starting position. Path ratios above \(10^5\) are omitted from display: none of 87,088 episodes with a fixed reward and those nine of 84,605 with relocation. All compute time measurements are retained.

\section*{Data availability}
All data analyzed in this study were generated by the simulations described in the article. No external experimental dataset was used. The simulation outputs underlying the reported figures are available from the authors upon reasonable request.

\section*{Code availability}
Code repository for the simulation platform and analyses: \url{https://github.com/riri-demandolx/QuadKart-simulations}.

\section*{Acknowledgements}
This work received funding from the European Union's Horizon Europe research and innovation programme through the PILLAR-Robots project (grant agreement No. 101070381) and from the European Innovation Council (EIC) through the CAVAA project (grant agreement No. 101071178). Additional support was provided by the French Agence Nationale de la Recherche  (ANR) through the ELSA project, \emph{Effective Learning of Social Affordances for Human-Robot Interaction} (ANR-21-CE33-0019).

\section*{Author contributions}
O.D. designed and implemented the simulation platform, carried out the simulations, analyzed the results, prepared the figures, and drafted the manuscript. A.C. and B.G. contributed to the split and merge criteria, methodology, algorithm development, and interpretation of the results. All authors edited and revised the manuscript.

\section*{Competing interests}
The authors declare no competing interests.

\appendix
\setcounter{figure}{0}
\setcounter{table}{0}
\renewcommand{\thefigure}{S\arabic{figure}}
\renewcommand{\thetable}{S\arabic{table}}
\renewcommand{\theHfigure}{supp.\arabic{figure}}
\renewcommand{\theHtable}{supp.\arabic{table}}

  \section{Supplementary Methods}
  \label{sec:supp-methods}

  These supplementary methods describe the quadtree hierarchy, movement rule, discount schedule, and transition-transfer methods. Sections~\ref{sec:supp-quadtree-hierarchy}--\ref{sec:supp-discount} cover the shared setup. Section~\ref{sec:supp-transfer} introduces the three transfer methods. Sections~\ref{sec:supp-routing}--\ref{sec:supp-split-example} explain the geometric method and give worked examples.

  \subsection{Quadtree hierarchy and notation}
  \label{sec:supp-quadtree-hierarchy}

\begin{figure}[H]
  \centering
  \begin{FigBox}
  \centering
  \phantomsubcaption\label{fig:supp-quadtree-scales}
  \phantomsubcaption\label{fig:supp-quadtree-indexing}
  \includegraphics[width=\linewidth]{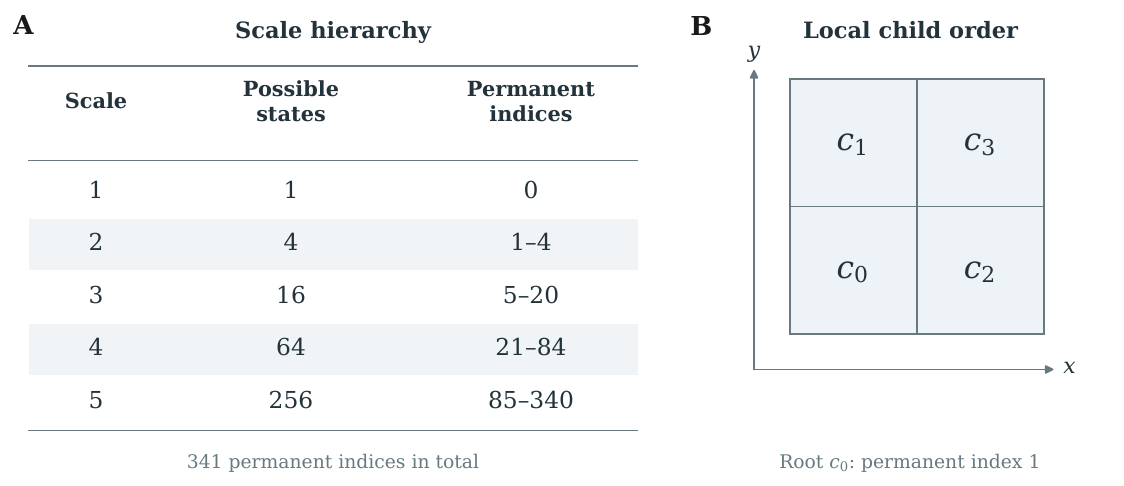}
  \end{FigBox}
  \caption{Quadtree scales and indices. (A) Possible states and permanent index ranges at each scale, from coarsest (1) to finest (5). The 341 indices span the hierarchy; only current leaves are active. (B) Local child labels, with \(x\) increasing rightward and \(y\) upward. These labels are distinct from permanent state indices; the root's \(c_0\) has permanent index~1.}
  \label{fig:supp-quadtree-hierarchy}
  \end{figure}

  The adaptive representation used in the simulations is a quadtree with scales 1 (coarsest) to 5 (finest). Figure~\ref{fig:supp-quadtree-hierarchy} summarizes the scale hierarchy, permanent state-index ranges, and the spatial order of the four children within a parent. Table~\ref{tab:quadtree_hierarchy_terms} defines the hierarchy terms used by the split and merge algorithms.

  A complete partition at scale \(\ell\) contains \(4^{\ell-1}\) states. Across all five scales, the implementation reserves 341 permanent state indices, numbered 0--340. The index of state \(s\) selects the corresponding row of \(Q(s,a)\) and \(\RewardBuf(s,a)\), and the source and next-state entries of \(N(s,a,s')\) and \(\hat P(s'\mid s,a)\).

  The active leaves define the current partition; known active leaves are those represented in the learned model. Value iteration updates every action value in each known active leaf during a sweep. A split replaces one active leaf with four children and increases the active-state count by three; a merge decreases it by three. The number of known active leaves determines the number of Bellman updates per sweep, while refinement creates new state--action pairs that require observations.

  Permanent indices allow a split or merge to activate different model entries and redistribute transition counts without renumbering unaffected states.

  \begin{table}[H]
  \centering
  \small
  \setlength{\tabcolsep}{4.5pt}
  \renewcommand{\arraystretch}{1.12}
  \begin{tabularx}{0.94\linewidth}{@{}>{\bfseries}p{2.5cm}X@{}}
  \toprule
  Term & Meaning\\
  \midrule
  Leaf & Active quadtree cell used as a discrete state.\\
  Known active leaf & Active leaf represented in the learned model and updated by value iteration.\\
  Parent & Coarser cell that can replace four children.\\
  Children & Four finer cells created by splitting a parent.\\
  Siblings & Children that share the same parent.\\
  Parent block & Region occupied by a parent or, after a split, by its four children together.\\
  Child indices & \(c_0\) lower left, \(c_1\) upper left, \(c_2\) lower right, and \(c_3\) upper right.\\
  \bottomrule
  \end{tabularx}
  \caption{Quadtree hierarchy terms used in the supplementary methods.}
  \label{tab:quadtree_hierarchy_terms}
  \end{table}

  \subsection{Center-lock displacement rule}
  \label{sec:supp-displacement}
  An action advances in equal micro-steps along a fixed direction. When the agent first enters a different leaf, that leaf's center becomes the stopping target. After this first entry, the implementation advances a micro-step and then checks whether one further step would bring the agent closer to that center.

\begin{figure}[H]
  \centering
  \begin{FigBox}
  \centering
  \includegraphics[width=\linewidth]{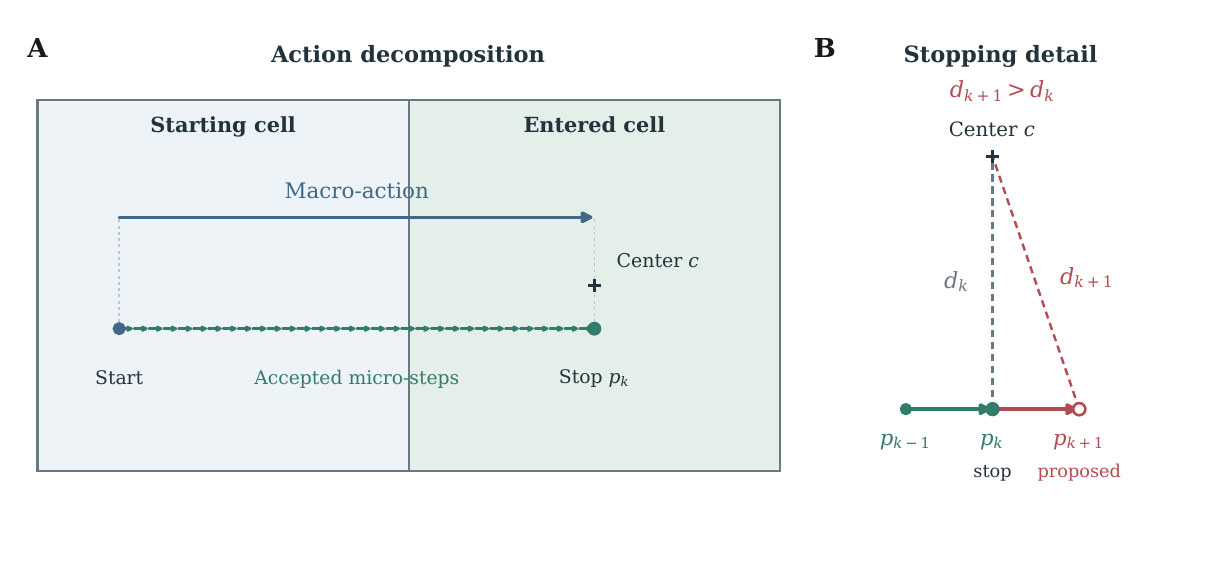}
  \end{FigBox}
  \caption{Center-lock stopping within one action. (A) The blue macro-action arrow is vertically offset; its length equals the sum of the accepted micro-step lengths. (B) Close-up of the last accepted step and the equally long proposed step. The proposed position is farther from the entered cell's center \(c\), so the agent stops at \(p_k\).}
  \label{fig:center_stop_example}
  \end{figure}

  Let \(p_k\) be the current position, \(c\) the target center, \(u\) the unit action direction, and \(\delta\) the micro-step length. Execution continues only while
  \[
  \lVert p_k+\delta u-c\rVert_2 < \lVert p_k-c\rVert_2.
  \]
  If a further step would leave the distance unchanged or increase it, the action stops at \(p_k\). A collision, a goal hit, or the displacement budget can end the action earlier. Figure~\ref{fig:center_stop_example} illustrates this distance check.

\subsection{Scale-dependent discount schedule}
\label{sec:supp-discount}

Finer cells require more transitions to cover a similar distance. A single fixed discount factor would therefore penalize fine-scale paths more strongly. Since each quadtree refinement halves the cell width, we set
\[
\gamma(\ell+1)^2=\gamma(\ell),
\]
so that two transitions at scale \(\ell+1\) receive the same cumulative discount as one transition at scale \(\ell\).

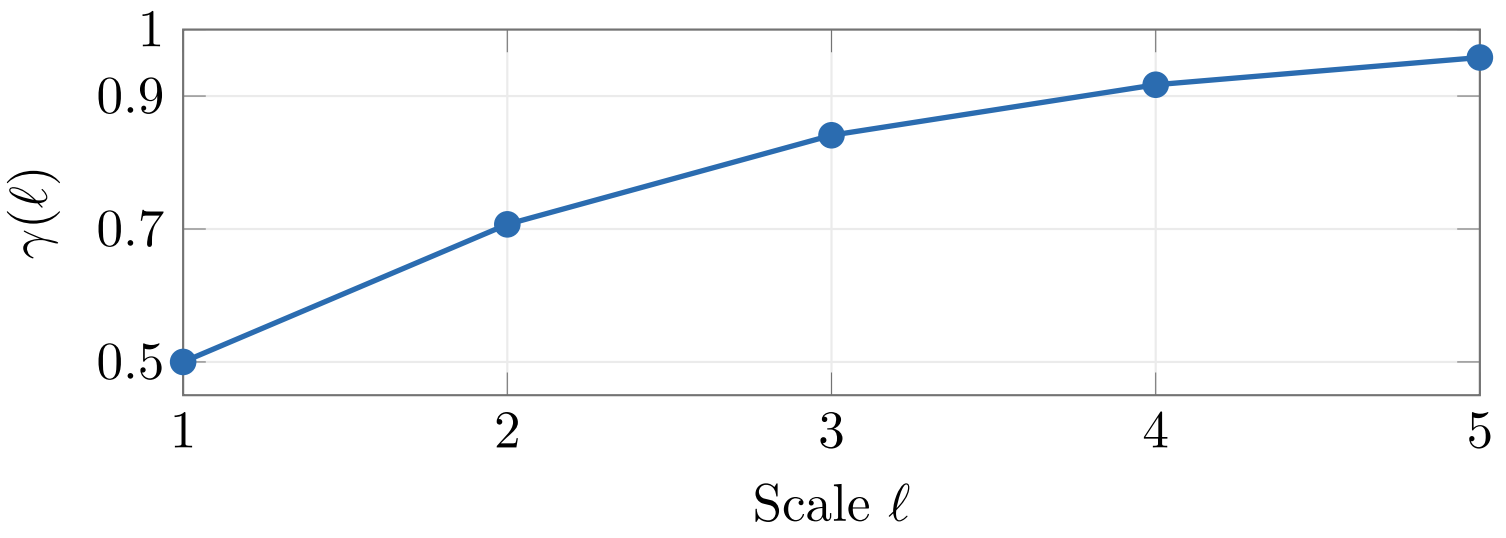
\begin{figure}[H]
\centering
\begin{FigBox}
\centering
\noindent
\begin{minipage}[t]{0.30\linewidth}
  \vspace{0pt}
  \centering
  \small
  \textbf{(A) Values (rounded)}\par
  \vspace{0.5em}
  \begin{tabular}{@{}cc@{}}
    \toprule
    Scale & \(\gamma\)\\
    \midrule
    1 & 0.500\\
    2 & 0.707\\
    3 & 0.841\\
    4 & 0.917\\
    5 & 0.958\\
    \bottomrule
  \end{tabular}
\end{minipage}\hfill
\begin{minipage}[t]{0.63\linewidth}
  \vspace{0pt}
  \centering
  \small
  \textbf{(B) Schedule across scales}\par
  \vspace{0.5em}
  \begin{tikzpicture}
    \begin{axis}[
      width=\linewidth,
      height=4.0cm,
      xmin=1, xmax=5,
      ymin=0.45, ymax=1.0,
      xtick={1,2,3,4,5},
      ytick={0.5,0.7,0.9,1.0},
      xlabel={Scale \(\ell\)},
      ylabel={\(\gamma(\ell)\)},
      tick label style={font=\small},
      axis line style={black!55},
      tick style={black!55},
      grid=major,
      grid style={black!8},
      every axis plot/.append style={line width=1.0pt}
    ]
      \addplot[color=qkblue, mark=*, mark options={fill=qkblue}] coordinates {
        (1,0.500)
        (2,0.707)
        (3,0.841)
        (4,0.917)
        (5,0.958)
      };
    \end{axis}
  \end{tikzpicture}
\end{minipage}

\end{FigBox}
\caption{Scale-dependent discount factors used in the experiments.}
\label{fig:gamma_curve}
\end{figure}

We set the coarsest-scale value to \(\gamma(1)=0.5\), giving
\[
\gamma(\ell)=0.5^{\,1/2^{\ell-1}}.
\]
Figure~\ref{fig:gamma_curve} shows the discount values used across scales.

The starting value \(0.5\) is a fixed design choice and was not varied in these experiments.

Fixed-scale agents use the value associated with their scale. For the adaptive agent, a transition from state \(s\) uses \(\gamma(\ell(s))\), where \(\ell(s)\) is the scale of the current leaf. Cell width is a proxy for transition distance, so this schedule approximates distance-based discounting. Actual distances can vary between actions.

  \subsection{Information-transfer methods}
  \label{sec:supp-transfer}

  We compare three ways of handling learned information when a parent is split or four children are merged. The split and merge decisions, reward-rate rules, and planning schedule are the same in all three conditions. Newly active children and reactivated parents begin with zero \(Q\)-values, zero reward rates, zero visit counts, and empty reward buffers. After the topology decision, the affected transition probabilities are recomputed and value iteration runs to convergence on the known active leaves. The conditions differ only in how transition counts are handled.

  \paragraph{Geometric transfer.}
  We developed a geometric transfer method that uses the relative positions of cells to redistribute transition counts. It retains learned counts and routes them according to the source, changed region, and destination. Section~\ref{sec:supp-routing} explains its source-side rule and split and merge procedures.

  We tested whether this spatial information improves performance over simple uniform transfer. It did not produce higher median cumulative reward than uniform transfer in the comparisons reported in Figures~\ref{fig:supp-transfer-beta-learning} and~\ref{fig:supp-rewiring-learning-curves}. The detailed results below include individual runs in which geometric transfer performed better.

  \paragraph{Uniform transfer.}
  This is the method used in the main experiments. A split divides each incoming count to the parent as evenly as possible among all four children, without using their positions. For each action and destination, the parent outgoing count is also divided as evenly as possible among the four child rows, with every child retaining the same external destination. Parent self-transition counts are divided among child self-transitions. Integer remainders are assigned one count at a time in child-index order. A merge uses the same aggregation as geometric rewiring because all four children map to the same parent and no directional choice is required.

  \paragraph{Reset transfer.}
  This method clears transition counts and probabilities involving the replaced parent or children, together with their \(Q\)-values, reward rates, visit counts, and reward buffers. Information linking unaffected states is retained. The changed states must acquire new transition or reward observations before planning can assign them informative values.

  Geometric and uniform transfer reuse transition counts, whereas reset transfer clears counts involving the changed region. The two reuse methods differ in how split counts are distributed. Both use the same merge rule, which retains external counts and removes transitions internal to the child block. Here, reset transfer refers to clearing learned data after a topology change; it is separate from the random repositioning after a goal is reached.

  \subsection{Geometric routing and the source-side rule}
  \label{sec:supp-routing}
  The hierarchy terms and child index convention are defined in Table~\ref{tab:quadtree_hierarchy_terms}. An \emph{incoming transition} enters the parent block from outside, an \emph{outgoing transition} leaves the block, and an \emph{internal transition} connects children within the block after a split.

\begin{figure}[htbp]
  \centering
  \begin{FigBox}
  \centering
  \includegraphics[width=\linewidth]{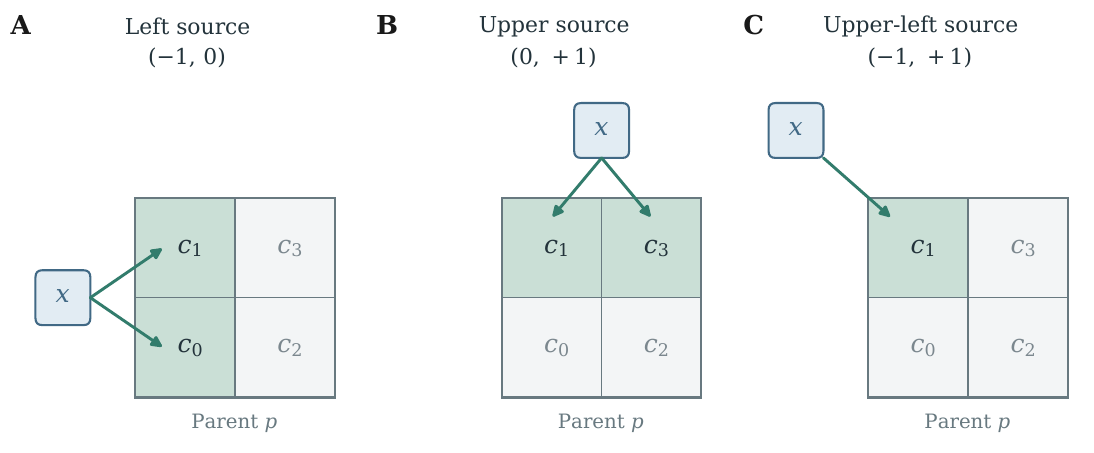}
  \end{FigBox}
  \caption{Schematic source-side routing during a geometric split. The external source \(x\) lies to the left (A), above (B), or upper left (C) of parent \(p\). Ordered pairs give its direction relative to \(p\). Shaded children receive the incoming count: \(\{c_0,c_1\}\), \(\{c_1,c_3\}\), or \(\{c_1\}\), respectively. Arrows show count allocation. Counts are divided as evenly as possible among the selected children.}
  \label{fig:source_state_rule}
  \end{figure}

  During a split, geometric rewiring compares each external source state with the parent block. A direction is assigned separately along each coordinate. A box entirely below or to the left gives direction \(-1\), and a box entirely above or to the right gives \(+1\). If the intervals overlap, the direction is determined by comparing their centers; equal centers give zero. Incoming counts are divided among the children matching all nonzero directions. This selects two children for a side direction, one child for a corner direction, or all four if both directions are zero. Counts are divided as evenly as possible, with remainder counts assigned in child-index order. Figure~\ref{fig:source_state_rule} illustrates the side and corner cases.

  \paragraph{Split routing.}
  A split replaces one parent transition row with four child rows. Incoming counts are assigned using the source-side rule. Each parent outgoing count is divided as evenly as possible among the four child source rows. For an external destination, the same coordinate-direction test is applied to the destination and parent bounds. Each source child is projected toward the indicated side or corner: its left--right or lower--upper coordinate is replaced only when that coordinate's direction is nonzero. If the projected child is the source child itself, the count share keeps the external destination. Otherwise, the share becomes a transition to the projected child. For example, for a destination directly to the right, right-hand children keep that destination, while left-hand children connect to the corresponding right-hand child. A parent self-transition becomes a self-transition in the corresponding child. The old parent row and column are then cleared and the affected transition probabilities are recomputed.

  \paragraph{Merge routing.}
  A merge redirects external incoming counts from the children to the parent and sums external outgoing counts in the parent row. The shared transfer rule discards child-to-child transitions and child self-transitions, leaving zero inherited parent self-count. This heuristic does not preserve all observed counts. Action stopping depends on the current partition, so a movement that stopped in another child before the merge may continue farther afterward. The rule also removes genuine wall-blocked outcomes; these must be learned again for the restored parent. No directional choice is required during a merge, so geometric and uniform rewiring use the same aggregation rule.

  \subsection{Worked merge example}
  \label{sec:supp-merge-example}
\begin{figure}[H]
  \centering
  \begin{FigBox}[left=0pt,right=0pt,top=0pt,bottom=0pt,boxsep=0pt]
  \centering
  \IncludePlot{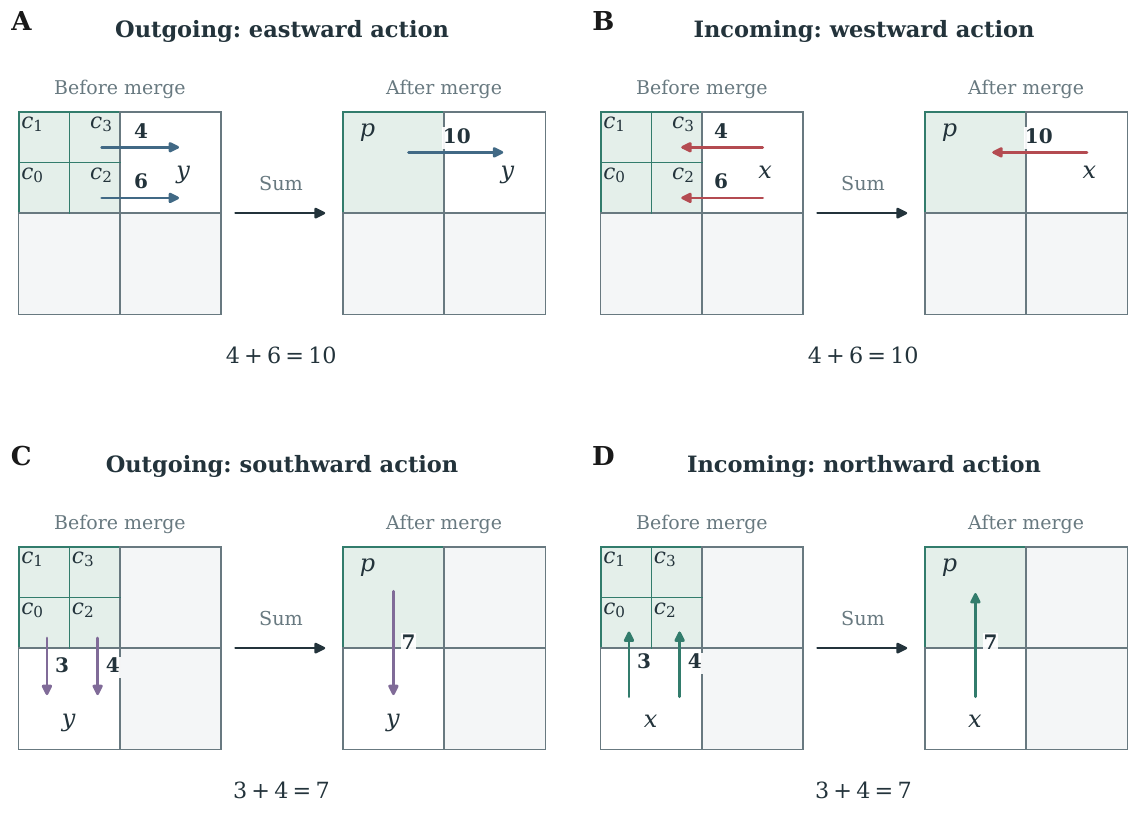}{\linewidth}
  \end{FigBox}
  \caption{Stored transition counts during a merge, shared by uniform and geometric transfer. Panels show eastward outgoing (A), westward incoming (B), southward outgoing (C), and northward incoming (D) examples. External outgoing counts are summed in parent \(p\); incoming counts are redirected to \(p\) and summed. Shading marks the changed block, and gray cells provide context. Numbers are illustrative. Internal child transitions, not shown, are discarded.}
  \label{fig:supp-geometric-merge-examples}
  \end{figure}

  In Figure~\ref{fig:supp-geometric-merge-examples}A, the eastward outgoing counts \(N(c_3,a,y)=4\) and \(N(c_2,a,y)=6\) become \(N(p,a,y)=10\). Panel~B shows the westward incoming case: counts of \(4\) and \(6\) from \(x\) into \(c_3\) and \(c_2\) become \(N(x,a,p)=10\). The southward outgoing and northward incoming examples (C,D) both sum \(3+4=7\). Transitions between children, including child self-transitions, are cleared; these are not shown in the figure. The restored parent begins with zero \(Q\)-values and reward-rate data; value iteration updates it after the transition probabilities have been recomputed.

  Uniform and geometric transfer use the same merge aggregation; their spatial routing differs during a split.

  \FloatBarrier

  \subsection{Worked split example for the geometric variant}
  \label{sec:supp-split-example}
\begin{figure}[H]
  \centering
  \begin{FigBox}[left=0pt,right=0pt,top=0pt,bottom=0pt,boxsep=0pt]
  \centering
  \IncludePlot{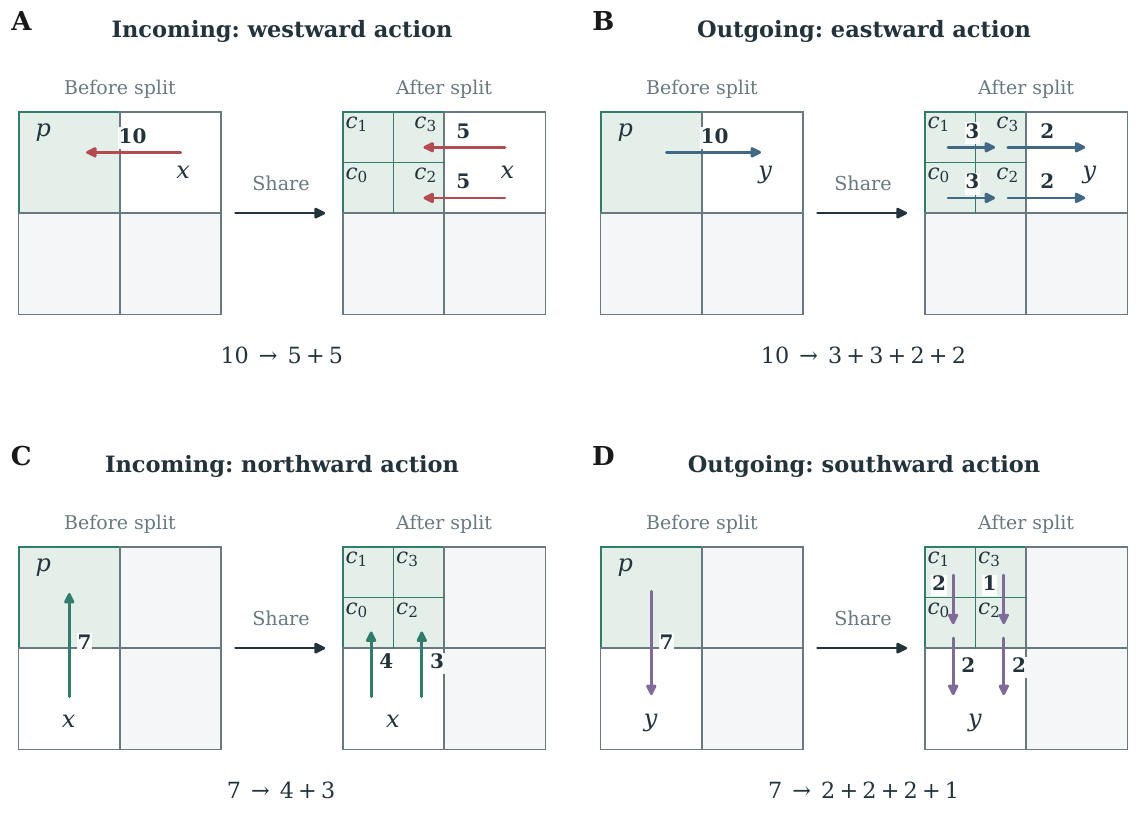}{\linewidth}
  \end{FigBox}
  \caption{Geometric transfer of stored transition counts during a split. Incoming counts are shared between the children facing the source in westward (A) and northward (C) examples. Outgoing counts are shared among all four child rows in eastward (B) and southward (D) examples; geometry determines whether a share keeps the external destination or connects to another child. Integer remainders follow child-index order. Arrows show stored count assignments, not physical trajectories. Numbers are illustrative. Figures~\ref{fig:supp-transfer-beta-learning} and~\ref{fig:supp-rewiring-learning-curves} compare the transfer methods.}
  \label{fig:supp-geometric-split-examples}
  \end{figure}

  Figure~\ref{fig:supp-geometric-split-examples}A shows a westward action from an external state \(x\) to the right of parent \(p\). The incoming count of \(10\) becomes \(5\) for each right-hand child, \(c_2\) and \(c_3\). In panel~C, the source is below \(p\): the northward incoming count of \(7\) becomes \(4\) for \(c_0\) and \(3\) for \(c_2\).

  For the eastward outgoing example (B), the parent count of \(10\) is shared among \(c_0,c_1,c_2,c_3\) as \(3,3,2,2\). The left-hand children connect to the corresponding right-hand children, which retain the external destination \(y\). In the southward outgoing example (D), the count of \(7\) is shared as \(2,2,2,1\); the upper children connect to the corresponding lower children, which retain \(y\). The children begin with zero \(Q\)-values and reward-rate data; value iteration updates them after the transition probabilities have been recomputed.

  Geometric routing uses the source or destination position to choose recipient or intermediate children. Uniform transfer distributes incoming counts among all four children and retains the external destination for each outgoing share (Figure~\ref{fig:split-transition-update}).

  \FloatBarrier
  \section{Supplementary Results}
  \label{sec:supp-results}

  The supplementary results compare transfer methods (Section~\ref{sec:supp-transfer-results}), show fixed-scale value maps (Section~\ref{sec:supp-fixed-scale-maps}) and split--merge activity (Section~\ref{sec:supp-topology-timecourses}), then report compute times (Section~\ref{sec:supp-compute-breakdown}) and the inverse-temperature sweep (Section~\ref{sec:supp-beta}).

  \subsection{Transfer-method comparison}
  \label{sec:supp-transfer-results}

\begin{figure}[H]
  \centering
  \begin{FigBox}
  \centering
  \IncludePlot{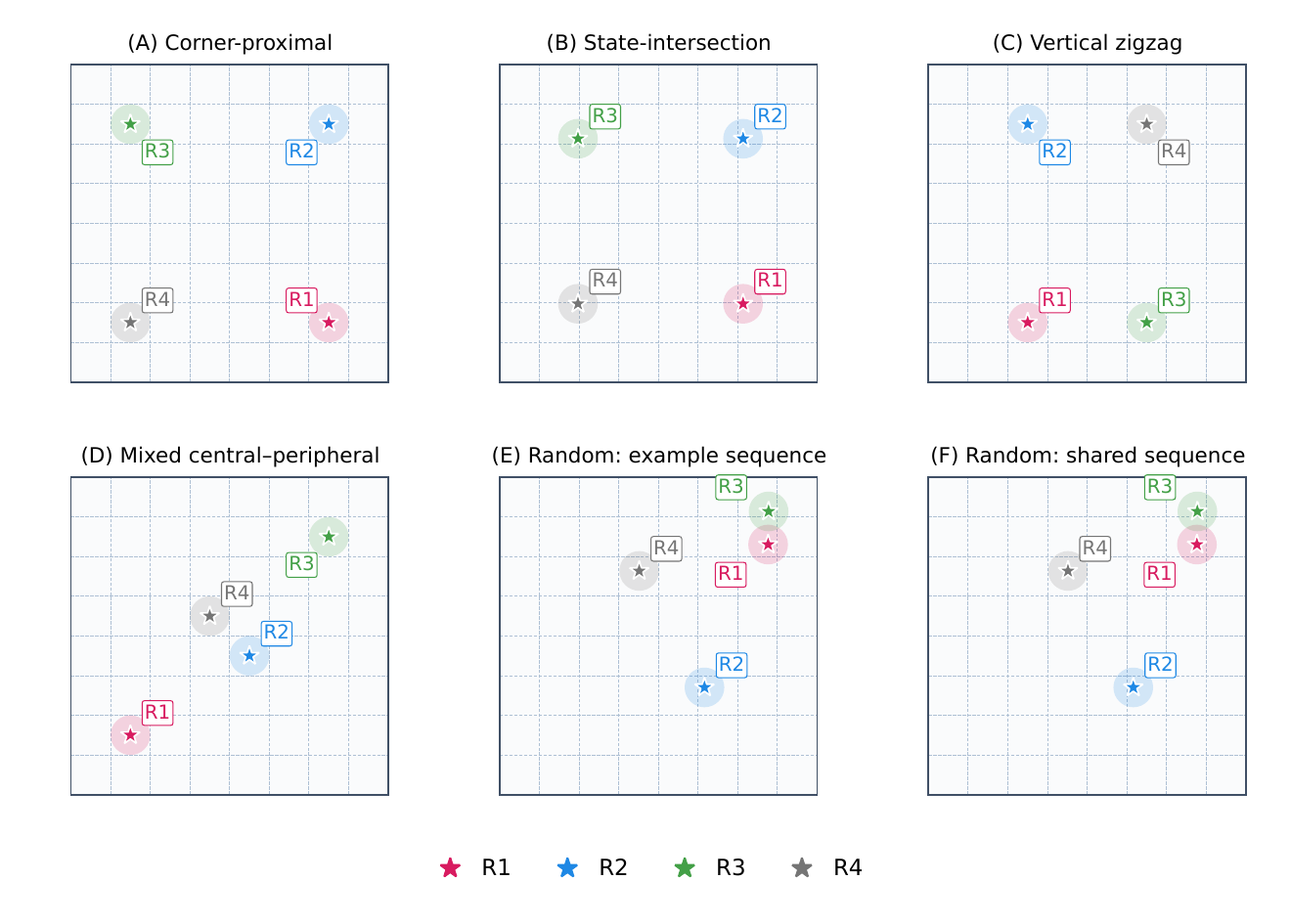}{\linewidth}
  \end{FigBox}
  \caption{Reward-location conditions. Panels (A)--(D) show the four designed layouts. Panel (E) illustrates one example from the condition with 20 different random sequences. Panel (F) uses this same sequence for every run and method. Labels R1--R4 show the initial location and the locations after 1500, 3000, and 4500~m. All disks have radius \(0.09375\)~m and lie within the 1.5~m arena.\label{fig:supp-reward-configurations}}
  \end{figure}

  Figure~\ref{fig:supp-reward-configurations}A shows the reward positions near the corners used in the main text. The goal starts in the lower-right region and moves to the upper right, upper left, and lower left at 1500, 3000, and 4500~m; the run ends at 6000~m. Panels B--D add rewards at cell intersections, a vertical zigzag, and a sequence mixing central and peripheral positions.

  Panels E and F test random reward locations. Every reward center is sampled independently and uniformly from \([r,L-r]^2\), where \(L=1.5\)~m and \(r=0.09375\)~m, keeping the reward disk inside the arena. Locations have no grid alignment or minimum separation. In panel E, each of the 20 runs uses a different sequence, shared across the three transfer methods within that run. In panel F, one sequence is fixed before the comparison and used for every run and method. The same sequence is illustrated in panels E and F, while agent behavior varies across runs in both conditions. Reward locations are generated independently of action choices and episode restarts.

  The transfer conditions use the same split and merge rules, planning schedule, and zero \(Q\)-value initialization; they differ only in how transition counts are handled.

  \FloatBarrier
\subsubsection{Transfer across inverse temperatures}
\label{sec:supp-transfer-beta}

\begin{figure}[H]
\centering
\begin{FigBox}
\centering
\IncludePlot{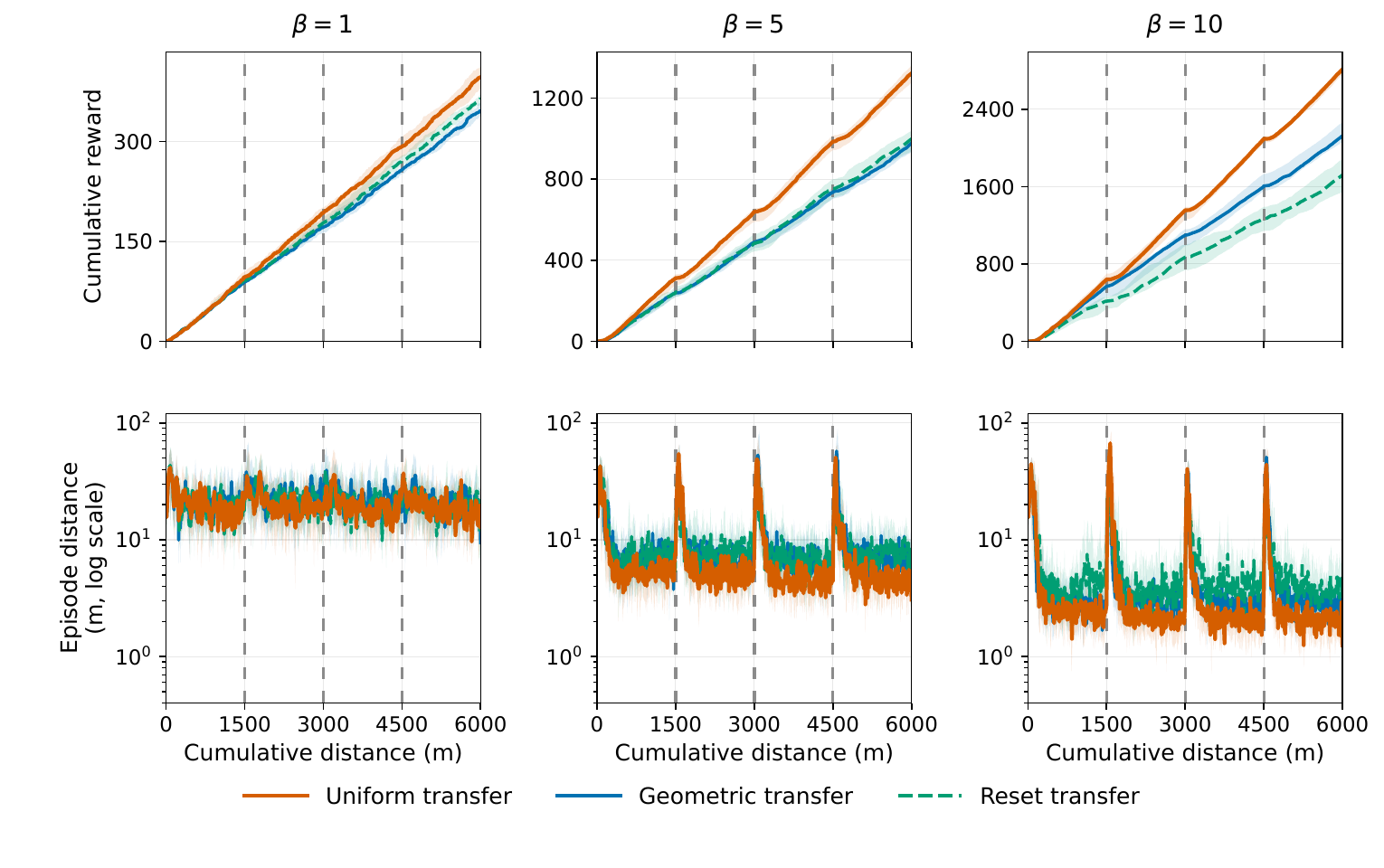}{\linewidth}
\end{FigBox}
\caption{Uniform, geometric, and reset transfer under episodic reward relocation. Columns show \(\beta=1,5,10\). The top row shows cumulative reward; the bottom row shows distance between successive goal rewards (episode distance) on a logarithmic axis. Lines show medians and shaded bands show the IQR across 20 matched runs. Vertical dashed lines mark reward relocations.\label{fig:supp-transfer-beta-learning}}
\end{figure}

We first compare the three transfer methods at \(\beta=1,5,10\) using the reward cycle near the corners from the main experiments. Figure~\ref{fig:supp-transfer-beta-learning} shows their learning curves. Each setting uses 20 matched runs, the same reward radius and 6000~m budget, and relocations at 1500, 3000, and 4500~m. Split and merge decisions, zero initialization of newly active states, and episodic value iteration are shared. Reset transfer clears learned data involving the changed region after a split or merge. All three methods use the same random restart procedure after a goal is reached.

\FloatBarrier

Uniform transfer has the highest median reward at all three tested inverse temperatures in this layout (Figure~\ref{fig:supp-transfer-beta-learning}). The ranking of geometric transfer against reset changes with \(\beta\). Together with the comparisons across reward layouts at \(\beta=5\) in Figure~\ref{fig:supp-rewiring-learning-curves}, these results support using the simpler uniform method in the main experiments. Matching \(\beta\) does not ensure identical action probabilities, because the transfer methods can produce different action values.
\FloatBarrier

  \clearpage
  \subsubsection{Comparison across reward layouts}
  We next hold \(\beta=5\) fixed and compare transfer methods across the four designed layouts and the two random-location conditions. Figure~\ref{fig:supp-rewiring-learning-curves} shows the learning curves in the same layout order as Figure~\ref{fig:supp-reward-configurations}.

  \begingroup
  \setlength{\intextsep}{6pt}
  \begin{figure}[H]
  \centering
  \begin{FigBox}
  \centering
  \IncludePlot{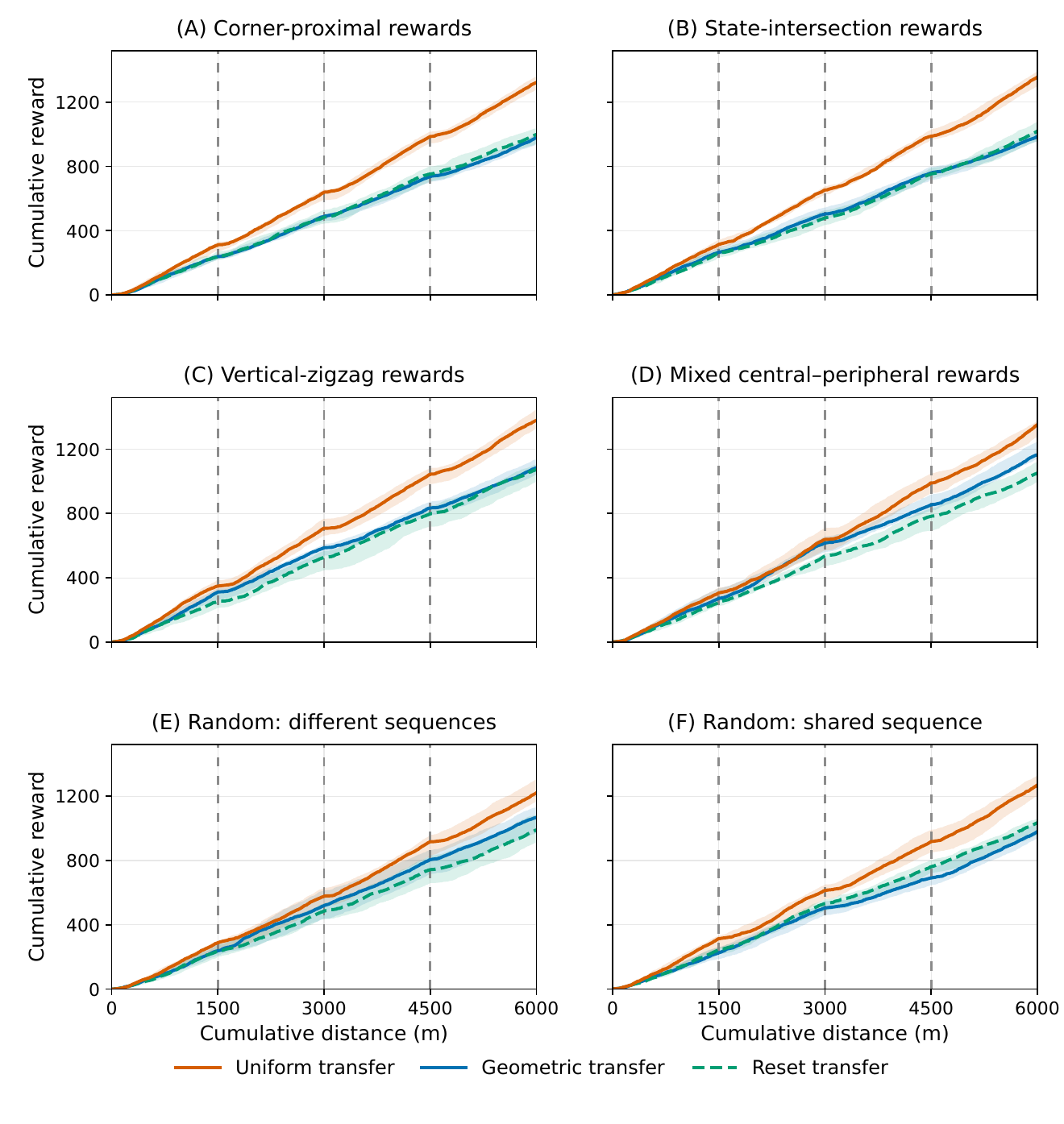}{\linewidth}
  \end{FigBox}
  \caption{Cumulative-reward learning curves for uniform, geometric, and reset transfer under the six reward-location conditions in Figure~\ref{fig:supp-reward-configurations} (\(N=20\), \(\beta=5\)). Curves and shaded bands show the median and IQR across runs. In panel (E), the IQR includes variation in both reward sequences and agent trajectories. Panel (F) holds one reward sequence fixed, so its IQR reflects variation between agent runs conditional on that sequence. Vertical dashed lines mark reward relocations.\label{fig:supp-rewiring-learning-curves}}
  \end{figure}
  \FloatBarrier

  \Needspace{7\baselineskip}
  All six comparisons use \(\beta=5\), episodic planning, and 20 matched runs per transfer method: 360 runs in total. Uniform transfer has the highest median cumulative reward in every tested layout (Figure~\ref{fig:supp-rewiring-learning-curves}). Geometric transfer performs better than reset in some layouts and worse in others.

  \endgroup

  Geometric transfer earns more reward than uniform in 2 of 20 matched runs for the mixed layout, and in none for the other three designed layouts. With different random sequences, uniform earns more than geometric in 19 of 20 matched runs; with the shared sequence, it does so in all 20 runs. Thus, geometric routing did not show a median reward advantage over uniform transfer in these comparisons, despite occasional individual wins.

  The shared-sequence condition measures variation between agent runs for one fixed reward sequence. It does not establish performance across all possible random sequences. These are comparisons of collected reward; transition-model accuracy was not measured. Section~\ref{sec:supp-transfer-beta} reports the comparison across three inverse temperatures in the main layout.
  
  \FloatBarrier

  \subsection{Fixed-scale value-map sequences}
  \label{sec:supp-fixed-scale-maps}
  These maps show the fixed-scale agents in the episodic reward-relocation task at \(\beta=5\), complementing the multiscale example in Figure~\ref{fig:results-value-maps}. They use the same reward schedule and a shared 0--1 color scale. The four rows show the four reward locations, with six snapshots per row at 200~m intervals from the start of each phase to 1000~m later. Reward relocation changes the learned values and preferred actions, while each fixed grid retains its cell boundaries.

\begin{figure}[H]
  \centering
  \begin{FigBox}
  \centering
  \includegraphics[width=\linewidth,height=0.90\textheight,keepaspectratio]{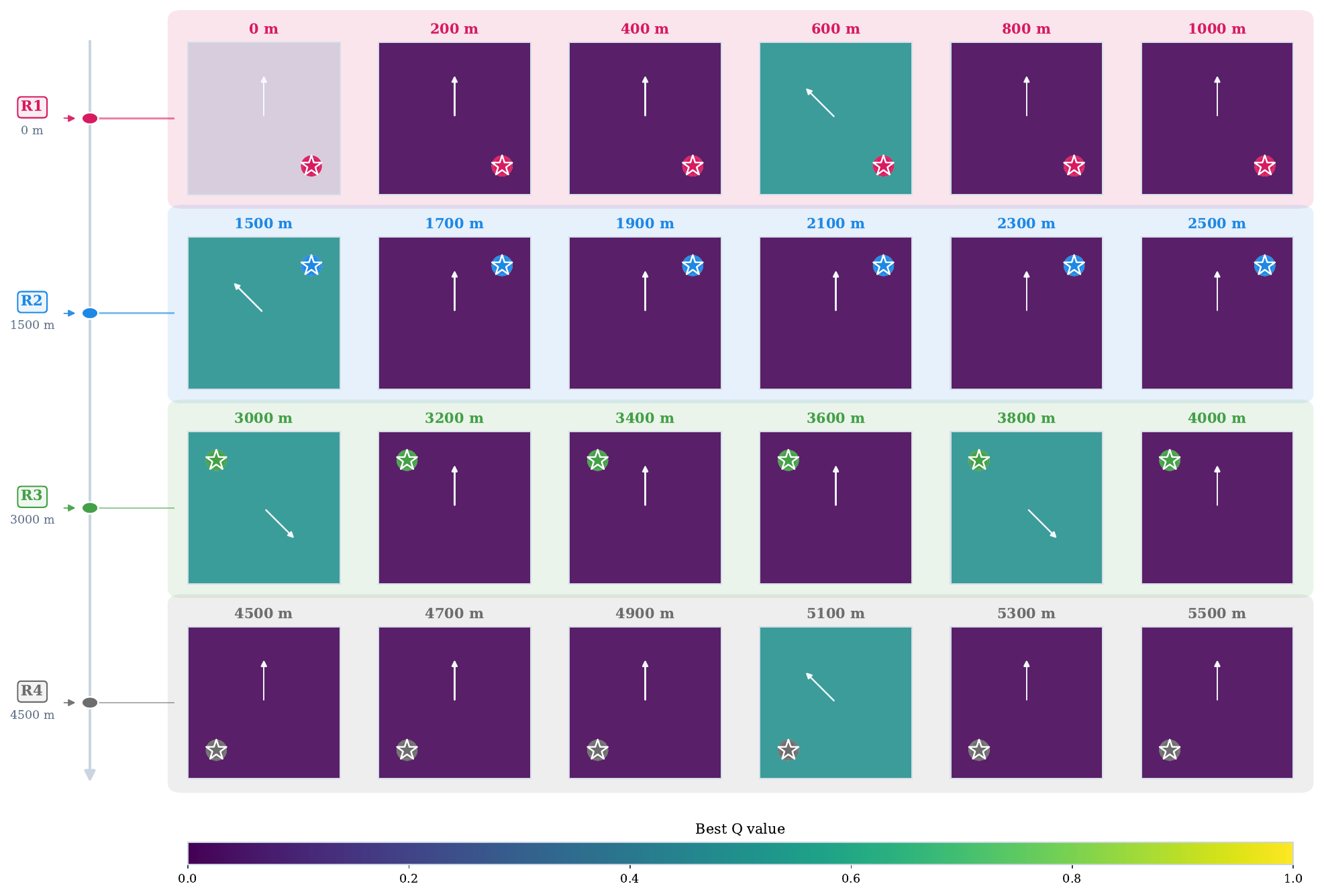}
  \end{FigBox}
  \caption{Episodic reward-relocation run, fixed Scale~1 (\(\beta=5\)). Arrows show the greedy action, cell color shows the best \(Q\)-value on the shared 0--1 scale, opacity shows visit count, and the star and disk mark the goal.}
  \label{fig:supp-fixed-scale-1-values}
  \end{figure}

  \Needspace{0.68\textheight}
  \paragraph{Scale 1.}
  The single state covers the whole arena, so this representation cannot distinguish positions within it (Figure~\ref{fig:supp-fixed-scale-1-values}).
  \FloatBarrier

\begin{figure}[H]
  \centering
  \begin{FigBox}
  \centering
  \includegraphics[width=\linewidth,height=0.90\textheight,keepaspectratio]{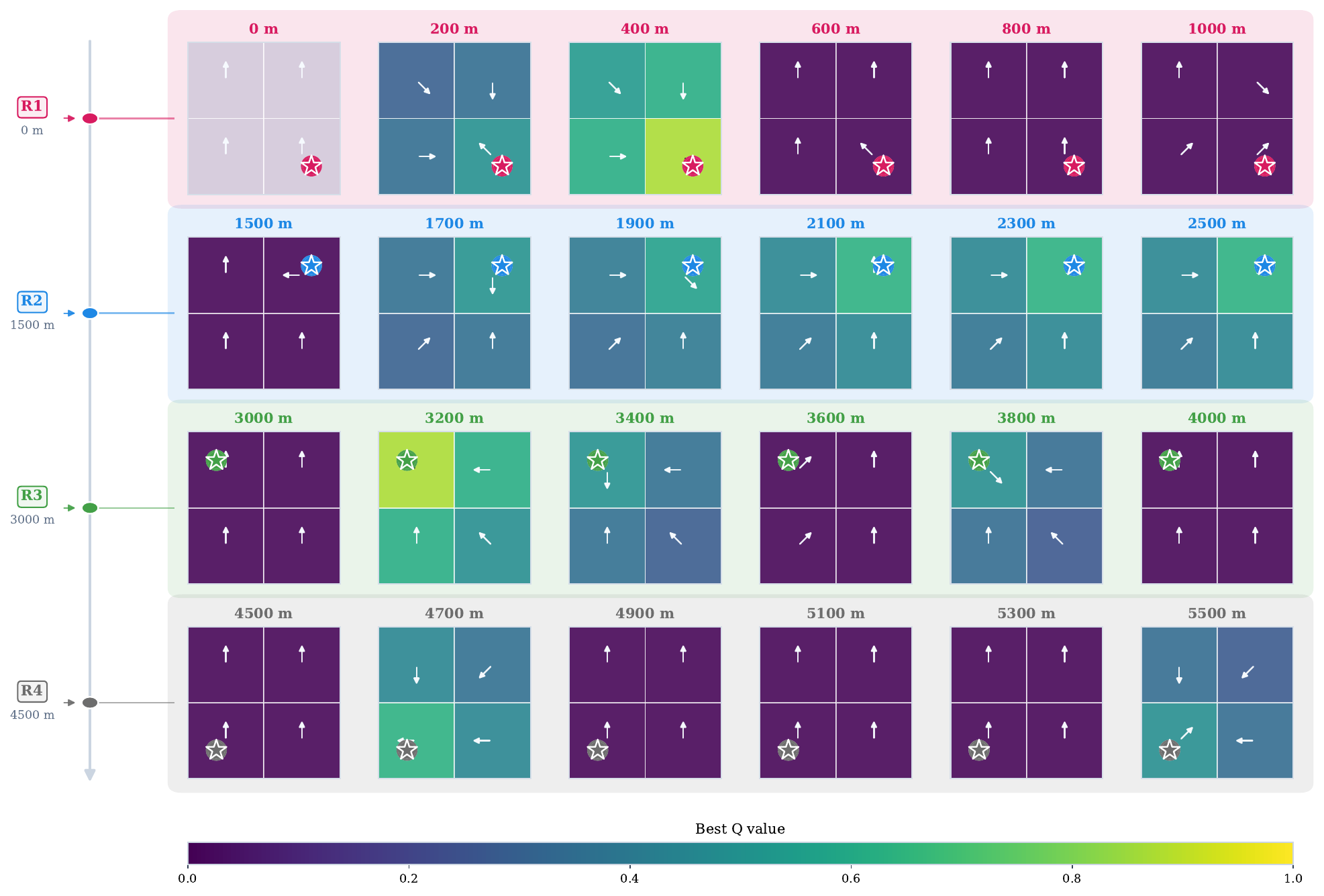}
  \end{FigBox}
  \caption{Episodic reward-relocation run, fixed Scale~2 (\(\beta=5\)). Arrows show the greedy action, cell color shows the best \(Q\)-value on the shared 0--1 scale, opacity shows visit count, and the star and disk mark the goal.}
  \label{fig:supp-fixed-scale-2-values}
  \end{figure}

  \Needspace{0.68\textheight}
  \paragraph{Scale 2.}
  Four states divide the arena into quadrants, allowing different values and preferred actions in each quadrant (Figure~\ref{fig:supp-fixed-scale-2-values}).
  \FloatBarrier

\begin{figure}[H]
  \centering
  \begin{FigBox}
  \centering
  \includegraphics[width=\linewidth,height=0.90\textheight,keepaspectratio]{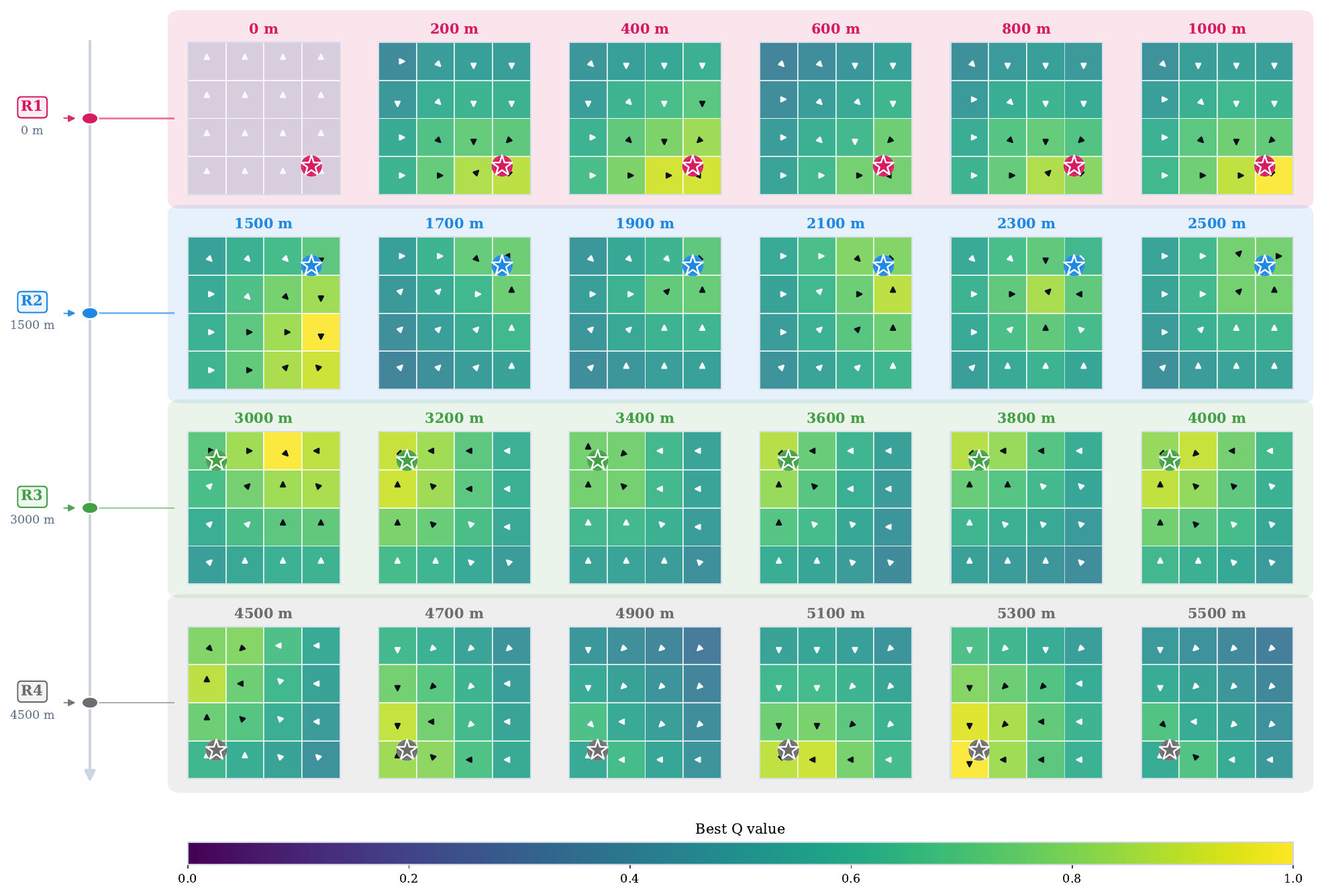}
  \end{FigBox}
  \caption{Episodic reward-relocation run, fixed Scale~3 (\(\beta=5\)). Arrows show the greedy action, cell color shows the best \(Q\)-value on the shared 0--1 scale, opacity shows visit count, and the star and disk mark the goal.}
  \label{fig:supp-fixed-scale-3-values}
  \end{figure}

  \Needspace{0.68\textheight}
  \paragraph{Scale 3.}
  The 16-state grid provides more local detail, with values and preferred actions estimated separately for each cell (Figure~\ref{fig:supp-fixed-scale-3-values}).
  \FloatBarrier

\begin{figure}[H]
  \centering
  \begin{FigBox}
  \centering
  \includegraphics[width=\linewidth,height=0.90\textheight,keepaspectratio]{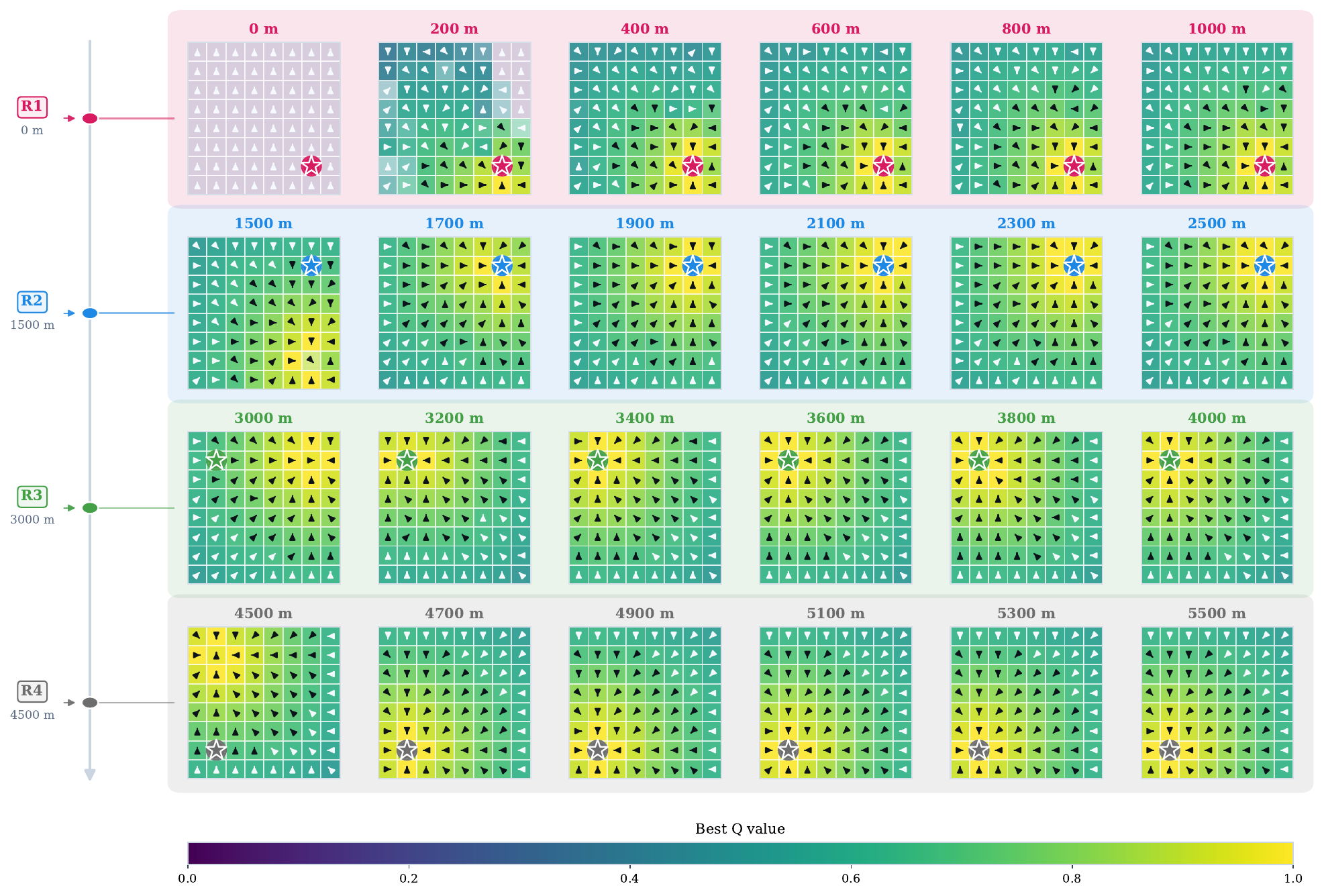}
  \end{FigBox}
  \caption{Episodic reward-relocation run, fixed Scale~4 (\(\beta=5\)). Arrows show the greedy action, cell color shows the best \(Q\)-value on the shared 0--1 scale, opacity shows visit count, and the star and disk mark the goal.}
  \label{fig:supp-fixed-scale-4-values}
  \end{figure}

  \Needspace{0.68\textheight}
  \paragraph{Scale 4.}
  The 64-state grid distinguishes smaller regions within each quadrant and shows how their values change across reward locations (Figure~\ref{fig:supp-fixed-scale-4-values}).
  \FloatBarrier

\begin{figure}[H]
  \centering
  \begin{FigBox}
  \centering
  \includegraphics[width=\linewidth,height=0.90\textheight,keepaspectratio]{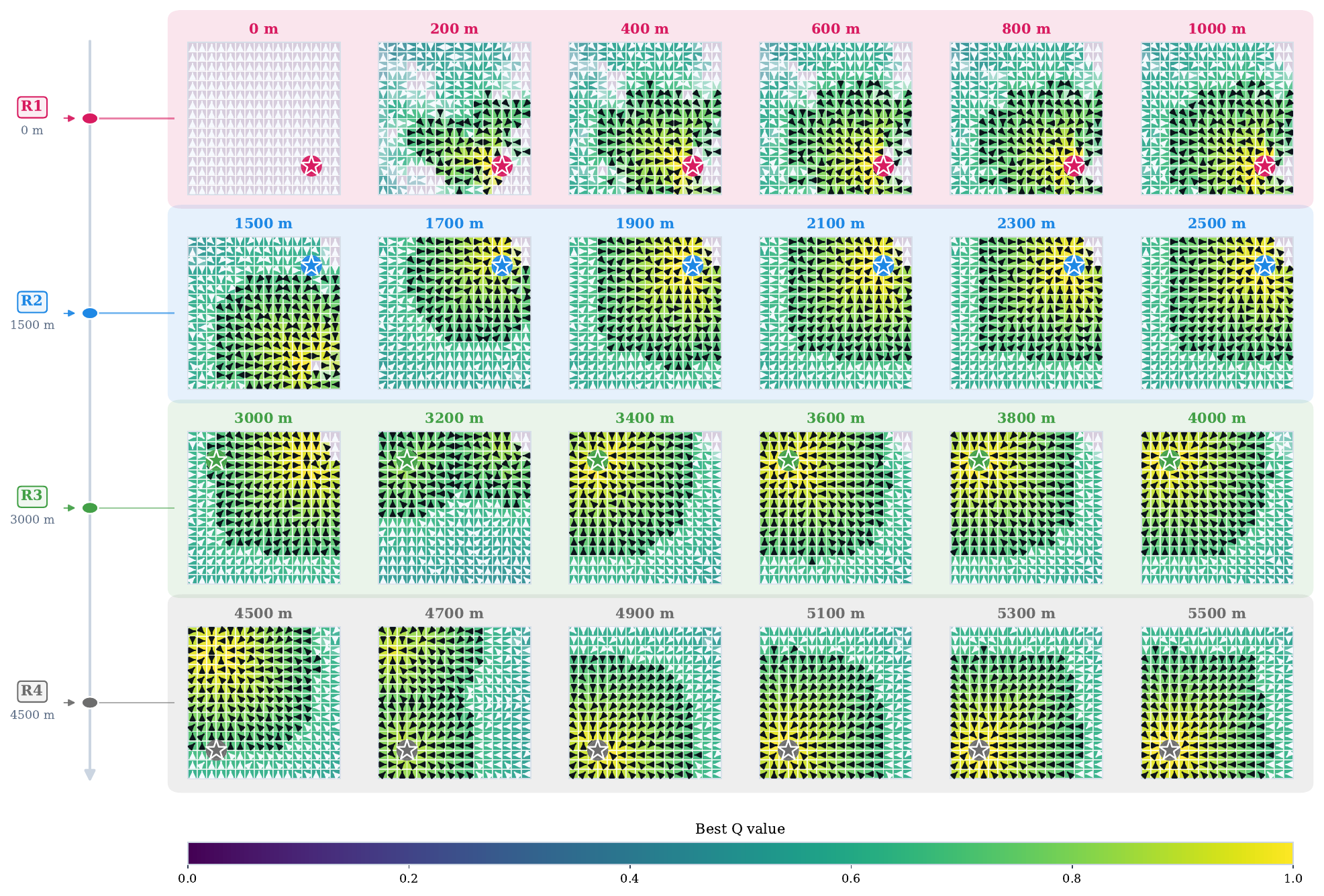}
  \end{FigBox}
  \caption{Episodic reward-relocation run, fixed Scale~5 (\(\beta=5\)). Arrows show the greedy action, cell color shows the best \(Q\)-value on the shared 0--1 scale, opacity shows visit count, and the star and disk mark the goal.}
  \label{fig:supp-fixed-scale-5-values}
  \end{figure}

  \Needspace{0.68\textheight}
  \paragraph{Scale 5.}
  The 256-state grid provides the finest spatial detail, with values and preferred actions estimated separately for each small cell (Figure~\ref{fig:supp-fixed-scale-5-values}).
  \FloatBarrier

  \FloatBarrier
  \clearpage
\Needspace{0.90\textheight}
\subsection{Split and merge activity}
\label{sec:supp-topology-timecourses}
\label{sec:supp-fixed-reward-topology}
\begin{figure}[H]
\centering
\begin{FigBox}
\includegraphics[width=\linewidth]{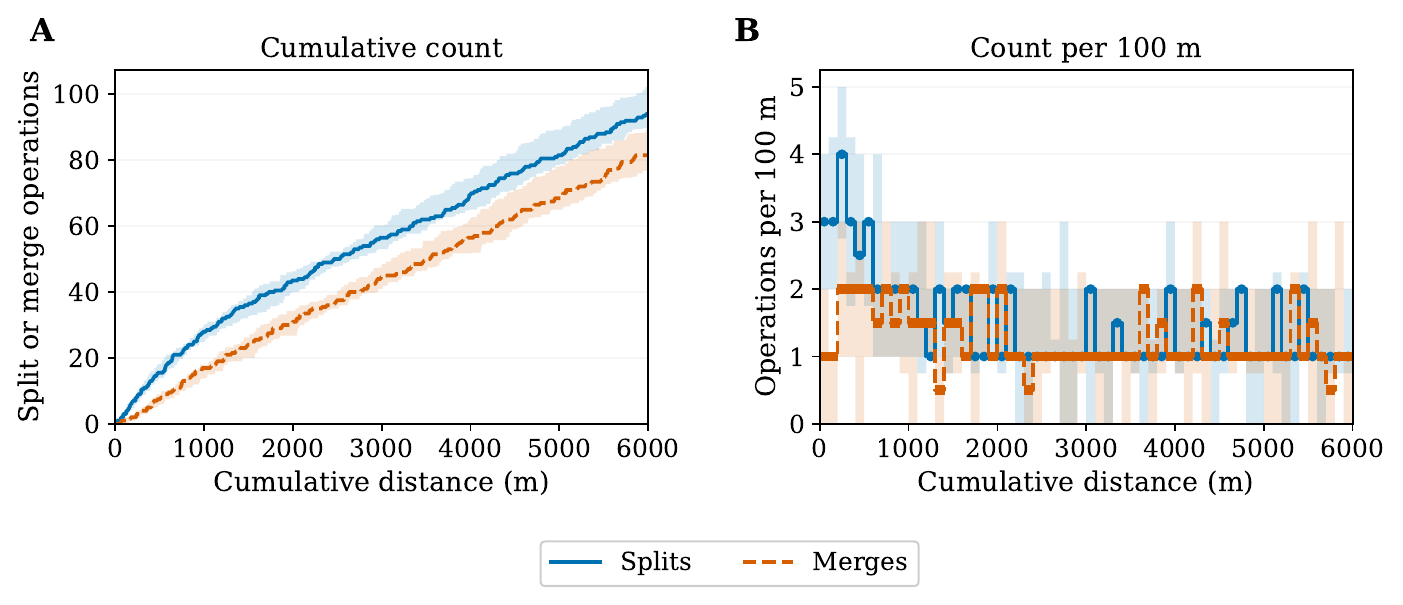}
\end{FigBox}
\caption{Split and merge activity with a fixed reward (uniform-transfer multiscale, \(\beta=5\)). (A) Cumulative counts. (B) Counts per 100~m. Lines and shaded bands show the median and IQR across 20 runs.}
\label{fig:supp-fixed-reward-topology-timecourse}
\end{figure}

\begin{figure}[H]
\centering
\begin{FigBox}
\includegraphics[width=\linewidth]{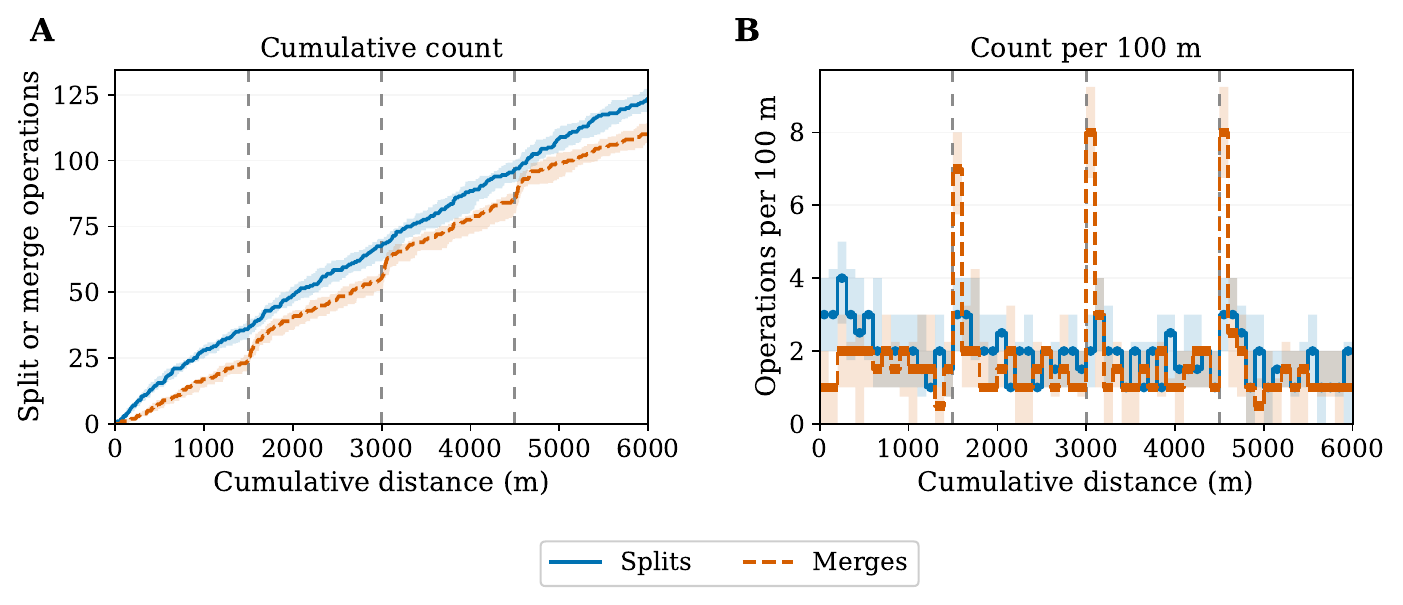}
\end{FigBox}
\caption{Split and merge activity during reward relocation (uniform-transfer multiscale, \(\beta=5\)), using the same 20 runs as Figure~\ref{fig:results-relocation-learning}. (A) Cumulative counts. (B) Counts per 100~m. Lines and bands show the median and IQR. Vertical dashed lines mark reward moves at 1500, 3000, and 4500~m.}
\label{fig:supp-relocation-topology-timecourse}
\end{figure}

Figures~\ref{fig:supp-fixed-reward-topology-timecourse} and~\ref{fig:supp-relocation-topology-timecourse} compare split and merge activity with fixed and relocated rewards (uniform multiscale, \(\beta=5\)). Both use 100~m intervals and show medians and IQRs across 20 runs.

With a fixed reward, median activity is lower in the final 1000~m than in the first 1000~m, although every run still changes the partition in the final 200~m. After relocation, median counts of both operations rise in the next 100~m, especially merges. The counts describe when changes occur, while Figure~\ref{fig:results-value-maps} shows their locations in one run. They do not establish whether each change is useful.
\FloatBarrier

\clearpage
\subsection{Compute time across agents}
\label{sec:supp-compute-breakdown}
The main article shows the episode comparisons and multiscale compute time breakdown (Figures~\ref{fig:results-static-cost}, \ref{fig:results-relocation-cost} and~\ref{fig:results-compute-breakdown}). Here we give the measurement setup, comparisons over distance and breakdowns for the fixed-scale agents. All use 20 runs per agent and reward condition at \(\beta=5\), a 6000~m budget and reward relocation every 1500~m.

\subsubsection{Measurement setup}
\label{sec:compute-breakdown}
For these controlled comparisons, compute time is measured as process CPU time. All agents were measured one at a time on the same processor core (Intel Core Ultra~7~265H), with one computational thread. Each run began with a discarded 100~m warm-up, followed by a fresh run with its assigned random seed. Agent and condition order varied across seeds. The measurements cover value iteration, action selection, split--merge checks and applying accepted changes. Checks include rejected proposals. Accepted updates include transferring transition information, clearing reward buffers and changing the partition. Learning from ordinary observations, simulating movement, rendering and logging are excluded. Estimated timing overhead was below 0.84\% in every run; measured durations are reported without correction.

Episode costs include all measured work between successive rewards, including stationary actions, divided by the distance traveled. Only completed episodes ending within 6000~m are included. Their medians and IQRs describe pooled episodes. Cumulative curves instead show medians and IQRs across runs. In the stacked breakdowns, component medians and the total median are calculated separately, so they need not add to the same value. Percentage labels use the median component costs at 6000~m.

\subsubsection{Cumulative compute time over distance}
\begin{figure}[H]
\centering
\begin{FigBox}
\includegraphics[width=\linewidth]{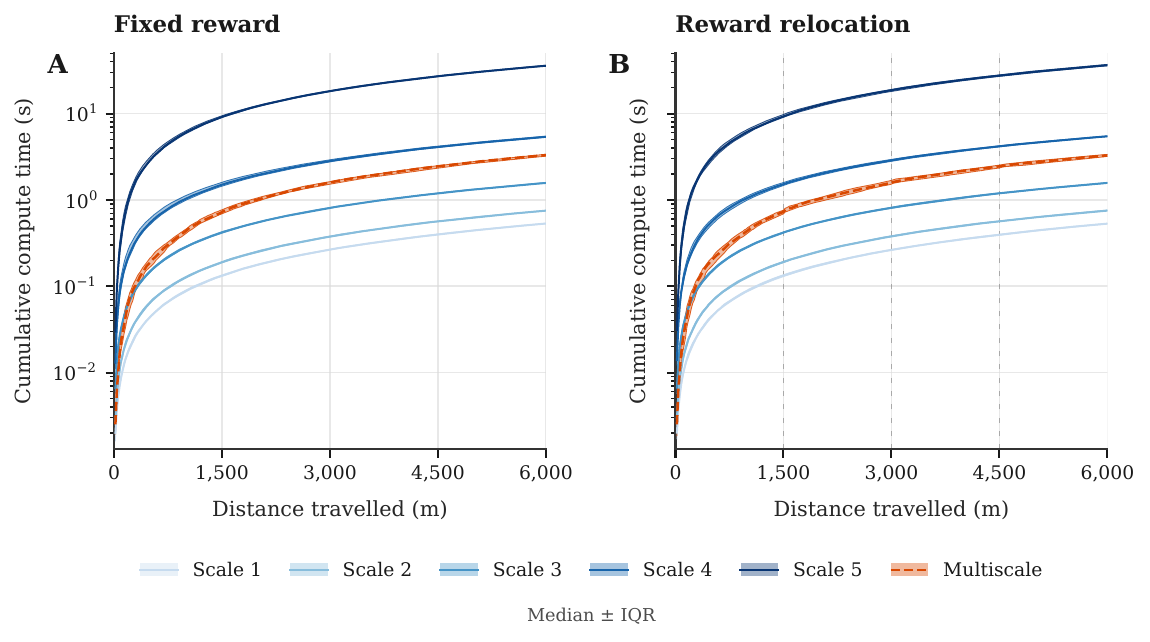}
\end{FigBox}
\caption{Cumulative compute time for fixed Scales~1--5 and multiscale, with a fixed reward (A) and reward relocation every 1500~m (B). Lines and bands show medians and IQRs across 20 runs. All measured operations are included. Panels share a logarithmic y-axis; dashed lines mark reward moves.}
\label{fig:supp-compute-all-agents-log}
\end{figure}

Figure~\ref{fig:supp-compute-all-agents-log} compares cumulative compute time on a logarithmic axis. Each curve uses the last observation at or before each 20~m distance point. Actions ending beyond 6000~m are excluded.

\FloatBarrier

\subsubsection{Breakdown for each fixed-scale agent}
\label{sec:supp-cpu-agent-percentages}
\begin{figure}[H]
\centering
\begin{FigBox}
\includegraphics[width=\linewidth]{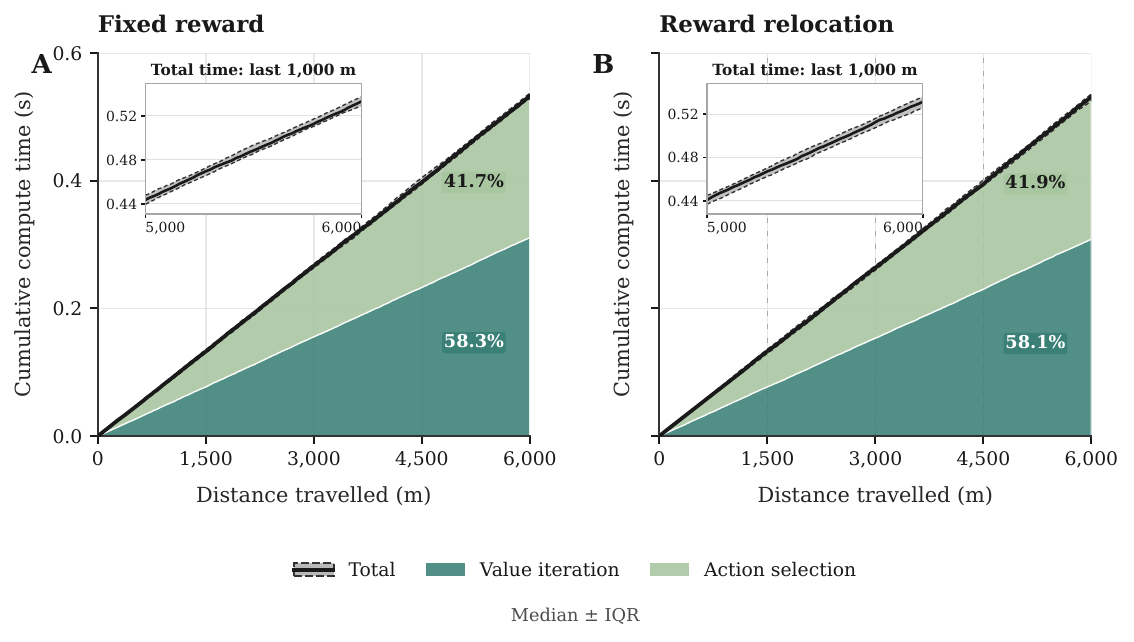}
\end{FigBox}
\caption{Cumulative compute time breakdown for fixed Scale~1, with a fixed reward (A) and reward relocation (B). Areas show median value-iteration and action-selection costs; the black line and gray band show median cumulative compute time and its IQR across 20 runs. Labels give component percentages at 6000~m.}
\label{fig:supp-cpu-fixed-scale-1}
\end{figure}

\begin{figure}[H]
\centering
\begin{FigBox}
\includegraphics[width=\linewidth]{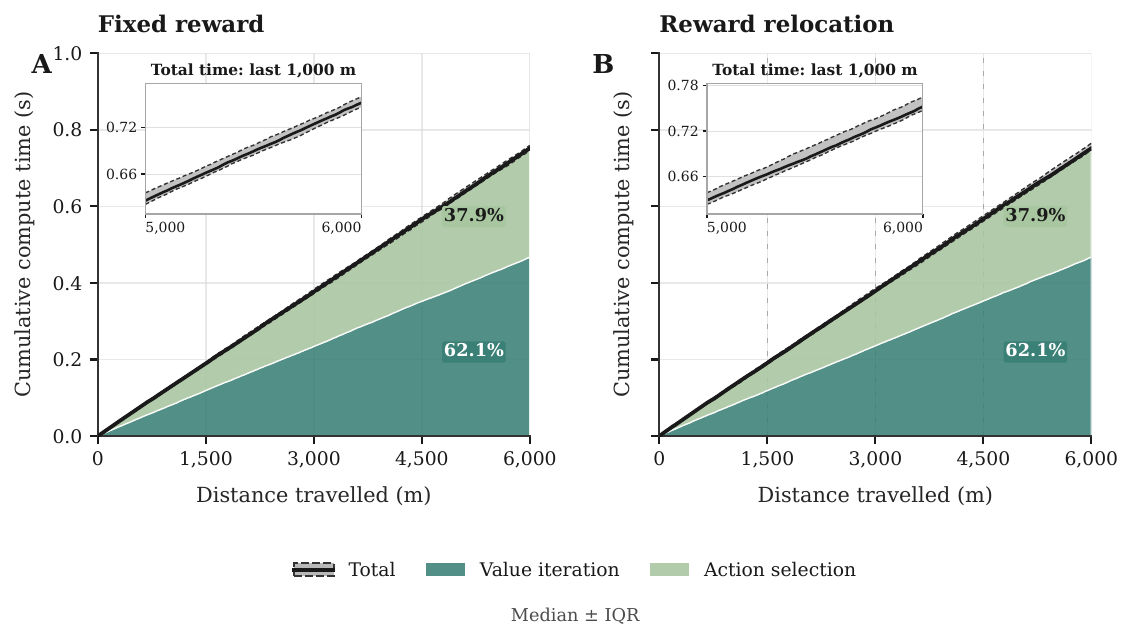}
\end{FigBox}
\caption{Cumulative compute time breakdown for fixed Scale~2, with a fixed reward (A) and reward relocation (B). Areas show median value-iteration and action-selection costs; the black line and gray band show median cumulative compute time and its IQR across 20 runs. Labels give component percentages at 6000~m.}
\label{fig:supp-cpu-fixed-scale-2}
\end{figure}

\begin{figure}[H]
\centering
\begin{FigBox}
\includegraphics[width=\linewidth]{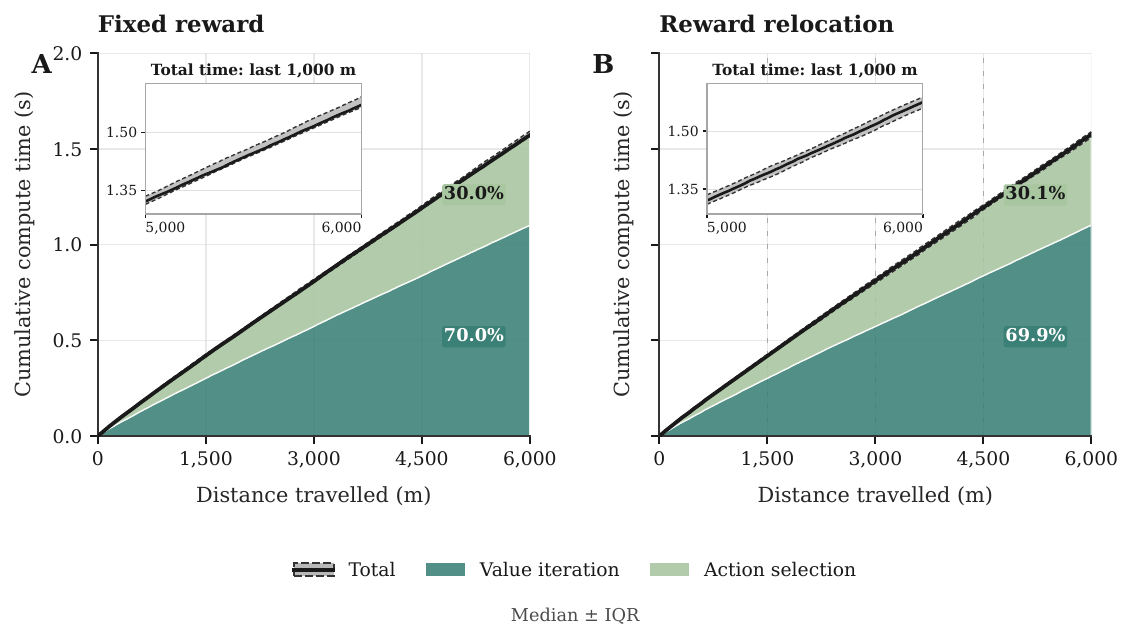}
\end{FigBox}
\caption{Cumulative compute time breakdown for fixed Scale~3, with a fixed reward (A) and reward relocation (B). Areas show median value-iteration and action-selection costs; the black line and gray band show median cumulative compute time and its IQR across 20 runs. Labels give component percentages at 6000~m.}
\label{fig:supp-cpu-fixed-scale-3}
\end{figure}

\begin{figure}[H]
\centering
\begin{FigBox}
\includegraphics[width=\linewidth]{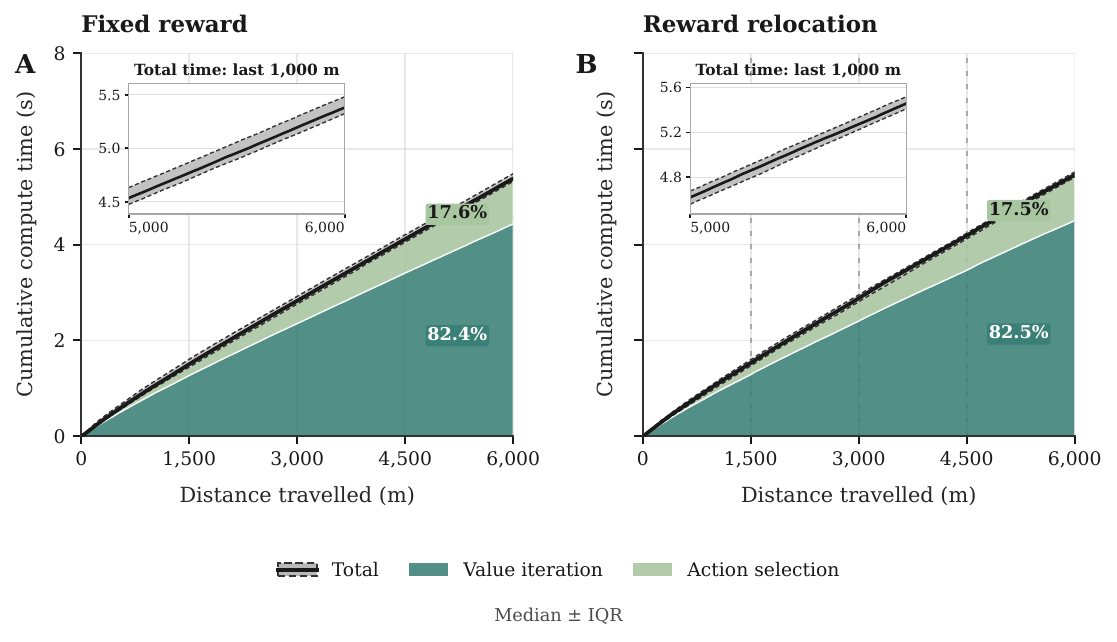}
\end{FigBox}
\caption{Cumulative compute time breakdown for fixed Scale~4, with a fixed reward (A) and reward relocation (B). Areas show median value-iteration and action-selection costs; the black line and gray band show median cumulative compute time and its IQR across 20 runs. Labels give component percentages at 6000~m.}
\label{fig:supp-cpu-fixed-scale-4}
\end{figure}

\begin{figure}[H]
\centering
\begin{FigBox}
\includegraphics[width=\linewidth]{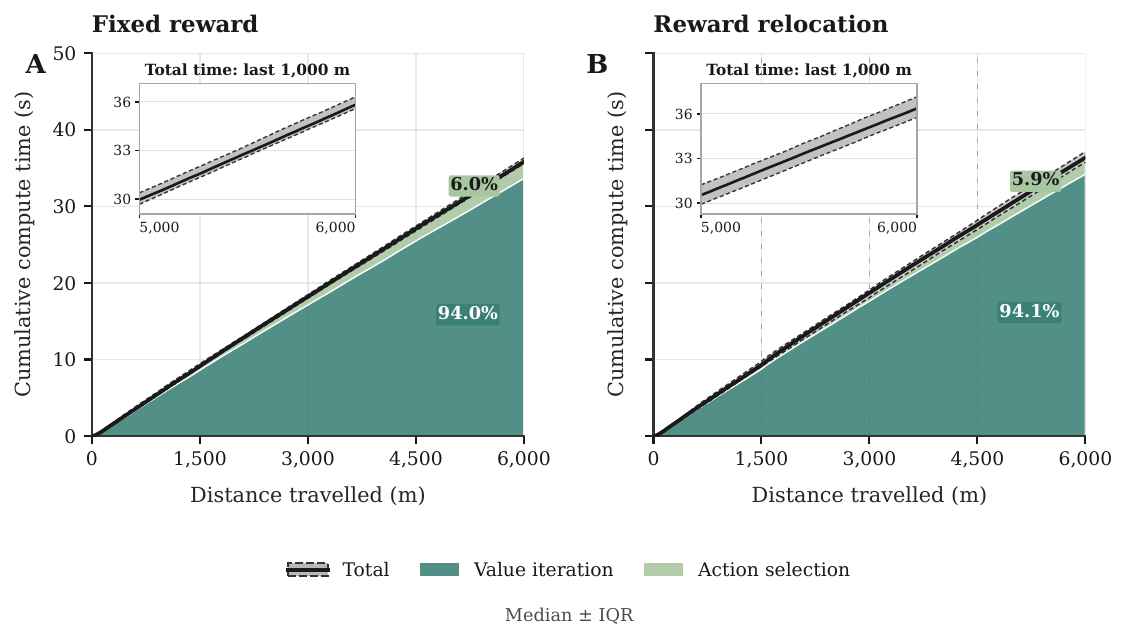}
\end{FigBox}
\caption{Cumulative compute time breakdown for fixed Scale~5, with a fixed reward (A) and reward relocation (B). Areas show median value-iteration and action-selection costs; the black line and gray band show median cumulative compute time and its IQR across 20 runs. Labels give component percentages at 6000~m.}
\label{fig:supp-cpu-fixed-scale-5}
\end{figure}

Figures~\ref{fig:supp-cpu-fixed-scale-1}--\ref{fig:supp-cpu-fixed-scale-5} complement the multiscale breakdown in main Figure~\ref{fig:results-compute-breakdown}. Fixed grids require value iteration and action selection but incur no split--merge cost. Colored areas show median component costs; the black line and gray band show the median and IQR of total cost. Percentage labels give component shares at 6000~m, and insets enlarge the final 1000~m.

\FloatBarrier

\FloatBarrier

\FloatBarrier

\FloatBarrier

\FloatBarrier

\subsection{Sensitivity to inverse temperature}
\label{sec:supp-beta}
We tested \(\beta\in\{1,3,5,10,20\}\) for fixed scales 1--5 and the uniform-transfer multiscale agent. Each setting used 20 runs and a 6000~m budget in both reward conditions: 1200 runs in total. All runs reached the budget. The arena, reward geometry, episodic planning rule, and transfer rule match the main experiments. The 20 runs were matched across settings; trajectories and later random starting positions could still differ with behavior.

The fixed reward was centered at (1.21875, 0.28125)~m. Reward relocation started there and moved through (1.21875, 1.21875), (0.28125, 1.21875), and (0.28125, 0.28125)~m at 1500, 3000, and 4500~m. Adaptive runs used reward buffers of length three, uniform transition transfer, zero initialization of new states, and one planning pass after each action and any resulting partition change. Reaching the goal gives a reward of 1 and ends the episode. The agent then starts from a random position while retaining its learned model; that repositioning is not a learned transition.

\subsubsection{Reward across inverse temperatures}
\begin{figure}[H]
\centering
\begin{FigBox}
\includegraphics[width=\linewidth]{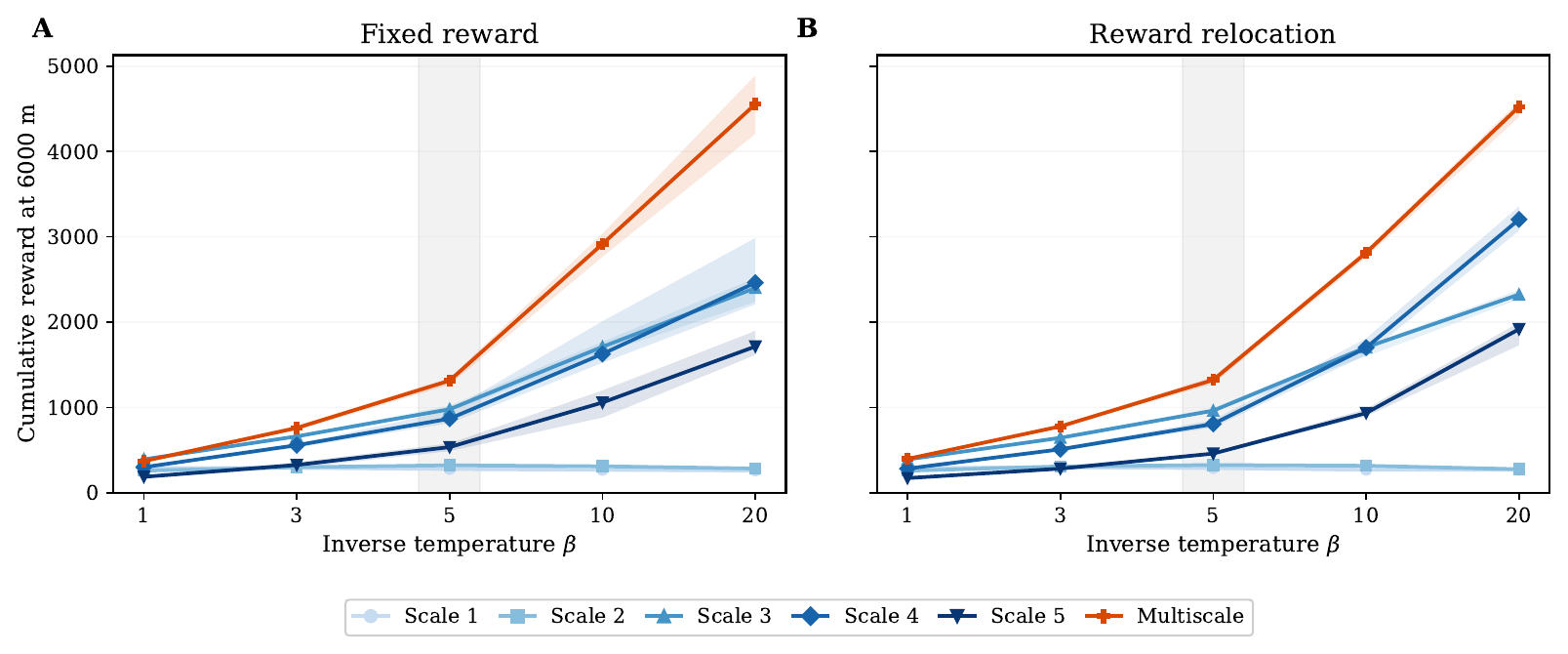}
\end{FigBox}
\caption{Cumulative reward at 6000~m across inverse temperatures. Panels show fixed reward (A) and reward relocation (B). Points and bands show the median and IQR across 20 runs. The gray band marks \(\beta=5\), used in the main figures.}
\label{fig:supp-beta-agent-endpoints}
\end{figure}

\begin{figure}[H]
\centering
\begin{FigBox}
\includegraphics[width=\linewidth]{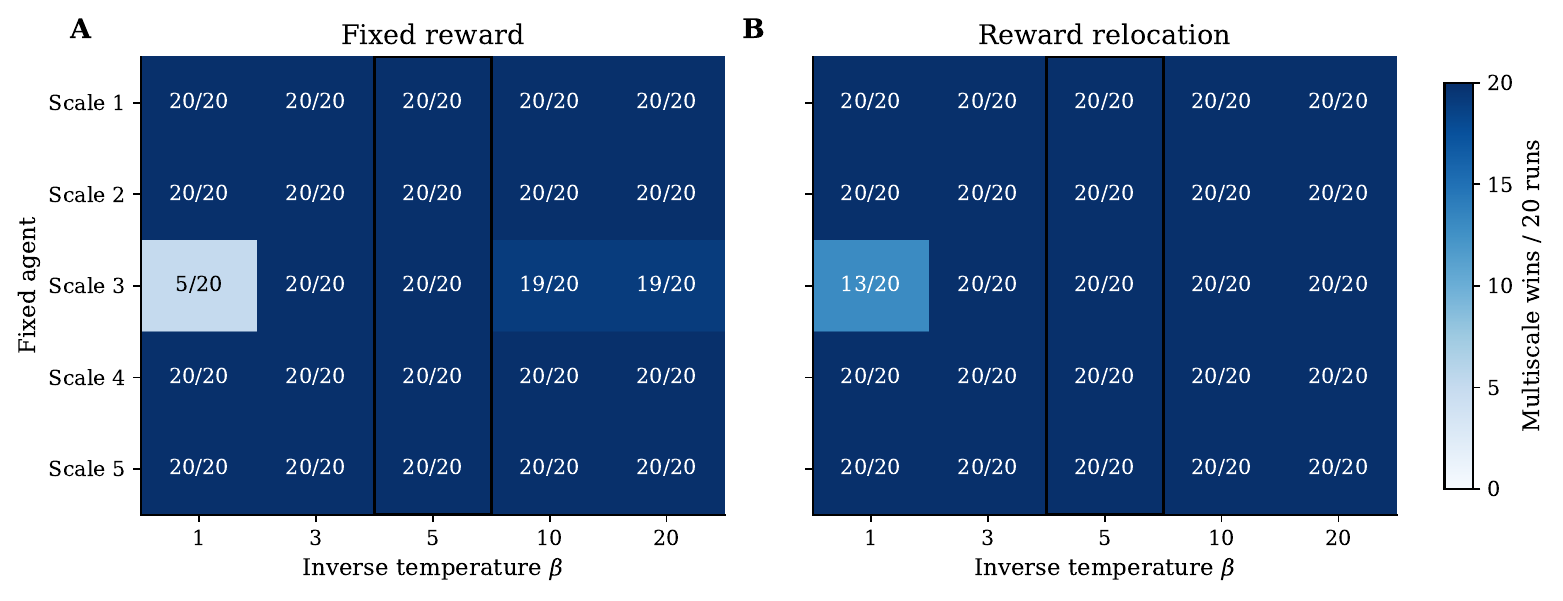}
\end{FigBox}
\caption{Matched runs in which multiscale earns more reward than each fixed grid at the same \(\beta\). Each cell gives the count out of 20 runs; ties are not counted as wins. Panels show fixed reward (A) and reward relocation (B). The outline marks \(\beta=5\).}
\label{fig:supp-beta-paired-wins}
\end{figure}

Figure~\ref{fig:supp-beta-agent-endpoints} compares final reward for all six agents. Multiscale reward increases with \(\beta\) in both conditions. At \(\beta=5\), multiscale earns more reward than every fixed grid in all 20 matched runs. Figure~\ref{fig:supp-beta-paired-wins} shows the matched-run comparisons with every fixed scale.

At \(\beta=1\), fixed Scale~3 has a higher median reward than multiscale in the fixed-reward condition. From \(\beta=3\) onward, multiscale has the highest median reward in both conditions. The sweep therefore shows how the comparison depends on action selection, rather than establishing an advantage at every setting.

\subsubsection{Reward, computation, and partition changes}
\begin{figure}[H]
\centering
\begin{FigBox}
\includegraphics[width=\linewidth]{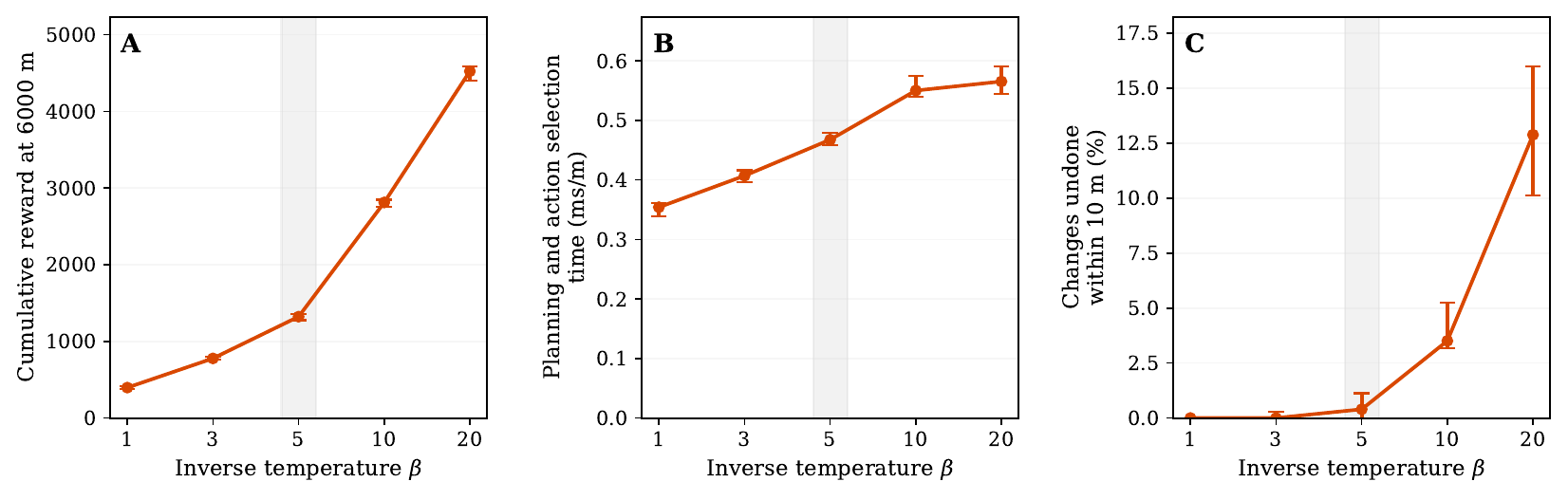}
\end{FigBox}
\caption{Multiscale reward-relocation results across inverse temperatures: final reward (A), elapsed time for planning and action selection per meter (B), and changes undone within 10~m (C). Timing uses serial replays under the same execution setup. Points and bars show medians and IQRs across 20 runs. Panel C uses periods more than 200~m after relocation. Timing and counting rules are defined in Section~\ref{sec:topology-diagnostics}. The gray band marks \(\beta=5\).}
\label{fig:supp-beta-topology-tradeoff}
\end{figure}

At \(\beta=10\) and 20, multiscale collects more reward than at 5, but also undoes a greater fraction of partition changes within 10~m. An undone change is a split followed by a merge of the same region, or a merge followed by a split. Measured elapsed time for planning and action selection per meter also increases across the sweep. Figure~\ref{fig:supp-beta-topology-tradeoff} shows these three measures during reward relocation. These results describe the trade-off behind the selected value of 5; they do not identify a universally best inverse temperature.

\FloatBarrier
\clearpage

\subsubsection{Learning curves for each representation}
\begin{figure}[p]
\centering
\begin{FigBox}
\includegraphics[width=\linewidth,height=0.76\textheight,keepaspectratio]{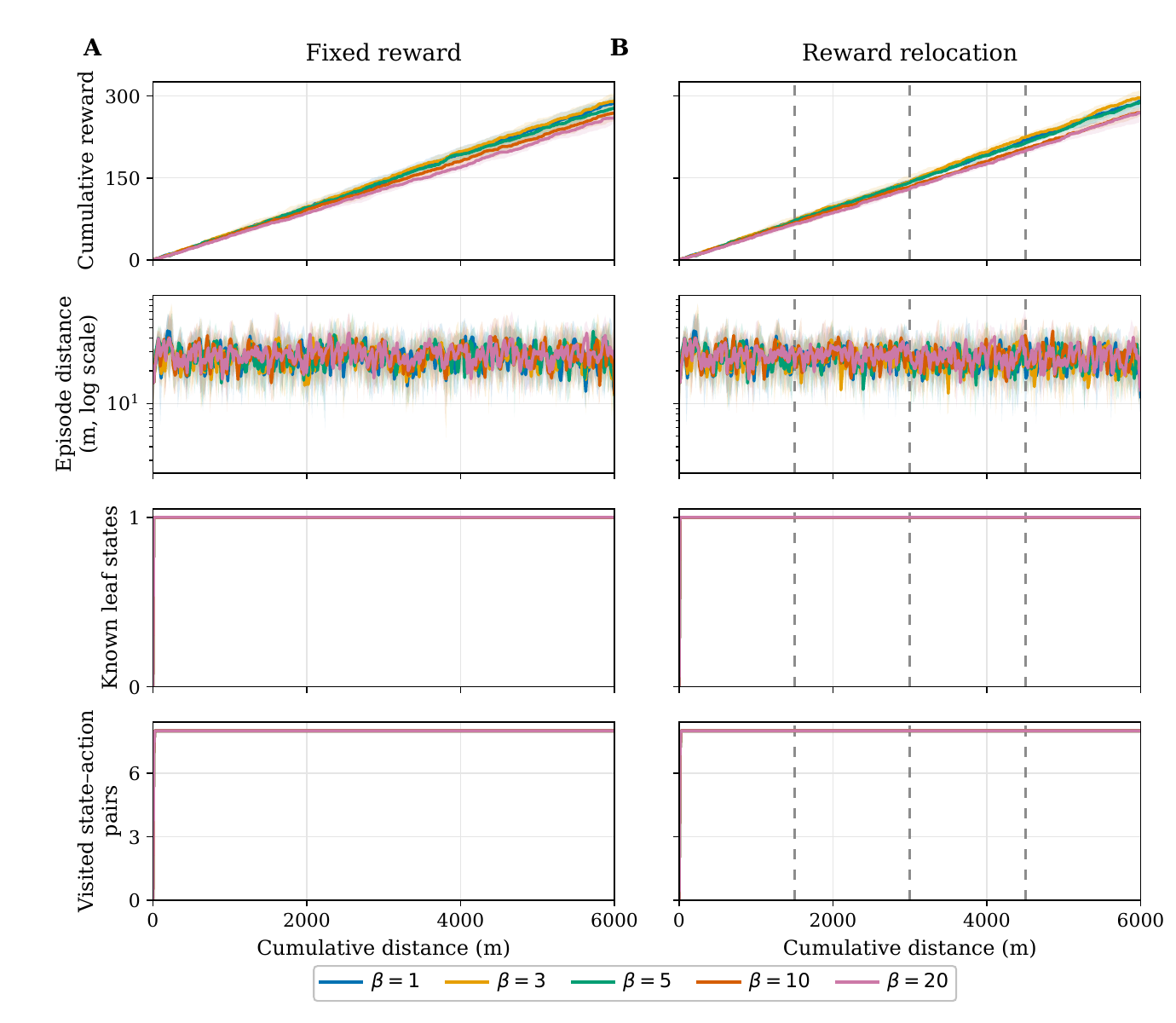}
\end{FigBox}
\caption{Inverse-temperature sweep for fixed Scale~1. Fixed reward is shown on the left and reward relocation on the right. Rows show cumulative reward, episode distance on a logarithmic axis, known leaf states, and visited state--action pairs. Curves and bands show the median and IQR across 20 runs per setting.}
\label{fig:supp-beta-fixed-scale-1}
\end{figure}

\begin{figure}[p]
\centering
\begin{FigBox}
\includegraphics[width=\linewidth,height=0.76\textheight,keepaspectratio]{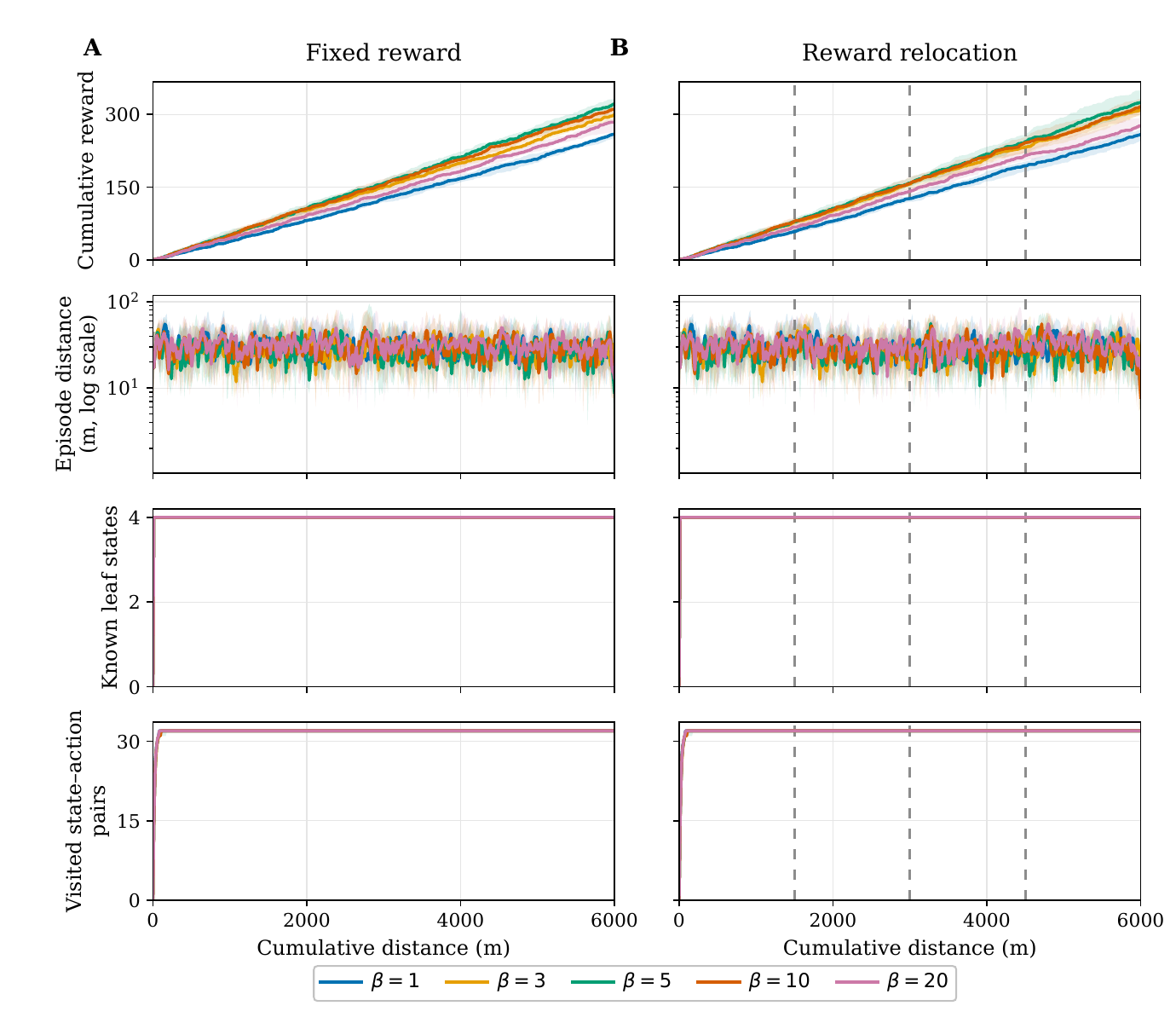}
\end{FigBox}
\caption{Inverse-temperature sweep for fixed Scale~2. Fixed reward is shown on the left and reward relocation on the right. Rows show cumulative reward, episode distance on a logarithmic axis, known leaf states, and visited state--action pairs. Curves and bands show the median and IQR across 20 runs per setting.}
\label{fig:supp-beta-fixed-scale-2}
\end{figure}

\begin{figure}[p]
\centering
\begin{FigBox}
\includegraphics[width=\linewidth,height=0.76\textheight,keepaspectratio]{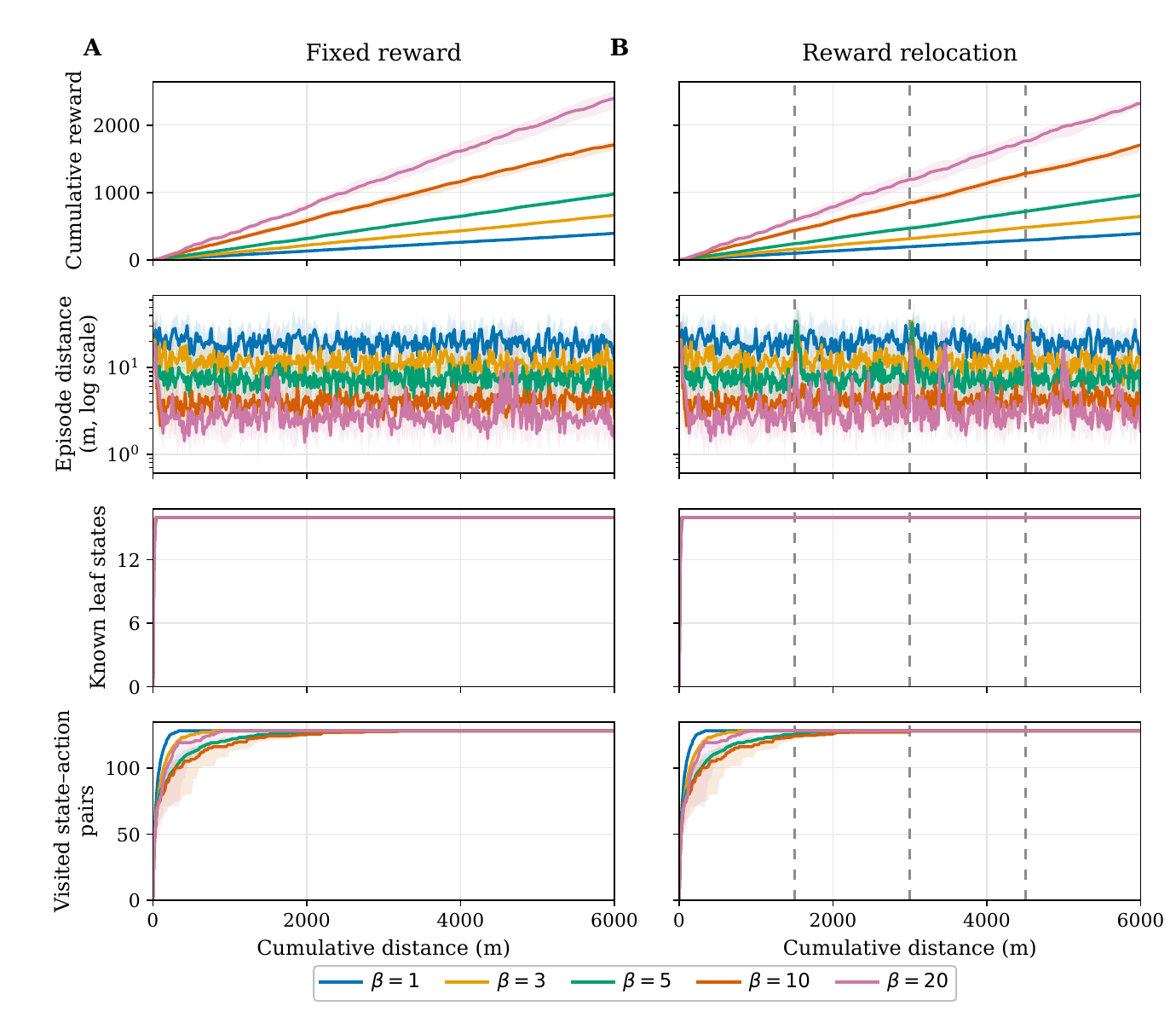}
\end{FigBox}
\caption{Inverse-temperature sweep for fixed Scale~3. Fixed reward is shown on the left and reward relocation on the right. Rows show cumulative reward, episode distance on a logarithmic axis, known leaf states, and visited state--action pairs. Curves and bands show the median and IQR across 20 runs per setting.}
\label{fig:supp-beta-fixed-scale-3}
\end{figure}

\begin{figure}[p]
\centering
\begin{FigBox}
\includegraphics[width=\linewidth,height=0.76\textheight,keepaspectratio]{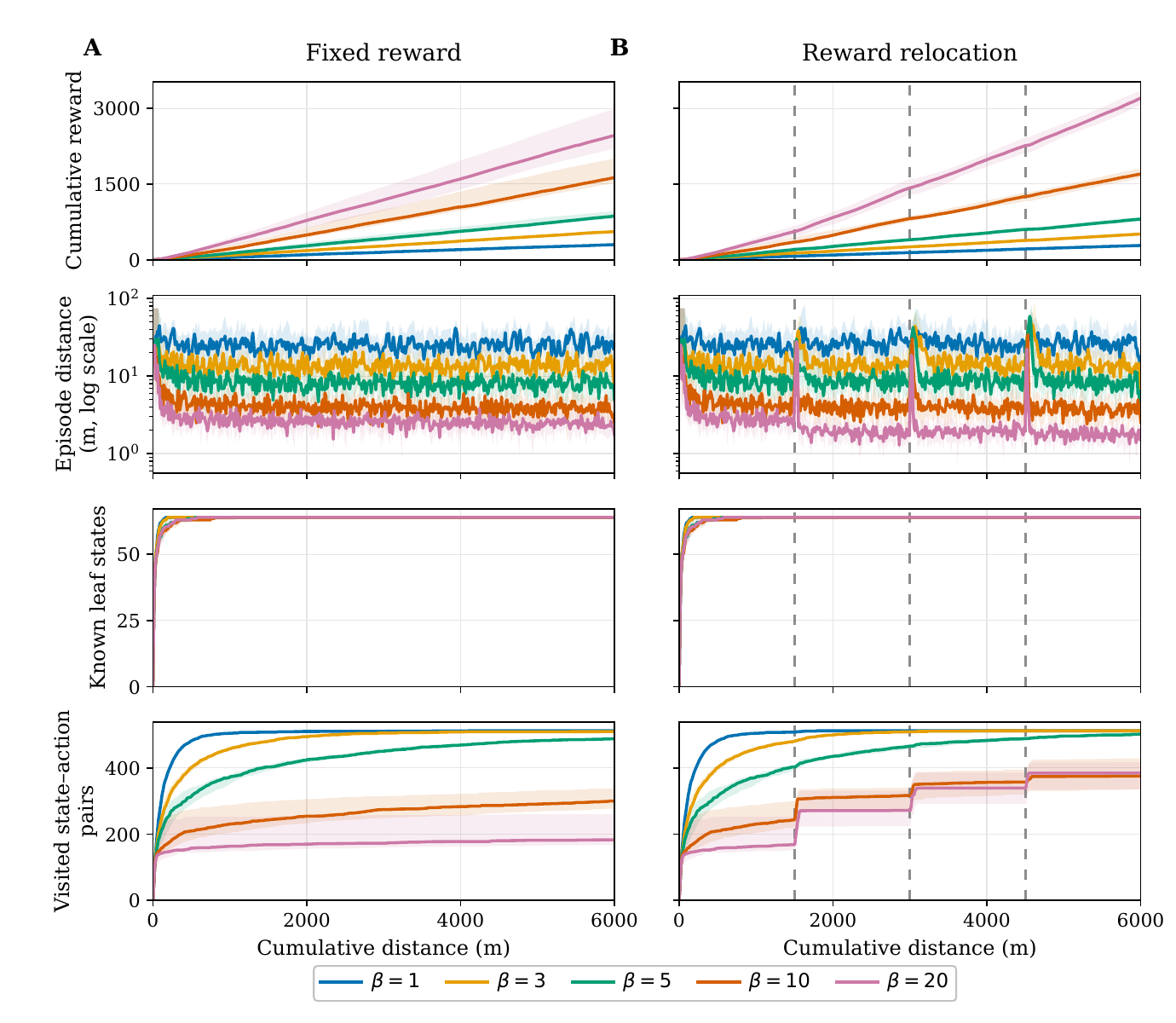}
\end{FigBox}
\caption{Inverse-temperature sweep for fixed Scale~4. Fixed reward is shown on the left and reward relocation on the right. Rows show cumulative reward, episode distance on a logarithmic axis, known leaf states, and visited state--action pairs. Curves and bands show the median and IQR across 20 runs per setting.}
\label{fig:supp-beta-fixed-scale-4}
\end{figure}

\begin{figure}[p]
\centering
\begin{FigBox}
\includegraphics[width=\linewidth,height=0.76\textheight,keepaspectratio]{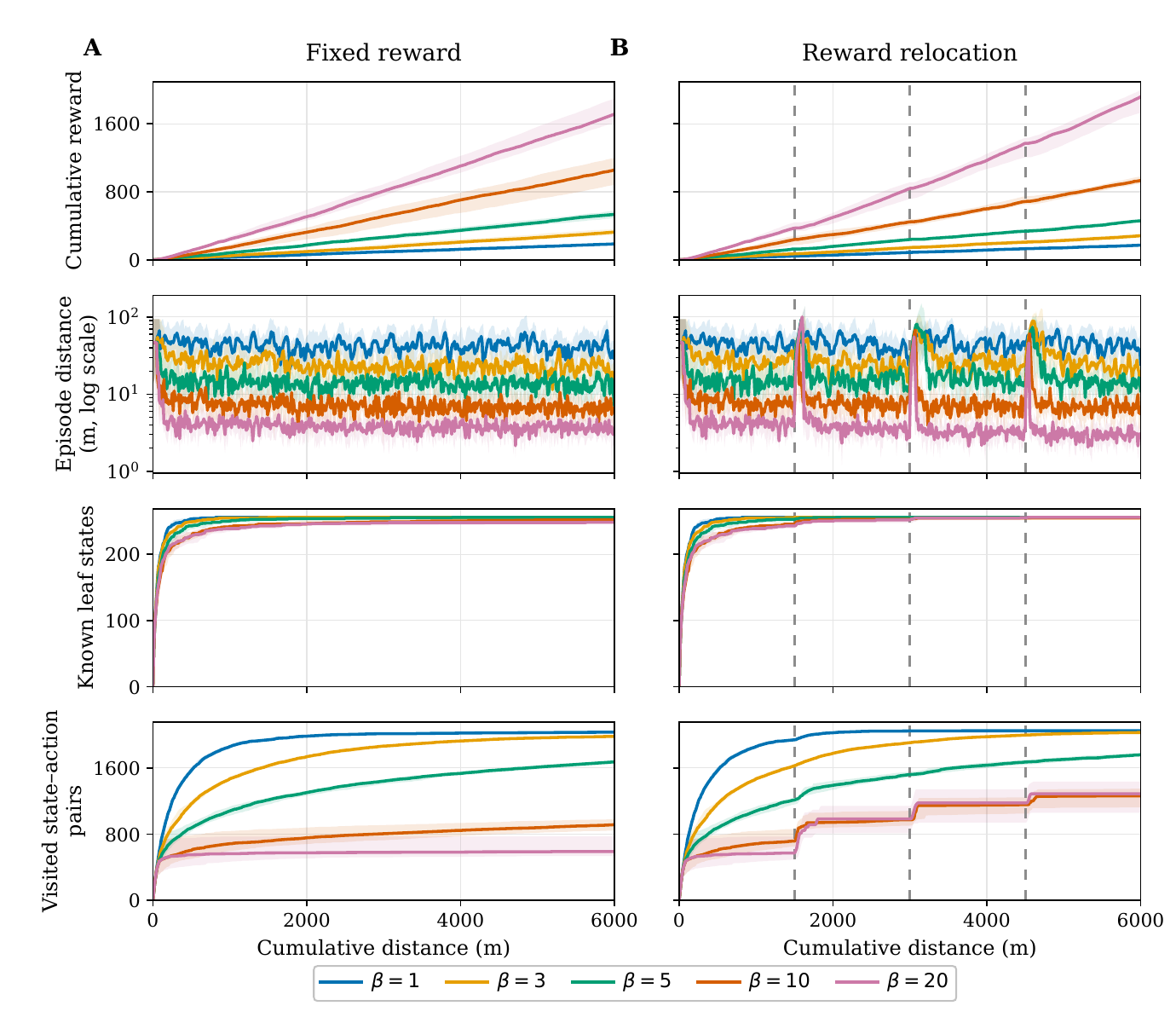}
\end{FigBox}
\caption{Inverse-temperature sweep for fixed Scale~5. Fixed reward is shown on the left and reward relocation on the right. Rows show cumulative reward, episode distance on a logarithmic axis, known leaf states, and visited state--action pairs. Curves and bands show the median and IQR across 20 runs per setting.}
\label{fig:supp-beta-fixed-scale-5}
\end{figure}

\begin{figure}[p]
\centering
\begin{FigBox}
\includegraphics[width=\linewidth,height=0.76\textheight,keepaspectratio]{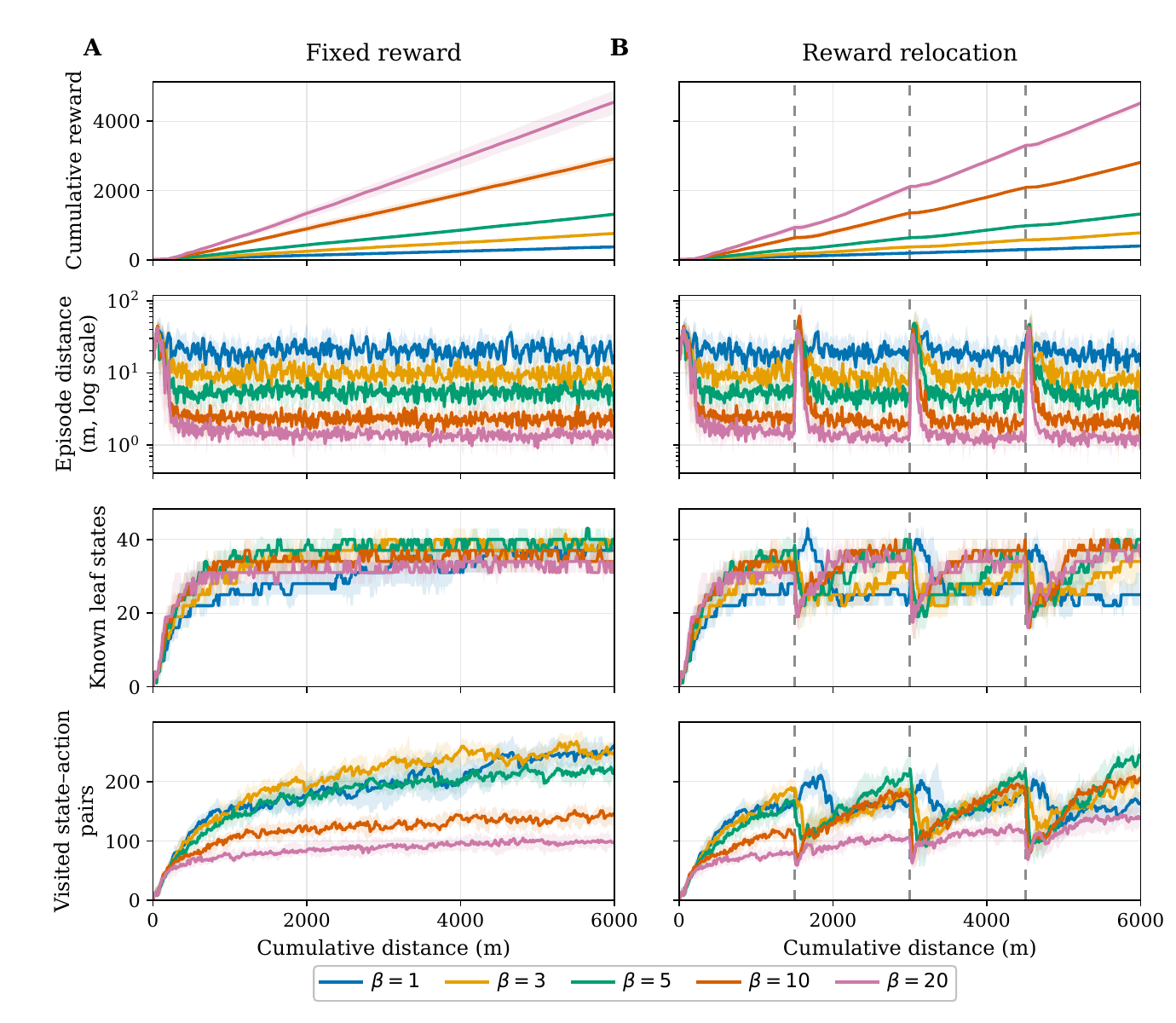}
\end{FigBox}
\caption{Inverse-temperature sweep for uniform-transfer multiscale. Fixed reward is shown on the left and reward relocation on the right. Rows show cumulative reward, episode distance on a logarithmic axis, known leaf states, and visited state--action pairs. Curves and bands show the median and IQR across 20 runs per setting.}
\label{fig:supp-beta-multiscale}
\end{figure}

Figures~\ref{fig:supp-beta-fixed-scale-1}--\ref{fig:supp-beta-multiscale} place the two reward conditions side by side for each agent. Rows show cumulative reward, episode distance, known leaf states, and visited state--action pairs. Curves show the pointwise median and bands the IQR across 20 runs. Colors identify the same inverse temperature throughout. Episode distance is interpolated between completed episodes and shown on a logarithmic axis. Values recorded after 6000~m are excluded; the last in-budget reward and count values are carried forward to the budget.

Visited state--action counts describe the current leaf representation, so they can decrease after a split or merge. Counts are not reset when the reward moves. Fixed-grid counts can saturate, which explains why further increases need not occur at each relocation. Dashed lines mark relocations in the right-hand column.

Higher \(\beta\) does not consistently increase final reward for the two coarsest grids (Figures~\ref{fig:supp-beta-fixed-scale-1} and~\ref{fig:supp-beta-fixed-scale-2}). For fixed Scales~3--5, final reward increases across the tested inverse temperatures in both conditions (Figures~\ref{fig:supp-beta-fixed-scale-3}, \ref{fig:supp-beta-fixed-scale-4}, and~\ref{fig:supp-beta-fixed-scale-5}). Multiscale shows the same reward trend while continuing to change its partition (Figure~\ref{fig:supp-beta-multiscale}).

\clearpage

\clearpage

\clearpage

\clearpage

\clearpage

  \end{document}